\documentclass[11pt,a4paper]{article}
\usepackage[T1]{fontenc}
\usepackage{lmodern}
\usepackage{amsmath,amssymb,amsthm,mathtools,bm}
\usepackage{graphicx,booktabs,tabularx,placeins}
\usepackage[margin=2.5cm]{geometry}
\usepackage{microtype,xcolor}
\usepackage[font=small,labelfont=bf,labelsep=period]{caption}
\usepackage[numbers,sort&compress]{natbib}
\definecolor{ink}{HTML}{183F68}
\usepackage[colorlinks=true,linkcolor=ink,citecolor=ink,urlcolor=ink,bookmarksnumbered=true]{hyperref}
\hypersetup{pdftitle={Stability of human review allocation under shared Wasserstein uncertainty},pdfauthor={Renlong Jie, Chen Chu, Zhiqi Shao},pdfkeywords={Human review allocation, Stability radius, Distributionally robust optimization, Wasserstein ambiguity, Minimax regret, Selective observation}}
\newtheorem{theorem}{Theorem}[section]
\newtheorem{proposition}[theorem]{Proposition}
\newtheorem{corollary}[theorem]{Corollary}

\newtheorem{example}[theorem]{Example}

\newcommand{\one}{\mathbf 1}
\newcommand{\Q}{\mathcal Q}
\newcommand{\X}{\mathcal X}
\newcommand{\W}{\mathsf W}
\newcommand{\R}{\mathcal R}
\newcommand{\wh}{\widehat}
\newcommand{\TopKp}{\operatorname{Top}^{+}_K}

\title{Stability of human review allocation under shared Wasserstein uncertainty}
\author{Renlong Jie \and Chen Chu \and Zhiqi Shao}
\date{}
\begin{document}
\begin{center}
{\LARGE\bfseries Stability of human review allocation\\[3pt] under shared Wasserstein uncertainty\par}
\vspace{6pt}
{\large Renlong Jie\textsuperscript{1}\qquad Chen Chu\textsuperscript{2}\qquad Zhiqi Shao\textsuperscript{3}\par}
\vspace{3pt}
{\small
\textsuperscript{1}School of Management, Northwestern Polytechnical University, Xi'an 710072, China\\[2pt]
\textsuperscript{2}School of Statistics and Mathematics,\\ Yunnan University of Finance and Economics, Kunming 650221, China\\[2pt]
\textsuperscript{3}School of Economics and Business Administration,\\ Chongqing University, Chongqing 400044, China\par}
{\small Correspondence: \href{mailto:jierenlong@nwpu.edu.cn}{jierenlong@nwpu.edu.cn}\par}
\end{center}
\begin{abstract}
In classification workflows that combine artificial intelligence (AI) with human review, a team must allocate a fixed number of reviews using benefit estimates drawn from selectively recorded judgments. How far can the underlying error distributions change before a different review list becomes preferable? For finite outcome spaces and matroid-base constraints, we derive the largest shared Wasserstein radius at which a nominal list remains optimal for every admissible distribution. This radius is the least transportation cost of bringing two exchangeable cases to equal benefit. We characterize when costs extrapolated from small benefit changes give the exact threshold. Once the cheapest probability transfers are exhausted, a different case can be the first to challenge the nominal choice. The exchange structure also limits a regret relaxation to two fractional benchmark choices at any vertex. For uniformly bounded benefit ranges, the resulting additive error bound is independent of batch size. We use the bound in a compact allocation model and calibrate the radius from selective responses with known observation probabilities. In a single-quota study, the compact model solves the relaxed objective to tolerance within 60 seconds on 120 of 200 instances, compared with 60 for scenario generation. Across 450 settings from three recorded-response tasks, the nominal list has positive worst-case regret at every tested radius. The compact model retains that list in 428 settings, illustrating the distinction between losing an optimality guarantee and benefiting from reallocation.
\par\smallskip
\noindent\textbf{Keywords:} Human review allocation, Stability radius, Wasserstein ambiguity,\\Minimax regret, Distributionally robust optimization, Selective observation
\end{abstract}

\section{Introduction}
In classification systems that combine artificial intelligence (AI) with human review, an AI model makes an initial prediction for each case, and selected cases receive a human judgment. Low-confidence predictions are natural candidates for review. Yet a review can correct an AI error or replace a correct prediction with an incorrect judgment. When staffing limits the number of cases that can be reviewed, the team must decide where human intervention offers the greatest expected benefit.

AI confidence alone gives an incomplete account of that benefit. Consider two case groups with AI and human error probabilities $(0.4,0.39)$ and $(0.2,0.02)$. Before accounting for review charges, review reduces the error probability by $0.01$ in the first group and $0.18$ in the second. The second group therefore offers a larger expected improvement despite its lower AI error rate. Allocating review requires information about both AI and human performance on the same cases, together with error costs and review charges.

That information is often estimated from selectively recorded responses. Historical logs typically contain human judgments only for cases chosen by an earlier review policy. Limited observation probabilities reduce estimation precision, and changes in the case mix or response process can affect deployment performance. A list selected by estimated net review benefits can consequently lose its advantage under plausible error distributions. The team needs a way to account for this uncertainty when allocating its review quota and to determine when the estimated best list remains optimal.

We model this decision using a shared Wasserstein ambiguity set for the joint AI and human error distributions. The set imposes one weighted transportation budget across cases, allowing changes to concentrate where they most affect the allocation. We minimize worst-case regret, measured as the expected benefit lost relative to a distribution-informed benchmark with the same review capacity. The classifier and human response process are specified inputs. The decision selects a batch of cases for review and accommodates fixed quotas for separate queues.

Learning-to-defer methods learn or optimize how cases are routed to human experts, including cost-sensitive assignments under workload constraints \citep{mozannar2020,charusaie2022,alves2024}. Wasserstein regret optimization provides sensitivity results, algorithms and relaxation guarantees for decisions under distributional uncertainty \citep{cho2024,fiechtner2025}. Stability analysis also characterizes when combinatorial solutions remain optimal under direct perturbations of their weights \citep{gordeev2001}. Our analysis connects these questions through the cost of transporting probabilities to change expected review benefits. Those costs depend on the outcome values, the ground metric and the probability mass available at each state. Their interaction with feasible exchanges determines both allocation stability and the error of regret evaluation.

The paper makes four contributions.
\begin{itemize}
\setlength{\parskip}{0pt}
\setlength{\itemsep}{3pt}
\item \textbf{Distributionally robust allocation of human review.}
We formulate the allocation of limited human review capacity using a shared Wasserstein ambiguity set for joint AI and human errors. The model accounts for both corrections and errors introduced by review, together with review charges and queue quotas. It selects cases by minimizing worst-case regret relative to a distribution-informed benchmark, while the shared budget allows uncertainty to concentrate across cases.

\item \textbf{Exact stability under transportation uncertainty.}
For finite outcome spaces and matroid-base constraints, we derive the largest shared Wasserstein radius within which a nominal allocation remains optimal for every admissible distribution. The threshold is the least cost of reaching a relevant feasible exchange boundary. We also characterize when extrapolation at initial marginal costs gives this boundary exactly. A three-case example shows how available probability mass can change which case first challenges the nominal choice.

\item \textbf{Regret bounds from the exchange structure.}
With one shared transportation budget, every vertex of the lifted regret relaxation has at most two fractional benchmark choices. This yields an additive error bound based on the benefit widths of exchangeable cases. The bound is independent of batch size when those widths are uniformly bounded, and an example attains it at the stability threshold.

\item \textbf{Allocation with computable guarantees.}
For fixed queue quotas, we derive a compact mixed-integer linear program (MILP) that minimizes the relaxation and converts solver bounds into bounds on original minimax regret. In the review application, calibration from selectively observed responses with known observation probabilities places the uncertainty radius on the same scale as the stability threshold. Full-transport comparisons, solver studies and three recorded-response tasks assess the structural results, computational performance and operational losses.
\end{itemize}

These results address two decisions. A radius within the stability threshold certifies the nominal list for every distribution in the ambiguity set. Above that threshold, regret bounds and expected losses help assess whether changing the list is worthwhile. This distinction matters in the public tasks, where a list can lose its optimality guarantee and still be returned by the regret-directed allocation model.

Section~\ref{sec:model} defines the allocation problem. Section~\ref{sec:algorithm} derives the stability threshold, the regret bounds and the compact model. Section~\ref{sec:calibration} develops calibration from selective responses, and Section~\ref{sec:experiments} reports the computational studies. Section~\ref{sec:discussion} discusses the operating implications. Appendices~\ref{app:proofs}--\ref{app:real-task-grid} contain proofs, experimental protocols and additional results.

\section{Related work}
\label{sec:related}
\subsection{Human review and learning to defer}
Learning to defer trains a predictor and a rule that assigns cases to a human expert. Consistent estimation \citep{mozannar2020}, differentiable triage \citep{okati2021} and complementarity learning \citep{charusaie2022} provide different ways to learn this division of work. Exact deferral algorithms offer a further computational perspective \citep{mozannar2023}, and \citet{alves2024} estimate expert error and optimize cost-sensitive routing with individual workload constraints. \citet{fang2026} represent uncertainty in the human rejector through conformal deferral sets. These studies address how to learn or assign a deferral rule. Our decision starts with a specified predictor and response process and asks how much their estimated conditional error laws can change before a proposed batch allocation loses optimality. The fixed-queue extension covers several preassigned workloads while keeping the response model for each case fixed.

The benefit of review depends on how it is carried out, since one respondent, a panel and an assisted professional can have different error distributions and costs. To align the allocation decision with the response process being evaluated, we use recorded unassisted judgments in the public evaluations, consistent with the study of human--AI complementarity \citep{steyvers2022}.

\subsection{Selective responses and distribution change}
Historical review creates a missing-outcome problem because human responses are often available only for selected cases. Under conditional missingness and overlap, inverse-propensity weighting (IPW) recovers population quantities \citep{robins1994}. Limited overlap reduces estimation precision \citep{crump2009}, while weighting can address changes in population composition when conditional mechanisms remain stable \citep{shimodaira2000}. \citet{ley2026queries} model information acquisition as a decision, with costly queries that reduce uncertainty in individual coefficients. In our setting, historical review decisions have already determined which responses are available. Using predetermined groups and known observation probabilities, we calibrate an ambiguity set around the estimated joint error laws. Its radius accounts for sampling uncertainty, while a separate allowance covers specified changes in the conditional response distributions.

\subsection{Distributionally robust optimization and minimax regret}
Wasserstein distributionally robust optimization (DRO) evaluates decisions over probability laws within a transportation budget \citep{esfahani2018,blanchet2019,gao2022,zhang2024}. \citet{kopa2025dominance} use a Wasserstein neighborhood to impose robust stochastic dominance relative to a given benchmark portfolio. Minimax regret measures opportunity loss relative to the best feasible action under each law \citep{aissi2009}. In ex-ante Wasserstein regret, the benchmark uses the law when choosing its action. \citet{cho2024} develop a tractable surrogate for this criterion. \citet{fiechtner2025} give small-radius sensitivity results, exact algorithms and a convex relaxation with a radius-dependent gap bound for max-affine losses. \citet{bitar2024} study ex-post regret, where the benchmark chooses its action after observing the realized objective coefficients. We use the ex-ante criterion and exploit the structure of finite-support transport and matroid allocation. Our results give an exact interval of radii with zero regret for a specified nominal basis and an error bound that depends on the widths of at most two benefit intervals.

Stability radii quantify when a solution stays optimal as the problem data change \citep{chakravarti1998stability,berthold2024inverse}. \citet{chassein2018stability} study when a solution remains minimax-regret optimal as the underlying uncertainty set changes. We study when a prescribed nominal basis remains optimal under every law in a given set, which gives zero worst-case regret. \citet{gordeev2001} derives matroid stability radii for direct $\ell_1$ perturbations of the weights, and \citet{kasperski2007matroid} study optimality and stability under interval and fuzzy representations. We measure perturbations by the cost of transporting probabilities among outcomes. The resulting piecewise linear costs are coupled through one budget, so an exchange can use transport in either case or both. This gives a stability threshold on the same scale as the radius calibrated from source data.

Finite-support DRO and robust combinatorial optimization provide related computational foundations. \citet{bansal2018} develop decomposition for distributionally robust binary decisions. \citet{agra2025} studies two-stage finite-support DRO with knapsack-constrained transportation ambiguity. \citet{bos2024} use Wasserstein ambiguity for stochastic knapsack arrivals. \citet{caunhye2023divergence} use piecewise linear divergence functions to obtain tractable robust stochastic formulations. Our piecewise linear functions arise from projecting a fixed transport metric onto expected benefits. For uncertainty budgets in discrete optimization, \citet{goerigk2025interdiction} study weighted budgets on adverse changes to individual items, and \citet{conde2019} studies coupled cost uncertainty in robust combinatorial regret. We use established perspective and separable convexification tools \citep{gunluk2010,udell2016}. The bound in Section~\ref{sec:finite-matroid} follows from the edge structure of the matroid base polytope after the branch formulation is lifted, tying the regret error to the specific cases involved in a possible exchange. Scenario generation provides a computational comparison under the same objective \citep{zeng2013,goerigk2025,starreveld2026}.

\section{Problem formulation}
\label{sec:model}
\subsection{Decision setting and information flow}
Given a fixed classifier, a specified human response process, historical observations and a review quota, the framework selects a subset of cases to review and bounds its worst-case regret. Calibration translates uncertainty in the estimated joint AI and human error probabilities into a shared transportation allowance. The allocation step returns an upper bound on the selected subset's worst-case regret and a lower bound on the best achievable regret. The gap between these bounds measures allocation accuracy.

For sensitivity analysis, the model can be solved at a user-specified radius. The public-task comparison uses a fixed radius grid, and additional evaluations select radii on separate validation data. Section~\ref{sec:calibration} gives the assumptions needed for a radius with a statistical coverage guarantee.
\subsection{Review benefit and capacity}
For case $i$ in a target batch of $m$ cases, let $A_i$ be the fixed AI prediction, $H_i$ the specified human prediction and $Y_i$ the reference label. Write $E_i^A=\mathbf{1}\{A_i\ne Y_i\}$ and $E_i^H=\mathbf{1}\{H_i\ne Y_i\}$. Their joint state belongs to $\mathcal S=\{00,01,10,11\}$, in that order. The conditional law $q_i$ belongs to $\Delta_4$, the set of four nonnegative probabilities summing to one. Table~\ref{tab:states} explains how each state contributes to the value of review.

\begin{table}[htbp]
\caption{Joint outcome states and their contribution to review benefit.}
\label{tab:states}
\centering
\begin{tabular}{llll}\toprule
State & AI prediction & Human judgment & Expected error-cost reduction\\\midrule
$00$ & Correct & Correct & $0$\\
$01$ & Correct & Incorrect & $-C_i$\\
$10$ & Incorrect & Correct & $C_i$\\
$11$ & Incorrect & Incorrect & $0$\\\bottomrule
\end{tabular}
\par\smallskip
\begin{minipage}{\linewidth}\footnotesize\raggedright
Note: Net review benefit subtracts the review cost $c_i$ from the error-cost reduction shown.
\end{minipage}
\end{table}

Case $i$ has symmetric error cost $C_i>0$ and known review cost $c_i\ge0$. For a binary review allocation $x$, expected total loss is
\begin{equation}
 \mathcal L(x;q)=\sum_{i=1}^m \mathbb{E}_{q_i}[C_i(1-x_i)E_i^A+x_i(C_iE_i^H+c_i)].
 \label{eq:loss}
\end{equation}
Define $v_{it}=C_i(e_A-e_H)$ for state $t=(e_A,e_H)$ and
\begin{equation}
 g_i(q_i)=\sum_t q_{it}v_{it}-c_i=C_i(q_{i,10}-q_{i,01})-c_i.
 \label{eq:gain}
\end{equation}
Then $\mathcal L(x;q)=\mathcal L(0;q)-g(q)^Tx$. Writing $p_i^A=\Pr(E_i^A=1)$ and $p_i^H=\Pr(E_i^H=1)$, the nominal benefit equals $C_i(p_i^A-p_i^H)-c_i$. The difference in marginal error rates determines this expectation, while the joint error distribution determines the cost of altering it under the chosen transportation geometry.

For review capacity $K$, the planner uses either
\begin{equation}
 \mathcal{X}_K^==\{x\in\{0,1\}^m:\mathbf{1}^Tx=K\},\qquad
 \mathcal{X}_K^\le=\{x\in\{0,1\}^m:\mathbf{1}^Tx\le K\}.
 \label{eq:quota}
\end{equation}
An exact quota requires filling the available workload, while optional capacity allows unused places when review is unhelpful. We denote the chosen planner set by $\mathcal{X}$, while the distribution-informed benchmark allocation always uses $\mathcal{X}_K^\le$. For benefit vector $g$, its value is
\begin{equation}
 V_K(g)=\max_{y\in\mathcal{X}_K^\le}g^Ty=\operatorname{Top}^{+}_K(g),
 \label{eq:oracle}
\end{equation}
the sum of the $K$ largest positive review benefits. The comparator knows the conditional benefit vector and retains the same operational capacity. Per-case results divide total loss or regret by $m$.

\subsection{Transportation distance between joint error distributions}
For states $s=(e_A,e_H)$ and $t=(e'_A,e'_H)$, with $w_A,w_H>0$ and $w_J\ge0$, set
\begin{align}
 d(s,t)={}&w_A|e_A-e'_A|+w_H|e_H-e'_H|\\
 &+w_J|\mathbf{1}\{e_A\ne e_H\}-\mathbf{1}\{e'_A\ne e'_H\}|.
 \label{eq:metric}
\end{align}
The first two terms ensure a metric, and the disagreement term changes the cost of moves into or out of states in which AI and human correctness differ. These weights express the planner's sensitivity to changes in the error mechanism. The shared-budget experiments fix $(w_A,w_H,w_J)=(1,1.3,0.25)$ before evaluation. The independent casewise comparison in Appendix~\ref{app:additional} uses $(1,1,0.25)$ and is reported separately.

The Wasserstein distance between estimated law $\widehat q_i$ and law $q_i$ is
\begin{equation}
 \mathsf{W}_d(\widehat q_i,q_i)=\min_{T_i\ge0}
 \left\{\sum_{s,t}d(s,t)T_{ist}:\sum_tT_{ist}=\widehat q_{is},\ \sum_sT_{ist}=q_{it}\right\}.
 \label{eq:transport}
\end{equation}
The variable $T_{ist}$ is the probability moved from estimated state $s$ to possible deployment state $t$. Its row sums reproduce the estimated distribution, and its column sums give the deployment distribution.

\subsection{Shared ambiguity set and minimax-regret objective}
Let $a_i>0$ be predetermined case weights with $\sum_i a_i=1$. The shared-budget set is
\begin{equation}
 \mathcal{Q}_R=\left\{(q_i)_{i=1}^m:q_i\in\Delta_4,\ \sum_i a_i\mathsf{W}_d(\widehat q_i,q_i)\le R\right\}.
 \label{eq:shared}
\end{equation}
With equal weights, $R$ is an average allowance for changes in conditional error laws, and those changes can concentrate on a subset of the batch. The additive expected loss permits dependence among realized outcomes without requiring a joint probability model across all cases.

For comparison, the rectangular model is
\begin{equation}
 \mathcal{Q}_{\rm rect}(\rho)=\prod_i\{q_i\in\Delta_4:\mathsf{W}_d(\widehat q_i,q_i)\le\rho_i\}.
 \label{eq:rect}
\end{equation}
The product with $\rho_i=R/a_i$ contains $\mathcal{Q}_R$ because it combines the shared set's individual projections and lets every case spend its full projected allowance simultaneously. A product with equal radii $R$ instead constrains every case separately and is contained in the equal-weight shared set. These comparisons encode different joint restrictions even when their scalar radius labels agree.

For a proposed allocation, define
\begin{equation}
 \mathcal{R}_R(x)=\max_{q\in\mathcal{Q}_R}\{V_K(g(q))-g(q)^Tx\},\qquad
 r_R^*=\min_{x\in\mathcal{X}}\mathcal{R}_R(x).
 \label{eq:regret}
\end{equation}
The inner maximization evaluates a fixed policy against the best same-capacity allocation for each admissible error law, and the outer minimization chooses the policy with the smallest worst-case regret. Compactness ensures that the maxima exist. Both policies are compared using expected conditional benefits for the specified human response process.

\section{Solution method}
\label{sec:algorithm}
\label{sec:projection}
We start with a fixed list and ask how much transportation would make a competing exchange profitable. We then specialize the calculation to joint AI and human errors and evaluate alternatives by worst-case regret. Appendix~\ref{app:iterative} gives the scenario generation benchmarks.

\subsection{Exchange costs and stability of a nominal list}
\label{sec:exchange-stability}
We allow each case to have a finite set of outcomes. The review application uses four joint error states. Additional states can represent different levels of error severity.

For case $i$, let $\mathcal S_i$ be a finite outcome set, $d_i$ a metric on $\mathcal S_i$, and $\widehat q_i$ the nominal law. The review benefit is $g_i(q_i)=v_i^Tq_i-c_i$, where $v_i$ gives the benefit by outcome and $c_i$ is the review cost. Its physical range is $I_i=[\min_t v_{it}-c_i,\max_t v_{it}-c_i]$. Write $\widehat g_i=v_i^T\widehat q_i-c_i$. Let $\psi_i(g)$ be the least transportation cost from $\widehat q_i$ to any law with benefit $g$. Finite support makes $\psi_i$ convex and piecewise linear on $I_i$, with minimum zero at $\widehat g_i$. The shared budget $R$ therefore gives the attainable benefit set
\[
 \mathcal G_R=\left\{g\in\prod_i I_i:\sum_i a_i\psi_i(g_i)\le R\right\}.
\]
Each component has its own transport plan. Combining least-cost plans attains any vector in this set, and every feasible collection of plans pays at least the indicated sum. The case weights $a_i$ are positive and sum to one.

Let $\mathcal B$ be the bases of a matroid on the cases, and let $P_{\mathcal B}=\operatorname{conv}\{\mathbf{1}_S:S\in\mathcal B\}$. The planner and the distribution-informed benchmark both choose bases. A single fixed quota gives a uniform matroid. If cases are divided into queues with separate fixed quotas, a basis of the partition matroid contains exactly the prescribed number from each queue. For a benefit vector $g$, write $V_{\mathcal B}(g)=\max_{y\in P_{\mathcal B}}g^Ty$ and set
\[
 \mathcal{R}_R^{\mathcal B}(x)=\max_{g\in\mathcal G_R}
       \{V_{\mathcal B}(g)-g^Tx\},\qquad x=\mathbf{1}_S,\ S\in\mathcal B .
\]
For basis $S$, a feasible exchange replaces $i\in S$ with $j\notin S$ and yields another basis. An exchange is relevant if $\max I_j>\min I_i$, so its gain can be strictly positive. Define
\begin{equation}
 \tau_{\mathcal B}(S)=
 \min_{\substack{(i,j)\ {\rm feasible}\\{\rm and\ relevant}}}\ 
 \min_{z\in I_i\cap I_j}\{a_i\psi_i(z)+a_j\psi_j(z)\},
 \label{eq:matroid-radius}
\end{equation}
with the outer minimum equal to $+\infty$ if there are no relevant exchanges.

\begin{theorem}[Stability under matroid quotas]
\label{thm:matroid-stability}
Suppose $S$ maximizes the sum of nominal benefits over $\mathcal B$. Each relevant feasible exchange in~\eqref{eq:matroid-radius} has a nonempty overlap $I_i\cap I_j$. The list has $\mathcal{R}_R^{\mathcal B}(\mathbf{1}_S)=0$ exactly when $R\le\tau_{\mathcal B}(S)$. For every $R>\tau_{\mathcal B}(S)$, a single feasible exchange strictly improves $S$ at some admissible law. If $S$ is suboptimal at the center, it has positive regret at every radius.
\end{theorem}

For partition quotas, only within-queue exchanges enter~\eqref{eq:matroid-radius}. Enumerating them requires at most $|S|(m-|S|)$ pair checks. Each boundary cost uses a one-dimensional piecewise linear function and can be computed from its breakpoints and interval endpoints. The exchange criterion follows from the edge structure of matroid base polytopes \citep{gelfand1987}. Appendix~\ref{app:matroid-proof} proves the radius formula and shows how the same edge structure controls the computational error.

\par\textbf{When does a linear benefit cost give the same exchange?}
Fix a relevant exchange $(i,j)$ with nominal gap $\Delta=\widehat g_i-\widehat g_j>0$. To close the gap, reduce the selected benefit by $u$ and raise the competing benefit by $v$. Write
\[
 f(u)=a_i\psi_i(\widehat g_i-u),\qquad h(v)=a_j\psi_j(\widehat g_j+v).
\]
Their domains extend from zero to the respective physical endpoints. The feasible splits form
\[
D=\{(u,v):u+v=\Delta,\ u\in\operatorname{dom} f,\ v\in\operatorname{dom} h,\ u,v\ge0\}.
\] Convexity and the zero costs at the nominal benefits allow the common benefit in~\eqref{eq:matroid-radius} to be restricted to $[\widehat g_j,\widehat g_i]$: moving a tie outside this interval back to the nearer endpoint weakly reduces both costs. Thus $r_{ij}=\min_D [f(u)+h(v)]$.

Let $p$ and $q$ be the initial right slopes of $f$ and $h$. Let $b_f$ and $b_h$ be the largest feasible changes for which $f(u)=pu$ and $h(v)=qv$, respectively. For a direction with domain $\{0\}$, set its slope and length to zero. The linear approximation retains the same physical limits and prices the entire change at the initial rates.

\begin{proposition}[Exactness of initial marginal costs]
\label{prop:linear-exchange}
Let $r_{ij}^{\rm lin}=\min_D(pu+qv)$. Then $r_{ij}^{\rm lin}\le r_{ij}$, with equality exactly when some minimizer of the linear problem satisfies $u\le b_f$ and $v\le b_h$. In particular, if both directions have the same initial slope, the linear cost is exact if and only if $\Delta\le b_f+b_h$.
\end{proposition}
\begin{proof}
Convexity gives $f(u)\ge pu$ and $h(v)\ge qv$. A linear minimizer within both initial segments attains its linear cost under transport. Conversely, if the minima agree, any transport minimizer on the compact set $D$ attains the linear minimum, and both inequalities must be equalities there. When $p=q$, every feasible split minimizes the linear cost. The two initial segments can close the gap precisely when their lengths sum to at least $\Delta$.
\end{proof}

\begin{example}[Which case first challenges the nominal choice?]
\label{ex:first-challenger}
Three equally weighted cases compete for one review. All have outcome benefits $(0,0.5,0.6,1)$ and unit transport cost between distinct states. In this order, their nominal probabilities are
\[
 \widehat q_A=(0,0,0.975,0.025),\quad
 \widehat q_B=(0.02,0.98,0,0),\quad
 \widehat q_C=(0.55,0,0,0.45).
\]
Their expected benefits are $0.61$, $0.49$ and $0.45$, so the nominal list selects A. Each relevant direction can initially change expected benefit by one unit per unit of mass moved. With the common weight $1/3$, the linear model first reaches a tie with B at $0.12/3=0.04$.

For an A--B tie, moving A's mass at benefit one down to zero and B's mass at zero up to one closes $0.045$ of the gap. The remaining $0.075$ is cheapest to close through A. Each unit moved from $0.6$ to zero lowers its benefit by $0.6$, whereas moving B's remaining mass up to one raises its benefit by $0.5$. The boundary cost is $(0.045+0.075/0.6)/3=0.17/3$. Case C has enough mass at zero to close its entire $0.16$ gap at the initial rate. Its boundary cost is $0.16/3$, the least possible since one unit of mass can change benefit by at most one. Thus C reaches a tie first. At $R=0.05$, transport still certifies A for every admissible law, while the linear model admits a strict improvement by B.
\end{example}

The example isolates the effect of the nominal probability masses while holding the outcome values and ground metric fixed across cases. For direct $\ell_1$ weight perturbations \citep{gordeev2001}, marginal costs stay constant within the allowed range. Proposition~\ref{prop:linear-exchange} identifies the part of that range over which the same calculation gives the transport boundary for a specified pair.

\subsection{Exact reformulation in review-benefit space}
Several joint error distributions can yield the same expected benefit. To determine whether that benefit is feasible under the shared budget, we need only the least cost of transporting the center to one of those distributions. For $-C_i-c_i\le g\le C_i-c_i$, define
\begin{equation}
 \psi_i(g)=\min_{T_i\ge0}\left\{\sum_{s,t}d(s,t)T_{ist}:
 \sum_tT_{ist}=\widehat q_{is},\ \sum_{s,t}v_{it}T_{ist}=g+c_i\right\}.
 \label{eq:psi}
\end{equation}
The minimum cost of attaining net benefit $g$ is finite throughout the physical benefit range. The cost function is convex and piecewise linear, with $\psi_i(\widehat g_i)=0$ at $\widehat g_i=g_i(\widehat q_i)$.

Define a finite set of dual slopes
\begin{equation}
 \Lambda_i=\{0\}\cup\left\{\frac{d(s,t)-d(s,u)}{v_{it}-v_{iu}}:
 s,t,u\in\mathcal S,\ v_{it}\ne v_{iu}\right\},
 \label{eq:slopes}
\end{equation}
and $\beta_i(\lambda)=\sum_s\widehat q_{is}\min_t\{d(s,t)-\lambda v_{it}\}$.
\begin{theorem}[Finite-slope transportation projection]
\label{thm:projection}
For every benefit in its physical range,
\begin{equation}
 \psi_i(g)=\max_{\lambda\in\Lambda_i}\{\lambda(g+c_i)+\beta_i(\lambda)\}.
 \label{eq:finitepsi}
\end{equation}
The exact benefit image of $\mathcal{Q}_R$ is
\begin{equation}
 \mathcal G_R=\left\{g:-C_i-c_i\le g_i\le C_i-c_i,\ \sum_i a_i\psi_i(g_i)\le R\right\}.
 \label{eq:gainimage}
\end{equation}
Consequently, $\mathcal{R}_R(x)=\max_{g\in\mathcal G_R}\{V_K(g)-g^Tx\}$.
\end{theorem}
The proof is given in Appendix~\ref{app:proofs}.

Equation~\eqref{eq:gainimage} retains exactly the benefit vectors attainable by admissible error distributions, replacing each sixteen-variable transportation matrix with a scalar cost function. With fixed four-state support, the number of candidate slopes per case is bounded by a constant, so constructing the lines takes $O(m)$ work. The implementation preserves the exact affine envelope by discarding only lines that are inactive throughout the physical benefit range.

The physical bounds $\ell_i=-C_i-c_i$, $u_i=C_i-c_i$ always apply. Sharper bounds follow from transport-ball endpoints or from the Lipschitz constant
$M_i=\max_{s\ne t}|v_{is}-v_{it}|/d(s,t)$:
\begin{equation}
 \ell_i=\max\{-C_i-c_i,\widehat g_i-M_iR/a_i\},\qquad
 u_i=\min\{C_i-c_i,\widehat g_i+M_iR/a_i\}.
 \label{eq:bounds}
\end{equation}
These endpoints safely bound feasible benefits and are used identically in the matched computational comparisons. Exact casewise extrema can also be computed from transportation balls.

\begin{figure}[htbp]
\centering\includegraphics[width=\linewidth]{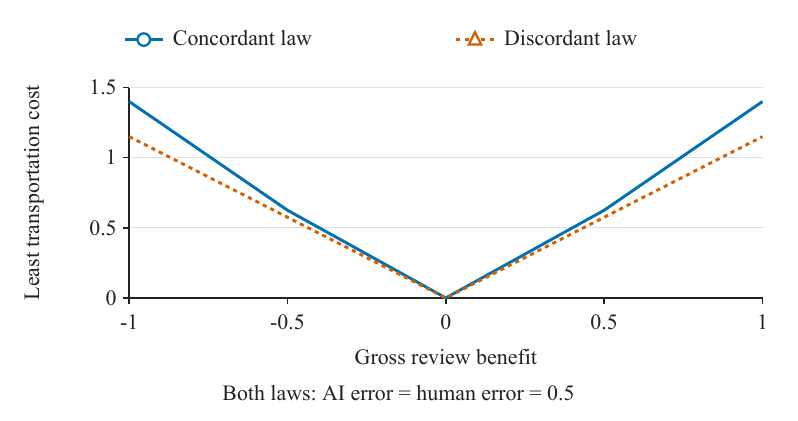}
\caption{Minimum transportation cost at each attainable gross benefit for two joint error laws with identical marginal error probabilities. The metric is fixed at $(1,1.3,0.25)$.}
\label{fig:geometry}
\end{figure}

\begin{example}[Joint errors at identical marginal accuracy]
\label{ex:geometry}
Take $C_i=1$, $c_i=0.02$ and the principal metric. The laws $(0.5,0,0,0.5)$ and $(0,0.5,0.5,0)$ both have AI and human error probabilities $0.5$ and nominal net benefit $-0.02$. For small positive transportation radii, their largest gross benefit increases are $0.8\rho$ and $0.8696\rho$, respectively. For the first law, moving mass from $00$ to $10$ costs $1.25$ per unit of gain, while for the second, moving $01$ mass to $10$ costs $2.3$ for two units of gain. Figure~\ref{fig:geometry} shows how the complete cost functions differ despite identical marginal accuracies.
\end{example}

\subsection{When does the nominal review list remain optimal?}
\label{sec:stability}
Before solving the full allocation model, we can use the projected transportation costs to determine how much the conditional laws may change while the proposed review list remains optimal for every admissible law. The resulting threshold is an optimality stability radius in the sense of sensitivity analysis for combinatorial optimization \citep{chassein2018stability}, with perturbation size measured by the shared transportation expenditure in~\eqref{eq:gainimage}.

Let $S=\{i:x_i=1\}$ be a feasible review list and $s=|S|$. Under the optional benchmark, dropping an $i\in S$ gives a gain of $-g_i$, adding a $j\notin S$ when $s<K$ gives $g_j$, and exchanging an $i\in S$ for a $j\notin S$ gives $g_j-g_i$. Write $M(S)$ for this collection of linear gain functions and set $I_i=[-C_i-c_i,C_i-c_i]$. A move is relevant if its gain can be strictly positive on $\prod_i I_i$. For an exchange, this requires the largest physical benefit of $j$ to exceed the smallest physical benefit of $i$, since a move that only ties the list leaves its value unchanged.

Suppose $S$ is benchmark optimal at the center $\widehat g$. A relevant drop costs $a_i\psi_i(0)$ at the boundary and a relevant addition costs $a_j\psi_j(0)$. The boundary cost of a relevant exchange is
\begin{equation}
 r_{ij}=\min_{z\in I_i\cap I_j}
       \{a_i\psi_i(z)+a_j\psi_j(z)\}.
 \label{eq:stability-exchange}
\end{equation}
Define $R_{\rm stab}(S)$ as the smallest of all relevant boundary costs, with the minimum over an empty collection taken as $+\infty$.

\begin{theorem}[Exact stability radius of a review list]
\label{thm:stability}
For a list $S$ that is benchmark optimal at the center, $\mathcal{R}_R(x)=0$ if and only if $0\le R\le R_{\rm stab}(S)$. If $R_{\rm stab}(S)$ is finite, every $R>R_{\rm stab}(S)$ admits a law and a single feasible move that strictly improves the list. A list that is suboptimal for the benchmark at the center has positive regret for every $R\ge0$. The same results hold for an exact-size benchmark with $|S|=K$ and the move collection restricted to exchanges.
\end{theorem}

As shown in Appendix~\ref{app:stability-proof}, evaluating~\eqref{eq:stability-exchange} requires only the endpoints of the overlapping interval and the breakpoints of the two scalar cost functions within it. With fixed four-state support, computing all boundary costs takes $O(m+s(m-s))$ work once the envelopes have been built. Thus a positive stability radius directly certifies the center list without solving the full allocation problem inside that radius. When a valid source-based radius lies within $R_{\rm stab}(S)$, the certificate holds on the simultaneous coverage event under the calibration assumptions in Section~\ref{sec:calibration}. This controls the probability of an incorrect certificate without conditioning on issuance. Above the threshold, the witness identifies a law under which the list can lose optimality. Whether to replace the list then depends on the regret and operating loss of the available alternatives.

When an exact planner quota forces cases with negative center benefits onto the list, the optional benchmark can leave that capacity unused. The list then has positive regret at the center and no radius of zero regret, a distinction that matters when comparing review quotas.

\par\textbf{A sensitivity model with common laws within groups.}
The threshold calculation also applies when cases are partitioned into groups and share one nominal center, uncertain law, ground metric and pair of review and error costs per group. With group weight $A_h=\sum_{i\in h}a_i$, changing the common benefit to $z$ costs $A_h\psi_h(z)$, where $\psi_h$ is computed from the group center. Exchanges within a group have zero gain everywhere and can be omitted, while the remaining exchange and sign tests use the same boundary costs with group weights. The proof of Theorem~\ref{thm:stability} applies in the group benefit space, with one cost per group. For centers defined by groups, the common-law model restricts the casewise model at the same radius, so its stability radius is at least as large. The calibration experiment separately compares both models because group stability requires a common deployment law and common costs within each group.

\subsection{Perspective reformulation for fixed-policy evaluation}
For a fixed review policy, worst-case evaluation finds an admissible benefit vector and the best competing allocation under that vector. The benchmark can select a case or leave it unselected, and we assign a separate benefit and transportation cost to each branch. An inactive branch has zero benefit and cost, while a fully active branch uses the original cost function. For fractional selections, benefit and cost scale together with the branch weight. This perspective reformulation \citep{gunluk2010} tightens the relaxation that allows the competing allocation to select fractions of cases.

Let $y_i$ indicate selection by the distribution-informed benchmark, $p_{i1}=y_i$ and $p_{i0}=1-y_i$. Write $D=\max_{s,t}d(s,t)$ for the largest distance between error states. For $b\in\{0,1\}$, introduce scaled benefits $h_{ib}$ and transportation costs $t_{ib}$. Impose
\begin{align}
 \ell_i p_{ib}&\le h_{ib}\le u_i p_{ib},\qquad 0\le t_{ib}\le Dp_{ib},\label{eq:perspbounds}\\
 t_{ib}&\ge\lambda(h_{ib}+c_i p_{ib})+\beta_i(\lambda)p_{ib}
       \quad(\lambda\in\Lambda_i),\label{eq:perspcost}\\
 \sum_i a_i(t_{i0}+t_{i1})&\le R,\qquad \sum_i y_i\le K.\label{eq:perspcoupling}
\end{align}
The objective $\sum_i[(1-x_i)h_{i1}-x_i h_{i0}]$ adds the benefit of cases reviewed only by the competing allocation and subtracts the benefit of cases reviewed only by the fixed policy. The diameter cap is valid because every distribution on the four states lies within transportation distance $D$ of its center. Binary $y$ yields an exact mixed-integer linear program (MILP) with $5m$ variables, while allowing $y$ to vary in $[0,1]$ gives a linear programming (LP) relaxation with optimal value $U_R(x)$.

\begin{theorem}[Exact evaluation and stronger relaxation]
\label{thm:perspective_exact}
With valid benefit endpoints $\ell_i,u_i$, the binary two-branch model evaluates $\mathcal{R}_R(x)$ exactly. Its continuous relaxation gives a worst-case upper bound at least as tight as the scalar gain-cost relaxation using the same endpoints.
\end{theorem}
The full transportation and scalar gain-cost formulations in Appendix~\ref{app:baselines} provide computational baselines for the same uncertainty set. The two-branch model uses $5m$ variables, compared with $19m$ for full transportation and $4m$ for scalar gain cost, and its advantage comes from a stronger relaxation.

\subsection{Structure and error bound of the continuous relaxation}
Each case has its own two-branch decision block, with only the transportation budget and the benchmark capacity coupling decisions across cases. In keeping with convexification bounds for separable problems with few coupling constraints \citep{udell2016}, this structure limits the number of partially selected cases needed in an optimal continuous evaluation.
\begin{theorem}[Two fractional benchmark choices]
\label{thm:blocks}
An extreme optimal solution of the two-branch relaxation has at most two fractional benchmark choices. Hence an optimal relaxed solution can be chosen with all other $y_i$ equal to zero or one.
\end{theorem}
An extreme solution is a vertex of the feasible region. The proof counts the independent directions in the casewise decision blocks and shows that the two shared constraints can keep at most two blocks fractional. Appendix~\ref{app:proofs} gives the full argument.

\begin{corollary}[A batch-size-independent regret error bound]
\label{thm:perspective}
For integer review quota $K$, let $I_2$ index the two largest endpoint widths, or all cases when $m<2$, and define
\begin{equation}
 \varepsilon=\frac14\sum_{i\in I_2}(u_i-\ell_i).\label{eq:globalgap}
\end{equation}
The relaxed evaluator satisfies
\begin{equation}
 0\le U_R(x)-\mathcal{R}_R(x)\le\varepsilon.\label{eq:perspgap}
\end{equation}
For an extreme optimal solution, the benefits $g_i=h_{i0}+h_{i1}$ belong to the shared uncertainty set and also satisfy
\begin{equation}
 U_R(x)-[V_K(g)-x^Tg]
 \le\sum_{i:\,0<y_i<1}y_i(1-y_i)(u_i-\ell_i).\label{eq:posteriorgap}
\end{equation}
At $R=0$, relaxed evaluation is exact.
\end{corollary}
Only two benefit widths $u_i-\ell_i$ enter the global error bound. With bounded error costs, the total bound therefore stays bounded as $m$ increases, and its per-case value decreases as $m^{-1}$. The solution-specific bound can be tighter because it uses the actual fractional choices. These guarantees apply to uniform cardinality capacity, and Appendix~\ref{app:duration} gives the exact-model extension for unequal review durations.

\subsection{A compact formulation for minimizing the perspective upper bound}
\label{sec:compact}
From the upper affine envelope in~\eqref{eq:finitepsi}, form a finite set $G_i$ containing the endpoints $\ell_i,u_i$ and every active kink of $\psi_i$ between them. The fixed cost at each support point is $\psi_i(g)$.

\begin{theorem}[Compact formulation for the upper-bound problem]\label{thm:compact}
For $R\ge0$, $a_i>0$, probability centers, valid common endpoints and optional integer benchmark capacity $K$, the minimum $s_R^*=\min_{x\in\mathcal{X}}U_R(x)$ equals
\begin{align}
 \min_{x\in\mathcal{X},\theta,\eta\ge0,\zeta\in\mathbb R^m}\quad
 &\theta R+\eta K+\sum_i\zeta_i,\label{eq:compact}\\
 \zeta_i&\ge-x_ig-\theta a_i\psi_i(g)\quad(g\in G_i),\nonumber\\
 \zeta_i&\ge(1-x_i)g-\eta-\theta a_i\psi_i(g)\quad(g\in G_i).\nonumber
\end{align}
This MILP has $m$ binary and $m+2$ continuous variables, with $2\sum_i|G_i|+1$ rows before optional symmetry constraints. For fixed $x$, its LP value equals $U_R(x)$.
\end{theorem}
The nonnegative multipliers price the shared transportation allowance and optional benchmark capacity. The unrestricted variable $\zeta_i$ bounds the branch reward for case $i$ after subtracting the charges, so its value can be negative. We first apply strong LP duality at fixed $x$, then minimize jointly over the policy and dual variables to obtain~\eqref{eq:compact}. The compact model thus minimizes $U_R(x)$, the upper bound supplied by the perspective relaxation for policy $x$.

Let $L_U$ be a solver lower bound for $s_R^*$ and $B$ the objective at any feasible dual point with returned policy $x$. Corollary~\ref{thm:perspective} gives
\begin{equation}
 \max\{0,L_U-\varepsilon\}\le r_R^*\le\mathcal{R}_R(x)\le U_R(x)\le B.\label{eq:surrogatecertificate}
\end{equation}
Setting each $\zeta_i$ to the maximum of its support rows gives a feasible dual objective, and exact fixed-policy evaluation can tighten the upper bound. Coincident bounds on $s_R^*$ establish that the policy minimizes $U_R$, and coincident bounds on $r_R^*$ establish that it minimizes original worst-case regret. Exact solution of~\eqref{eq:compact} gives an $\varepsilon$-optimal original policy.

The compact model and scenario generation minimize the same perspective upper bound. Appendix~\ref{app:iterative} describes the iterative method, including exact separation and its guarantees when a solve is interrupted. Section~\ref{sec:allocation_r3} compares the two allocation methods on paired inputs.

If cases have identical model data $(\widehat q_i,a_i,c_i,C_i)$ and implied endpoints, ordering their binary decisions removes equivalent policies without changing the optimum. Appendix~\ref{app:compact_proof} proves the formulation, support construction and exact-input symmetry.

\subsection{Comparing objectives under the same uncertainty model}
We compare nominal expected loss, worst expected loss and worst regret with the same centers, ground metric, radius and quota. Nominal allocation ranks $\widehat g_i$, whereas worst expected loss minimizes $\max_{q\in\mathcal{Q}_R}\sum_i L_i(x_i,q_i)$. Here $L_i(x_i,q_i)=\mathbb{E}_{q_i}[C_i(1-x_i)E_i^A+x_i(C_iE_i^H+c_i)]$ is the expected loss for case $i$ and includes the uncertain AI loss before any intervention. The transportation model gives the following MILP.
\begin{align}
 \min_{x\in\mathcal{X},\,\theta\ge0,\,\alpha}\quad
 &\sum_i c_i x_i+\theta R+\sum_{i,s}\widehat q_{is}\alpha_{is},\label{eq:worstloss}\\
 \alpha_{is}+\theta a_i d(s,t)&\ge
 C_i[(1-x_i)e_A(t)+x_i e_H(t)]\quad(i,s,t).\nonumber
\end{align}
Here $e_A(t)$ and $e_H(t)$ are the error indicators in state $t$, and the $\alpha_{is}$ are unrestricted. The worst-regret objective controls the loss difference relative to a distribution-informed allocation with the same capacity. We evaluate both operational loss and worst regret for all criteria under the same shared ambiguity set.

\subsection{Regret bounds for matroid quotas}
\label{sec:finite-matroid}
Use the two-branch constraints~\eqref{eq:perspbounds}--\eqref{eq:perspcost}, with $D_i=\max_{s,t}d_i(s,t)$ in place of $D$. Retain the transportation budget in~\eqref{eq:perspcoupling} and replace the benchmark capacity row by $y\in P_{\mathcal B}$. Let $U_R^{\mathcal B}(x)$ be the resulting LP value. The valid intervals $[\ell_i,u_i]\subseteq I_i$ may be the full benefit ranges or tighter bounds that retain $\mathcal G_R$. Set $\varepsilon_{\mathcal B}$ to one quarter of the sum of the two largest interval widths, using all widths if fewer than two exist.

\begin{theorem}[Relaxation bound under matroid quotas]
\label{thm:matroid-gap}
For every fixed planner basis $x$, restricting the benchmark variables to binary values gives an exact formulation of $\mathcal{R}_R^{\mathcal B}(x)$. Every vertex of the relaxation has at most two fractional benchmark choices. At an optimal vertex, $g_i=h_{i0}+h_{i1}$ gives
\begin{equation}
 0\le U_R^{\mathcal B}(x)-\mathcal{R}_R^{\mathcal B}(x)
 \le U_R^{\mathcal B}(x)-[V_{\mathcal B}(g)-g^Tx]
 \le \sum_{i:\,0<y_i<1}y_i(1-y_i)(u_i-\ell_i)
 \le \varepsilon_{\mathcal B}.
 \label{eq:matroid-error}
\end{equation}
At $R=0$, the relaxation is exact. If the widths are bounded uniformly in $m$, the total error bound is independent of batch size.
\end{theorem}

The benchmark polytope can have many quota inequalities. The two-choice result follows from imposing the single transportation budget on the two-branch formulation with the full base polytope. Before imposing the budget, a lifted edge either keeps the benchmark fixed or projects to a single basis exchange. Cutting that edge by the budget can therefore leave at most two fractional choices. Low-dimensional faces also control fractional choices when budget rows act directly on a matroid polytope \citep{grandoni2014}. Here the transportation budget acts on the lifted variables, and the face projection transfers this control to the benchmark. More generally, if adjacent vertices of a binary benchmark polytope differ in at most $k$ positions, the same projection argument gives at most $k$ fractional benchmark choices after one budget cut. The regret error is then bounded by one quarter of the sum of the $k$ largest benefit widths.

At a relaxation vertex with fractional benchmark entries, the two fractions are complementary because the endpoints of the projected edge differ by one exchange. Let $E_{\mathcal B}$ contain every pair that can be exchanged in some basis and let $w_i=u_i-\ell_i$. The bound $\varepsilon_{\mathcal B}$ in~\eqref{eq:matroid-error} can be sharpened to
\begin{equation}
 \varepsilon_{\rm ex}=\tfrac14\max_{(i,j)\in E_{\mathcal B}}(w_i+w_j),
 \label{eq:exchange-error}
\end{equation}
with a zero bound when $E_{\mathcal B}$ is empty. Under partition quotas, take the two largest widths in each queue $\mathcal I_h$ with $0<K_h<|\mathcal I_h|$, where $K_h$ is its quota. The largest within-queue sum gives the exchange-aware bound after division by four. This can improve the bound when the two largest widths in the batch belong to different queues.

\begin{example}[The error bound can be attained at the stability threshold]
\label{ex:matroid-sharp}
Consider two cases and a quota of one. Each case has two states at unit distance, with net benefits zero and one. The nominal benefit vector is $(1,0)$ and the weights are $a_1=a_2=1/2$. The corresponding transport costs are $\psi_1(g_1)=1-g_1$ and $\psi_2(g_2)=g_2$ on $[0,1]$. The exchange first ties at cost $1/2$, which is the stability threshold. At $R=1/2$, the budget implies $g_2\le g_1$, so the nominal choice of case one has zero exact regret.

In the relaxation, set $y_1=y_2=1/2$. Use benefit one in each selected branch and zero in each unselected branch, before scaling by the branch weights. The total transportation cost is $1/2$ and the relaxed regret is $1/2$, attaining~\eqref{eq:exchange-error}. Thus the exact exchange threshold can certify stability even when the relaxation has a positive gap.
\end{example}

The upper bound can also be evaluated using a maximum-weight basis computation. Let $G_i$ contain the endpoints and active kinks of $\psi_i$ on $[\ell_i,u_i]$, and for $b\in\{0,1\}$ define
\[
 F_{ib}(\theta;x)=\max_{g\in G_i}\{(b-x_i)g-\theta a_i\psi_i(g)\}.
\]
Dualizing the transportation budget gives a convex piecewise linear problem in one price $\theta$
\begin{equation}
 U_R^{\mathcal B}(x)=
 \min_{\theta\ge0}\left\{\theta R+\sum_i F_{i0}(\theta;x)
 +\max_{S\in\mathcal B}\sum_{i\in S}[F_{i1}(\theta;x)-F_{i0}(\theta;x)]\right\}.
 \label{eq:matroid-price}
\end{equation}
The inner problem is a maximum-weight basis problem at each price. Under partition quotas, it selects the prescribed number of highest weights in each queue. For exact regret, one can first fix a competing basis and minimize over the transportation price, then maximize over competing bases. Reversing that order gives precisely~\eqref{eq:matroid-price}, by the same minimax interchange used by \citet{cho2024}. The lifted formulation thus gives an explicit representation of that bound for this setting, with its error controlled by~\eqref{eq:matroid-error}. The compact model~\eqref{eq:partition-compact} dualizes the exact quotas $\sum_{i\in\mathcal I_h}y_i=K_h$ with one unrestricted price $\eta_h$ for each of the $H$ queues. It replaces $\eta K$ in~\eqref{eq:compact} with $\sum_h K_h\eta_h$ and uses $\eta_{h(i)}$ for the selected branch of each case $i$ in queue $h(i)$. The formulation has $m$ binary variables, $m+H+1$ continuous variables and $2\sum_i|G_i|$ support inequalities. Solving it exactly gives an $\varepsilon_{\rm ex}$-optimal policy for original minimax regret under fixed partition quotas, by~\eqref{eq:exchange-error}. Appendix~\ref{app:matroid-proof} gives the formulation and the bound translation for interrupted solves.

\section{Calibration from selectively observed responses}
\label{sec:calibration}
We calibrate the radius from historical data by counting all opportunities to observe human responses, including unselected cases, and adjusting for the probability of selection. The analysis assumes predetermined source strata and known positive observation probabilities. Larger samples and higher minimum observation probabilities usually give smaller radii.
\subsection{Estimating joint errors from selected responses}
Predetermine $H$ source strata and their correspondence to the target batch. In source stratum $h$, there are $n_h$ independent opportunities to observe a joint state $S_{hj}$. Let $Z_{hj}$ be observed source covariates and $O_{hj}$ indicate whether the human response is recorded. Suppose
\begin{equation}
 O_{hj}\perp S_{hj}\mid Z_{hj},\qquad
 e_h(Z_{hj})=\Pr(O_{hj}=1\mid Z_{hj})\ge\underline e_h>0.
 \label{eq:missing}
\end{equation}
The known observation probability, or propensity, can vary within a stratum, allowing review to depend on covariates associated with the joint errors. The source stratum law $q_h$ is the marginal joint-state distribution under the defined source information set.

Define the Horvitz--Thompson category estimates and their normalized center by
\begin{equation}
 A_{hs}=\frac1{n_h}\sum_{j=1}^{n_h}\frac{O_{hj}\mathbf{1}\{S_{hj}=s\}}{e_h(Z_{hj})},\quad
 A_h=\sum_s A_{hs},\quad \widehat q_{hs}=A_{hs}/A_h.
 \label{eq:ipw}
\end{equation}
When $A_h=0$, use any fixed probability vector together with the calibration method's full-diameter fallback. The concentration calculation uses $n_h$, which counts all observation opportunities, including those without a recorded human response.

For each target case in stratum $h(i)$, we use the estimated center $\widehat q_i=\widehat q_{h(i)}$ and assume that its conditional law satisfies $\mathsf{W}_d(q_i^*,q_{h(i)})\le\delta_i$. The allowance $\delta_i$ covers specified within-stratum heterogeneity and conditional source-to-target change. Its size requires external information or an explicit deployment assumption. Changes in stratum composition alone enter through the target weights.

\subsection{From simultaneous coverage to a regret guarantee}
Let $D=\max_{s,t}d(s,t)$ be the largest distance between error states. Suppose that, with probability at least $1-\alpha$, every source law lies within distance $\rho_h$ of its stratum center. The target allowance is
\begin{equation}
 R=\sum_i a_i\min\{D,\rho_{h(i)}+\delta_i\}.\label{eq:calradius}
\end{equation}
The triangle inequality places the target laws in $\mathcal{Q}_R$ on this event. Consequently every feasible, potentially data-selected allocation satisfies
\[
 V_K(g(q^*))-g(q^*)^Tx\le\mathcal{R}_R(x).
\]
Because coverage is simultaneous, the same regret bound applies even when we select the allocation using these data. Target composition enters through the case weights, and $\delta_i$ accounts for within-group variation or changes in the conditional law. Calibrating the radius with a probability guarantee requires the stated sampling and target assumptions. The public studies evaluate a fixed sensitivity grid and a separate validation-selected setting empirically.

For variance-sensitive calibration, we assume that observation opportunities are independent and identically distributed within each predetermined stratum. We construct an empirical Bernstein (EB) probability region using the sample variance of the weighted category observations and the constraint that the four probabilities sum to one \citep{maurer2009}. The radius is the greatest transportation distance from the estimated center to a distribution in this region. Proposition~\ref{prop:bernstein} establishes simultaneous source coverage. The full construction and the two alternatives, the diameter-Hoeffding bound and the Hoeffding probability region, appear in Appendix~\ref{app:calibration}. The end-to-end comparison applies all three methods to the same source observations.

\section{Computational experiments}
\label{sec:experiments}
\subsection{Evaluation questions and comparison methods}
We compare the exchange threshold and relaxation bound with exhaustive transportation calculations, then examine stability on the review tasks. The solver study measures fixed-policy evaluation and allocation performance. Calibration experiments assess when source data certify a list, and held-out judgments measure the operational loss of the returned policies.

For fixed-policy evaluation, we compare the two-branch formulation (labeled Perspective) with full transportation and scalar gain cost. All three formulations evaluate the same shared ambiguity set exactly. In the allocation study, two methods use scenario generation (SG) with exact separation to minimize worst-case regret, and two minimize the perspective upper bound $U_R$. We count a completed run as solved to tolerance for a given objective if the batch-level upper and lower bounds differ by at most $10^{-6}$ and elapsed time is at most 60.1 seconds. For methods that minimize $U_R$, we also apply this test to the bounds on the original minimax-regret optimum in~\eqref{eq:surrogatecertificate}. The summaries retain time-limit outcomes and budget overruns alongside all other runs. Appendix~\ref{app:allocation_legacy} reports a separate 20-second allocation study.

The end-to-end and text studies compare nominal expected loss, worst expected loss and worst regret with common centers, metric, radius and capacity. Calibration methods use the same source draws, and the public studies include AI-confidence ranking as an external baseline. We report sample standard deviations (SDs) across computational inputs or independent source repetitions. For paired held-out loss differences, we report bootstrap standard errors (SEs) conditional on the fitted models, specified radii and returned policies.

The larger fixed-policy and end-to-end experiments use Python 3.12.3 and the SciPy 1.18.1 HiGHS interface on Linux. Within each matched comparison, methods use one solver thread, common benefit bounds and the time limit specified for that experiment. We measure memory as peak resident set size (RSS) in mebibytes (MiB). Appendix~\ref{app:additional} describes the computing environments for the small-instance and rectangular benchmarks. Small-instance enumeration, direct transportation calculations and 120 structural checks give a maximum objective discrepancy of approximately $1.8\times10^{-15}$. 

\subsection{Validation with larger outcome spaces and matroid constraints}
\label{sec:structural-validation}
We test the structural results on synthetic instances with nine cases and either six or ten outcome states per case. The partition matroid allocates one review among four cases and two among the other five. To test a different exchange structure, the graphic matroid uses the spanning trees of a five-vertex complete graph with one edge removed. The two feasible families have 40 and 75 bases, respectively. For each support size we generate ten independent inputs and use the same draws for both families. The nominal plan maximizes center benefits over the feasible bases.

The reference calculation enumerates competing bases and solves full transportation linear programs. It excludes competitors that can never give a strict improvement when computing the stability threshold. For each nominal basis, we compare the resulting threshold with~\eqref{eq:matroid-radius}, then evaluate original worst regret and the perspective upper bound at $\tau_{\mathcal B}/2$, $\tau_{\mathcal B}$ and $2\tau_{\mathcal B}$. The perspective model enforces the complete base polytope, using group quota equalities for the partition matroid and rank inequalities for the graphic matroid. Appendix~\ref{app:structural-validation-design} gives the input distributions and numerical tolerances.

\begin{table}[tb]
\centering\footnotesize
\caption{Exhaustive full-transport comparisons on finite-support matroid instances.}
\label{tab:matroid-validation}
\setlength{\tabcolsep}{4pt}
\begin{tabular}{@{}lrrrrrr@{}}
\toprule
Matroid & States & \shortstack{Thresholds\\matched} & \shortstack{Zero regret\\at or below $\tau_{\mathcal B}$} &
\shortstack{Positive regret\\at $2\tau_{\mathcal B}$} & \shortstack{Mean\\gap} & \shortstack{Max.\\gap}\\
\midrule
Partition & 6  & 10/10 & 20/20 & 10/10 & 0.04975 & 0.2179\\
Partition & 10 & 10/10 & 20/20 & 10/10 & 0.03572 & 0.1358\\
Graphic   & 6  & 10/10 & 20/20 & 10/10 & 0.05753 & 0.1834\\
Graphic   & 10 & 10/10 & 20/20 & 10/10 & 0.04944 & 0.2026\\
\bottomrule
\end{tabular}
\par\smallskip
\begin{minipage}{\linewidth}\footnotesize\raggedright
Note: Each row covers ten nominal bases and 30 evaluations. The gap is the perspective upper bound minus exact regret in total benefit units. Threshold and regret classifications use an absolute tolerance of $10^{-8}$.
\end{minipage}
\end{table}

All 40 exchange thresholds agree with the full-transport reference within numerical tolerance (Table~\ref{tab:matroid-validation}). In every instance, exact regret is zero at the two tested radii at or below the threshold and positive at twice the threshold. Each of the 120 returned optimal perspective solutions has two fractional benchmark choices. All observed gaps satisfy the solution-specific and uniform bounds in~\eqref{eq:matroid-error} and the exchange-aware bound in~\eqref{eq:exchange-error}. The exchange-aware bound improves on the two largest widths in 13 of 20 partition instances, by up to 0.07775 in total benefit units, and coincides with it in the graphic instances. The gaps remain positive in this threshold-centered design, including the cases with zero exact regret. The exchange test therefore certifies stability in instances where the perspective upper bound alone is positive.

For the first partition input at each support size, we also solve the compact model at $2\tau_{\mathcal B}$ and $R=0.05$. Enumerating all 40 feasible planner policies and evaluating their perspective bounds gives the same optimum in all four comparisons. This check concerns the relaxed allocation objective. The original regret guarantee follows from~\eqref{eq:matroid-error}.

\subsection{When does the nominal review list lose its guarantee?}
\label{sec:stability_experiments}

To check the threshold calculation independently of the scalar projection,
we enumerate feasible benchmark lists and solve full transportation linear
programs for each of 49 small instances and comparator settings. The checks cover ties at the selection boundary, forced review of
negative-benefit cases, spare capacity, and ties that cannot become strict
improvements. The largest discrepancy between finite thresholds is
$2.602\times 10^{-17}$. All 186 fixed-policy evaluations agree with the
zero-regret prediction, including evaluations at the threshold itself.

We next replay all 50 public-task conditions with the original three quotas
and three radii. Each condition and quota determines one nominal list,
yielding 150 lists and 450 evaluations. Table~\ref{tab:stability-public} distinguishes
three outcomes under the optional benchmark. In 76 lists, the exact quota
forces at least one case with negative estimated net benefit, so regret is
positive at the center. In 71 lists, tied gains across the selection boundary
allow an improving exchange at any positive radius under independent
casewise changes within the shared budget. The three positive thresholds occur at the 10\% CIFAR-10H quota, where
a selected case first reaches zero benefit at $R=0.001298$. All three grid
radii exceed this value, and the exact fixed-policy evaluations give positive
lower bounds on nominal regret in all 450 settings.

\begin{table}[tb]
\centering
\caption{Nominal list stability under the optional benchmark and list changes under compact allocation.}
\label{tab:stability-public}
\footnotesize
\setlength{\tabcolsep}{4pt}
\begin{tabular}{@{}lrrrrr@{}}
\toprule
Task & \shortstack{Lists} & \shortstack{Positive regret\\at center} &
\shortstack{Zero\\threshold} & \shortstack{Positive\\threshold} &
\shortstack{Different lists /\\grid evaluations} \\
\midrule
ImageNet-16H & 30 & 0 & 30 & 0 & 0/90 \\
Text moderation & 30 & 10 & 20 & 0 & 0/90 \\
CIFAR-10H & 90 & 66 & 21 & 3 & 22/270 \\
\midrule
Total & 150 & 76 & 71 & 3 & 22/450 \\
\bottomrule
\end{tabular}
\par\smallskip
\begin{minipage}{\linewidth}\footnotesize\raggedright
Note: Each list corresponds to one task condition and quota and is evaluated at three radii. The last column counts evaluations in which compact allocation changes the nominal list.
\end{minipage}
\end{table}

For the three positive-threshold lists, we solve nine additional adversarial
mixed-integer programs at one-half, one, and twice the calculated threshold.
The fixed-policy evaluation gap meets the specified tolerance in all nine solves. The nominal policies have zero regret at and below the threshold,
and $0.2257$ total batch regret at twice the threshold. As a sensitivity check, we require the benchmark to fill the quota. Every
list then has zero regret at its center, and five lists have positive
thresholds with a maximum of $0.001401$. The positive center regret in
Table~\ref{tab:stability-public} thus reflects the optional benchmark's
ability to leave negative-benefit cases unreviewed.

Positive nominal regret leaves room to improve worst-case performance,
though the value of changing the list depends on the alternatives available.
The compact and nominal lists coincide in 428 of 450 grid settings, with
all 22 changes occurring in CIFAR-10H settings with positive regret at the
center. The compact policy has smaller original
worst regret in 10 settings and larger original worst regret in 12. The
two policies' loss difference (compact minus nominal) averages
$-5.486\times10^{-5}$ per case across the 270 CIFAR-10H settings.
Worst expected loss returns the same lists as nominal across the grid.
Relative to the equal-radius interval policy, compact allocation has
smaller original worst regret in 65 settings and larger original worst
regret in 17, and increases average held-out loss by
$1.468\times10^{-4}$ per case across the grid. These averages summarize the
matched grid descriptively because configurations reuse the original records.

We vary $R$ relative to each instance's threshold $\tau=R_{\rm stab}(S)$
in a controlled study of 24 seeded batches. Each batch has 10 cases, three
reviews, unequal transport weights and positive nominal net benefits. At
$R/\tau\in\{0.5,1,2,5\}$, we compare compact allocation, nominal ranking,
worst expected loss, and the interval envelope using independent radii
$R/a_i$. All 384 fixed-policy evaluations meet the gap tolerance for original worst regret.
Nominal regret is zero through $R=\tau$ in every batch, with mean total
regret rising to $0.03762$ and $0.1606$ at twice and five times $\tau$,
respectively.
Compact allocation and worst expected loss retain the nominal lists in
every batch. The interval envelope changes two lists at $5\tau$, increasing
original worst regret on both.

The distinction between the first possible loss of optimality and a change
in the regret-minimizing list is visible in a separate two-case example.
With one review, centers $(0.35,0,0.65,0)$ and $(0.35,0.05,0.60,0)$ in the
order $(00,01,10,11)$, weights $(0.1,0.9)$, error costs of one and review
costs of $0.02$, the nominal list selects the first case and
$\tau=0.0115$. At $R=2\tau$, the worst regrets of the two lists are $0.1$
and $0.284$, so the nominal choice is still optimal. At $R=0.1$ they are
$0.7696$ and $0.5043$, and the optimal list selects the second case. The threshold therefore determines whether nominal selection is protected
against every admissible law. Above the threshold, the worst regrets of
alternative lists determine whether a change improves protection.

\subsection{Fixed-policy evaluation through 1,000 cases}
\label{sec:scale}
The larger study uses $m\in\{50,100,200,500,1000\}$, two radii $R\in\{0.025,0.1\}$, five independent seeds and two center structures. The Dirichlet parameters are $(7,2,4,5)$ for dense centers and $(0.35,0.1,0.3,0.25)$ for sparse centers. Error costs are uniform on $[0.5,1.5]$ and review costs on $[0.01,0.08]$. Every case has weight $1/m$, and the planner reviews exactly 20\% of the batch. For worst-case evaluation comparisons, all three formulations evaluate the same nominal-benefit allocation and use the endpoints in~\eqref{eq:bounds}. Each formulation has a 15-second maximum wall budget, including construction, and the same single-thread HiGHS backend with relative MILP tolerance $10^{-8}$. We evaluate the relaxations separately with dual simplex and randomize method order within the fixed input ordering. Each experiment family runs in four isolated processes on an Intel Xeon Gold 6459C host. Peak resident memory includes the interpreter, formulation construction and both continuous and integer solves.

\begin{table}[htbp]
\caption{Fixed-policy evaluation with identical benefit bounds and a 15-second time limit.}
\label{tab:scale}
\centering\footnotesize\setlength{\tabcolsep}{3pt}
\begin{tabular}{rlrrrr}\toprule
Cases & Formulation & Time (s) & \shortstack{Peak RSS\\(MiB)} & \shortstack{Gap per\\case} & Solved\\\midrule
50 & Transport & $0.1005\pm0.0496$ & $111\pm1$ & 0 & 20/20\\
50 & Gain cost & $0.1818\pm0.1052$ & $111.3\pm0.9$ & 0 & 20/20\\
50 & Perspective & $0.04313\pm0.03483$ & $109\pm1$ & 0 & 20/20\\
100 & Transport & $0.1767\pm0.0697$ & $115.4\pm0.9$ & 0 & 20/20\\
100 & Gain cost & $0.4777\pm0.1830$ & $118.7\pm1.8$ & 0 & 20/20\\
100 & Perspective & $0.08773\pm0.06065$ & $112.7\pm2.2$ & 0 & 20/20\\
200 & Transport & $0.3885\pm0.1374$ & $124.9\pm1.1$ & 0 & 20/20\\
200 & Gain cost & $1.27\pm0.81$ & $131.2\pm3.7$ & 0 & 20/20\\
200 & Perspective & $0.1355\pm0.0620$ & $120.9\pm3.3$ & 0 & 20/20\\
500 & Transport & $1.169\pm0.285$ & $154.2\pm2.7$ & 0 & 20/20\\
500 & Gain cost & $5.793\pm2.364$ & $176.6\pm10.4$ & 0 & 20/20\\
500 & Perspective & $0.4666\pm0.3650$ & $142.9\pm5.9$ & 0 & 20/20\\
1000 & Transport & $2.686\pm0.723$ & $200.5\pm5.5$ & 0 & 20/20\\
1000 & Gain cost & $12.28\pm3.12$ & $250\pm24$ & 5.836e-06 & 13/20\\
1000 & Perspective & $0.9879\pm0.7794$ & $179.5\pm19.5$ & 0 & 20/20\\
\bottomrule\end{tabular}
\par\smallskip
\begin{minipage}{\linewidth}\footnotesize\raggedright
Note: Solved counts runs meeting the solver's $10^{-8}$ relative tolerance, out of 20. Time and peak resident set size (RSS, including the interpreter) are means $\pm$ sample standard deviations. The gap is the mean upper bound minus incumbent value per case. Means include time-limit outcomes.
\end{minipage}
\end{table}

\begin{figure}[htbp]
\centering\includegraphics[width=\linewidth]{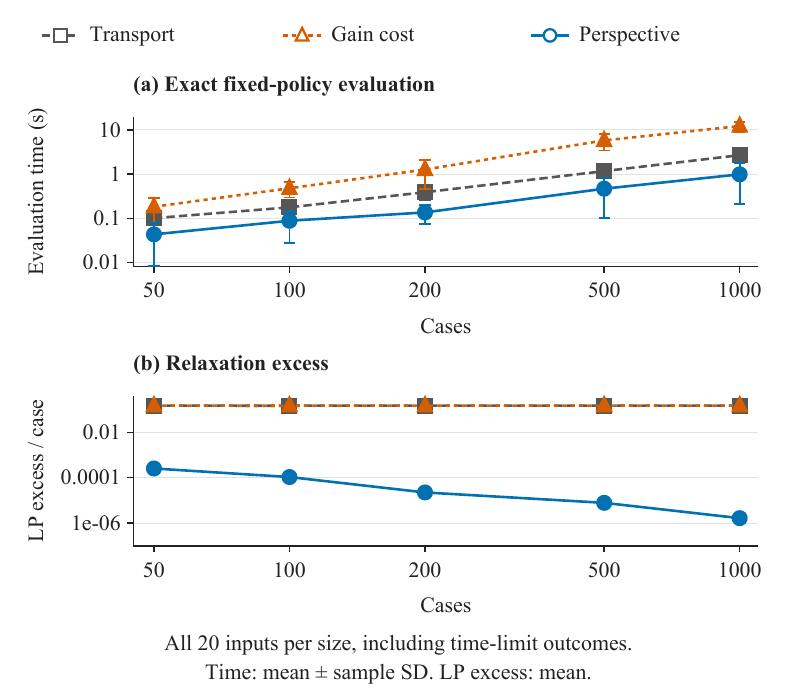}
\caption{Fixed-policy evaluation under the shared transportation budget. (a) Exact evaluation time, shown as mean $\pm$ sample standard deviation over all 20 inputs at each size. (b) Mean continuous-relaxation excess above the integer incumbent per case. All formulations evaluate the same policy with identical benefit bounds, and both panels include time-limit outcomes.}
\label{fig:structured_scale}
\end{figure}
Table~\ref{tab:scale} and Figure~\ref{fig:structured_scale}(a,b) compare evaluation time and relaxation accuracy. The perspective and full transportation models each solve all 100 fixed-policy instances to the solver tolerance, while the gain-cost model solves 93 and reaches the time limit on seven instances at 1,000 cases. At that size, mean evaluation times are $0.9879\pm0.7794$ seconds for the perspective model, $2.686$ seconds for transportation and $12.28$ seconds for gain cost. The corresponding mean peak resident set sizes are $179.5$, $200.5$ and $250.0$ MiB. In agreement with Theorem~\ref{thm:blocks}, the perspective LP has at most two fractional benchmark choices on every input.

The gain-cost representation preserves exact objectives with fewer variables, while the perspective formulation gives a tighter continuous approximation. At 1,000 cases, its LP upper bound exceeds the best feasible integer value by an average of $1.651\times10^{-6}$ per case, compared with $0.1475$ for the transportation and gain-cost relaxations. With dense centers, the perspective model takes $0.9748$ seconds on average, compared with $2.358$ for transportation and $13.66$ for gain cost. With sparse centers, the means are $1.001$, $3.014$ and $10.90$ seconds in the same order. The two-branch strengthening speeds evaluation for both center structures. In this family, using the scalar cost representation alone slows MILP evaluation.

\subsection{Compact optimization and scenario generation}
\label{sec:allocation_r3}
We run all four methods on the same 200 instances, giving 800 runs. The experimental design combines $m\in\{50,100,200,500,1000\}$, dense and sparse centers, radii $R\in\{0.025,0.1\}$, an exact 20\% planner quota, and ten seeds numbered 201--210. Cases have weight $1/m$, and the costs, center distributions, metric and valid endpoints match the fixed-policy design. All methods run on the same Intel Xeon Platinum 8470Q host with a 60-second time limit per instance, one solver thread and a relative MILP tolerance of $10^{-8}$. Elapsed time includes construction, optimization and final bound evaluation.

Gain-cost SG and Perspective SG use their respective exact formulations for separation, while SG ($U_R$) uses the perspective LP. Compact ($U_R$) solves~\eqref{eq:compact} directly with symmetry constraints disabled. For both $U_R$ methods, we obtain lower bounds on original minimax regret using the global $\varepsilon$ adjustment. For each returned policy, we record an upper bound and a lower bound from a feasible benefit scenario. Time summaries include all runs, even the 22 that exceed 60.1 seconds.
\begin{table}[tb]
\centering
\caption{Allocation time, instances solved by objective, and original-regret gap under a common 60-second time limit.}
\label{tab:allocation-r3-overview}
\footnotesize
\setlength{\tabcolsep}{3.5pt}
\begin{tabular}{lrrrr}
\toprule
 & & \multicolumn{2}{c}{Instances solved} & \\
\cmidrule(lr){3-4}
Method & Time (s) & Original regret & $U_R$ & \shortstack{Original-regret\\gap per case} \\
\midrule
Gain-cost SG & $45.44\pm 23.39$ & 57/200 & -- & $0.02184\pm 0.02258$ \\
Perspective SG & $43.79\pm 24.86$ & 60/200 & -- & $0.01939\pm 0.02038$ \\
SG ($U_R$) & $43.96\pm 24.85$ & 0/200 & 60/200 & $0.03026\pm 0.01664$ \\
Compact ($U_R$) & $21.20\pm 25.29$ & 0/200 & 120/200 & $0.01483\pm 0.00948$ \\
\bottomrule
\end{tabular}
\par\smallskip
\begin{minipage}{\linewidth}\footnotesize\raggedright
Note: SG denotes scenario generation. Solved requires a batch gap of at most $10^{-6}$ for the stated objective and elapsed time of at most 60.1 s. A dash marks direct optimization of original regret. The compact solver met its own stopping criterion in 149 runs. Time and gap are means $\pm$ sample standard deviations across all runs.
\end{minipage}
\end{table}

\begin{figure}[htbp]
\centering\includegraphics[width=\linewidth]{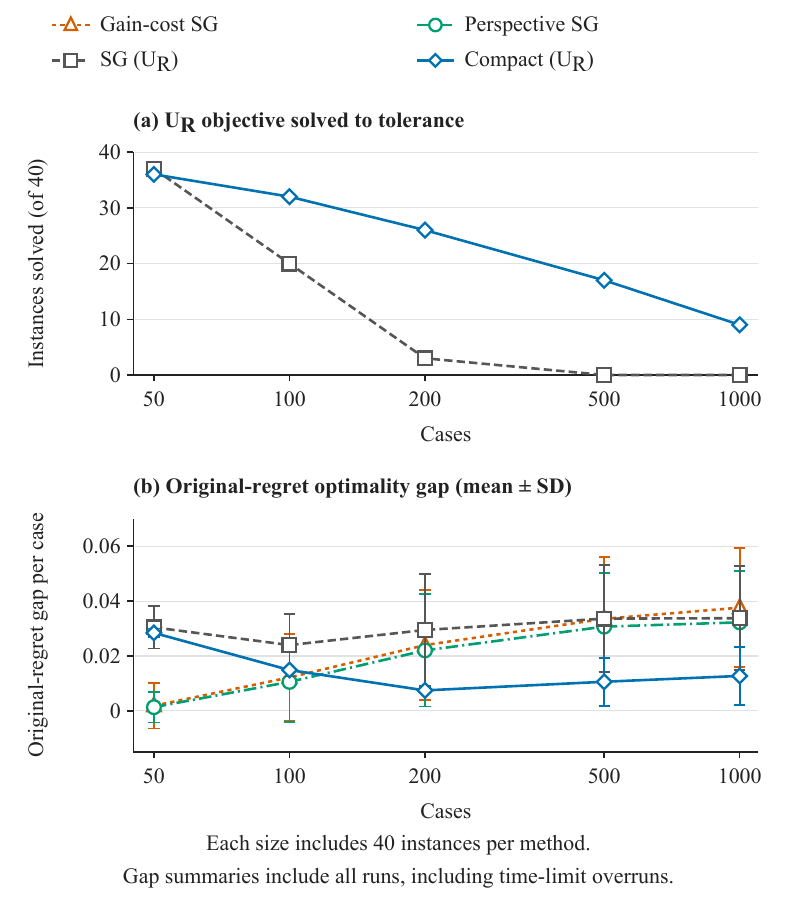}
\caption{Allocation results for four methods with a 60-second time limit per instance. (a) Instances solved to tolerance by the two methods that minimize $U_R$, out of 40 at each batch size. (b) Original-regret optimality gap per case, shown as mean $\pm$ sample standard deviation across all instances.}
\label{fig:allocation-r3-comparison}
\end{figure}
Under the 60-second time limit, the compact model solves 120 of the 200 instances to tolerance for the perspective upper-bound objective $U_R$, compared with 60 for scenario generation (Table~\ref{tab:allocation-r3-overview}). Mean elapsed times are $21.20\pm 25.29$ s and $43.96\pm 24.85$ s, respectively. For the original-regret objective, gain-cost and perspective scenario generation solve 57 and 60 instances to tolerance. For the two methods that minimize $U_R$, the original-regret bounds are $L=\max\{0,L_U-\varepsilon\}$ and $B=B_U$.

The largest differences in the number of $U_R$ instances solved occur at batch sizes $m=100$, 200 and 500 (Figure~\ref{fig:allocation-r3-comparison} and Table~\ref{tab:allocation-r3-scale}). The compact model solves 32, 26 and 17 of the 40 instances at these sizes, compared with 20, 3 and 0 for scenario generation. The corresponding counts are 36 and 37 at $m=50$, and 9 and 0 at $m=1000$. Tables~\ref{tab:allocation-r3-bounds-1}--\ref{tab:allocation-r3-bounds-2} report the lower bound, upper bound and gap per case for original regret. Section~\ref{sec:criterion-r4} compares the returned policies under the same original-regret adversary.

The time, gap and memory summaries include all 800 runs, including the 22 that exceed 60.1 s and are excluded from the count solved within the time limit. Sample standard deviations describe variation across the test instances.

At $m=500$, the original-regret gap per case is $0.01062\pm 0.00869$ for the compact model and $0.03070\pm 0.01947$ for perspective scenario generation with exact evaluation.

For dense centers at $R=0.025$, the compact model and scenario generation solve 40 and 20 of the 50 instances for $U_R$, with mean times of $18.19\pm 23.26$ s and $37.89\pm 27.58$ s. At $R=0.1$, the two methods solve 30 and 7 instances, with mean times of $30.66\pm 26.97$ s and $52.73\pm 16.77$ s.

For sparse centers at $R=0.025$, the two methods solve 32 and 23 of the 50 instances for $U_R$, with mean times of $10.63\pm 16.57$ s and $35.65\pm 28.52$ s. At $R=0.1$, they solve 18 and 10 instances, with mean times of $25.30\pm 28.68$ s and $49.58\pm 20.84$ s.

At $m=1000$, peak RSS is $276.0\pm 31.9$ MiB for the compact model and $172.2\pm 13.2$ MiB for scenario generation on $U_R$ (Table~\ref{tab:allocation-r3-memory}). Their original-regret gaps per case are $0.01275\pm 0.01059$ and $0.03377\pm 0.01889$, respectively.

\subsection{Worst-regret protection and the choice of objective}
\label{sec:criterion-r4}
We compare nominal loss, worst expected loss and regret-directed allocation on all 80 inputs from the main study with $m\in\{50,100\}$. The design uses ten seeds, both center structures and both radii, with identical centers, transportation weights, metric, costs and exact quota $K=\lfloor0.2m\rfloor$ across criteria. Nominal allocation ranks estimated review benefits, while worst-loss allocation solves~\eqref{eq:worstloss} with a 60-second operation budget. Perspective SG uses scenario generation with exact perspective evaluation, and the compact method minimizes the perspective upper bound $U_R$. These two methods share the same 60-second allocation limit.

For each returned policy, we use the binary two-branch model to evaluate original worst regret under a common 15-second operation budget, with up to $K$ reviews allowed for the benchmark. We evaluate worst expected loss with a separate primal transportation LP and center loss by direct substitution. All evaluations run on one host with one solver thread, and we report lower and upper regret bounds for all 320 policies. A paired improvement is established when one policy's upper bound is below the other's lower bound by more than the numerical tolerance $10^{-6}$ in total batch units. Table~\ref{tab:criterion-r4-pairs} defines ties and unresolved comparisons. Appendix~\ref{app:criterion-r4} gives radius-specific results and formulation checks.

\begin{figure}[htbp]
\centering\includegraphics[width=\linewidth]{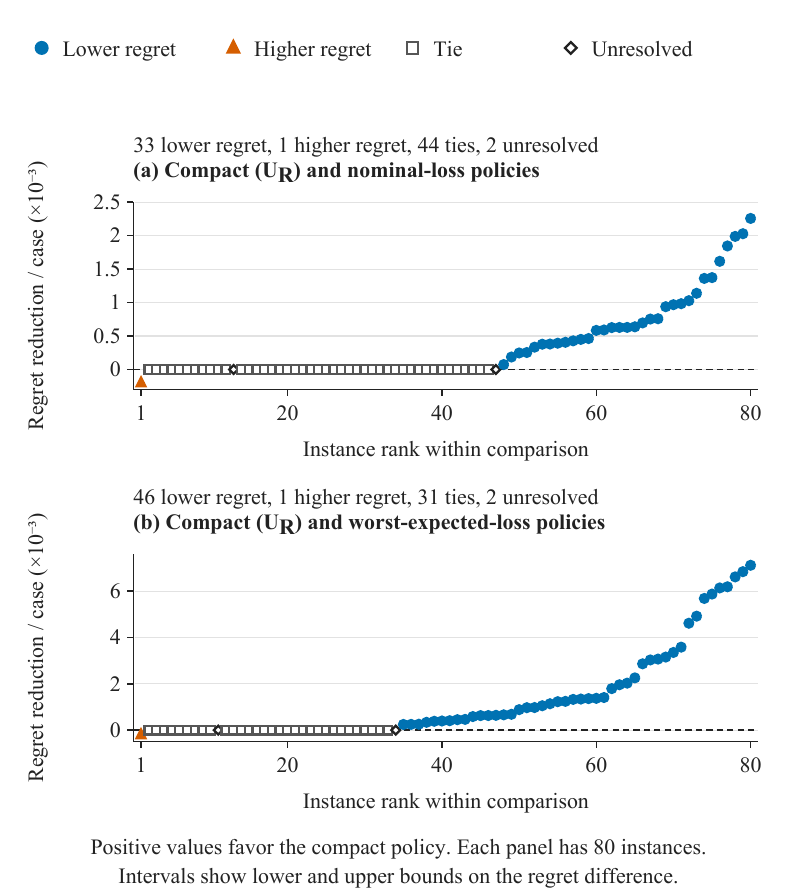}
\caption{Reduction in original worst regret for the compact policy relative to (a) nominal and (b) worst-expected-loss allocation under the same shared ambiguity set. Each panel includes all 80 inputs, with positive values favoring the compact policy. The interval $[L_B-U_C,U_B-L_C]/m$ reflects numerical evaluation accuracy, where $B$ denotes the comparator and $C$ the compact policy. Symbols mark interval centers and are used only to order the instances. Table~\ref{tab:criterion-r4-pairs} defines the outcomes using the interval endpoints and a total-batch tolerance of $10^{-6}$.}
\label{fig:policy-regret-comparison}
\end{figure}

Figure~\ref{fig:policy-regret-comparison} shows how the allocation objective affects original worst regret by pairing policies on each input. The bounds show that the compact policy has lower original worst regret on 33 of 80 instances against nominal allocation and on 46 of 80 against worst-loss allocation. Each comparator has lower regret on one input, with the remaining comparisons tied or numerically unresolved. The corresponding improvement counts for the Perspective SG method are 25 and 44. Table~\ref{tab:criterion-r4-pairs} reports all six paired comparisons.

Table~\ref{tab:criterion-r4} reports mean regret bounds per case of $0.06572$ for compact allocation, $0.06606$ for nominal allocation and $0.06699$ for worst-loss allocation at displayed precision. The compact model reduces the mean by approximately $0.5\%$ relative to nominal allocation and $1.9\%$ relative to worst-loss allocation. These modest reductions come with an expected-loss tradeoff. Nominal allocation has the smallest center loss, $0.4152$, and worst-loss allocation has the smallest worst expected loss, $0.4846$. The corresponding values for the compact model are $0.4156$ and $0.4857$. The total bound gap is at most $10^{-6}$ in 305 of the 320 fixed-policy evaluations. Section~\ref{sec:allocation_r3} reports the global allocation bounds.

\begin{table}[tb]
\centering
\footnotesize
\setlength{\tabcolsep}{3.5pt}
\caption{Paired comparisons of original worst regret for the returned policies. Counts are numbers of instances.}
\label{tab:criterion-r4-pairs}
\begin{tabular}{llrrrr}
\toprule
Policy A & Policy B & \shortstack{Lower regret\\for A} & \shortstack{Lower regret\\for B} & Tie & Unresolved \\
\midrule
Nominal & Worst loss & 28 & 1 & 47 & 4 \\
Nominal & Perspective SG & 0 & 25 & 52 & 3 \\
Nominal & Compact ($U_R$) & 1 & 33 & 44 & 2 \\
Worst loss & Perspective SG & 0 & 44 & 33 & 3 \\
Worst loss & Compact ($U_R$) & 1 & 46 & 31 & 2 \\
Perspective SG & Compact ($U_R$) & 4 & 10 & 63 & 3 \\
\bottomrule
\end{tabular}
\par\smallskip
\begin{minipage}{\linewidth}\footnotesize\raggedright
Note: Each row uses the same 80 instances. Let $[L_j,U_j]$ bound policy $j$'s batch regret. A has lower regret if $U_A<L_B-10^{-6}$, with the reverse rule for B. A tie requires both gaps to be at most $10^{-6}$ and $[L_A-U_B,U_A-L_B]\subseteq[-10^{-6},10^{-6}]$. Remaining comparisons are unresolved.
\end{minipage}
\end{table}

\subsection{Performance under admissible distribution changes}
\label{sec:returned_targets}
We evaluate seven policies on the same 6,000 feasible target laws and 200 input centers, with common costs and quotas. For each input, we generate the shifted laws using ten random directions and three shift strengths. We first average outcomes within each input, then compute the mean and sample SD across inputs. Appendix~\ref{app:returned-targets} provides the full construction and results.

Mean known-law regret per case is $0.0004103\pm0.0006058$ for nominal ranking and $0.0008348\pm0.0008904$ for compact allocation, with mean losses of $0.4205\pm0.0353$ and $0.4209\pm0.0352$, respectively. All 24,800 evaluated regrets of the four optimization policies lie below their respective worst-regret upper bounds. These results quantify the average-loss cost of worst-case protection for the sampled target laws.

\subsection{Calibration and allocation from the same observations}
\label{sec:endtoend}
Four source strata generate selectively observed human responses with known observation probabilities. Ten independent repetitions at each sample size $n_h\in\{1000,5000,20000\}$ and each of two overlap levels generate both the centers and the radii. The target batch has 100 cases with different stratum proportions and stable within-stratum laws, so $\delta_i=0$. Error cost is one, review cost is $0.02$ and exactly 20 cases receive review. Within each repetition, all three decision criteria use the same fitted center, radius and capacity, with five seconds allowed for allocation. Full generating laws and numerical results are in Appendix~\ref{app:endtoend_laws}.

Figure~\ref{fig:end_to_end} connects source uncertainty with the resulting decisions. For every method, all four generating laws lie within their respective stratum radii in all 60 source repetitions. At $n_h=20000$ and overlap $0.2$, EB calibration gives radius $0.0645\pm0.0010$, compared with $0.1841\pm0.0012$ for the Hoeffding region and $0.5524$ for the diameter construction. This is an 88.32\% mean reduction from the diameter radius. With EB calibration, the regret upper bound is $0.05608\pm0.00087$ per case and the operational loss is $0.3130$.

\begin{figure}[tbp]
\centering\includegraphics[width=\linewidth]{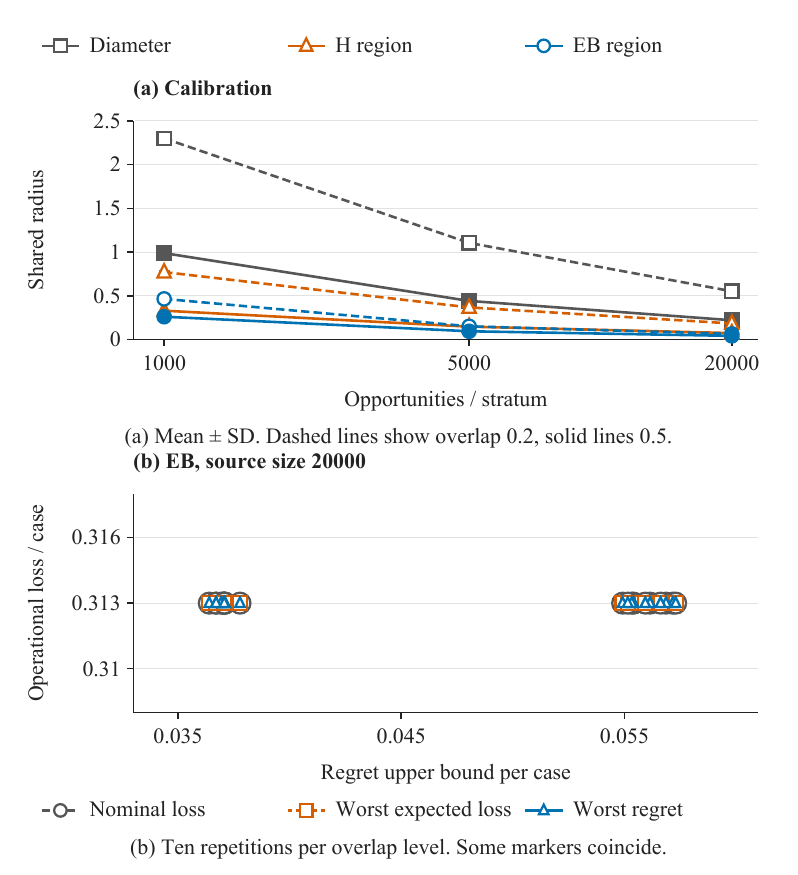}
\caption{Calibration and allocation from common source observations. (a) Radius, shown as mean $\pm$ sample SD over ten repetitions at each sample size and overlap. (b) Operational loss and regret upper bounds for the three decision criteria under EB calibration with 20,000 opportunities per stratum. Each marker is one repetition.}
\label{fig:end_to_end}
\end{figure}
With EB calibration at the largest sample size, all three criteria attain the same loss and zero regret under the generating law, and the smaller calibrated radius tightens the regret upper bound. Under the five-second limit, the original regret gap exceeds the solution tolerance on all 180 regret allocations, while the worst expected loss model meets its solver tolerance on 160 of 180 instances. We evaluate operational loss and a regret upper bound for every returned feasible policy.

\subsection{When can selective observations certify the nominal list?}
\label{sec:stability-calibration}
For the stability test, we extend the four-stratum calibration experiment from the 60 original source draws to settings with 40,000 and 80,000 opportunities per stratum. The extended design adds ten draws at each combination of source size and overlap and retains all original draws. The generating laws, observation mechanism, 100-case target composition, costs and 20-review quota remain fixed. The comparison uses the same estimated stratum centers and the same weighted average of stratum radii under both ambiguity models.

In every draw the nominal policy reviews 20 of the 30 cases in the highest-benefit stratum. The casewise model allows individual cases in this stratum to move independently, so a tied selected and unselected pair gives a stability radius of zero. In the common-law model, the tie persists under every admissible change and the binding event throughout is an exchange between strata. The common-law stability radius is positive in all 100 draws. Table~\ref{tab:stability-calibration} pairs it with the empirical Bernstein radius calculated from the same data, using $\underline e$ to denote the minimum observation probability.

\begin{table}[tb]
\caption{Nominal-list stability with a common deployment law in each stratum.}
\label{tab:stability-calibration}
\centering\footnotesize\setlength{\tabcolsep}{4pt}
\begin{tabular}{rrccc}
\toprule
\shortstack{Opportunities\\per stratum} & $\underline e$ & \shortstack{Stability\\radius} & \shortstack{Empirical Bernstein\\radius} & $R_{\rm cal}\le R_{\rm stab}(S)$ \\
\midrule
1,000  & 0.2 & $0.04117\pm0.00444$ & $0.4652\pm0.0050$ & 0/10 \\
1,000  & 0.5 & $0.03877\pm0.00280$ & $0.2613\pm0.0023$ & 0/10 \\
5,000  & 0.2 & $0.03902\pm0.00187$ & $0.1519\pm0.0021$ & 0/10 \\
5,000  & 0.5 & $0.03936\pm0.00243$ & $0.09500\pm0.00137$ & 0/10 \\
20,000 & 0.2 & $0.03889\pm0.00079$ & $0.06450\pm0.00100$ & 0/10 \\
20,000 & 0.5 & $0.03907\pm0.00070$ & $0.04254\pm0.00042$ & 0/10 \\
40,000 & 0.2 & $0.03902\pm0.00055$ & $0.04377\pm0.00070$ & 0/10 \\
40,000 & 0.5 & $0.03922\pm0.00084$ & $0.02924\pm0.00036$ & 10/10 \\
80,000 & 0.2 & $0.03896\pm0.00047$ & $0.03016\pm0.00051$ & 10/10 \\
80,000 & 0.5 & $0.03906\pm0.00048$ & $0.02021\pm0.00028$ & 10/10 \\
\bottomrule
\end{tabular}
\par\smallskip
\begin{minipage}{\linewidth}\footnotesize\raggedright
Note: Radii are means $\pm$ sample standard deviations over ten source draws. The last column counts draws with $R_{\rm cal}\le R_{\rm stab}(S)$.
\end{minipage}
\end{table}

All three calibration methods cover all four stratum laws simultaneously in all 100 draws. Under the common-law model, the empirical Bernstein radius certifies nominal-list stability in 30 draws, the Hoeffding region in 10 (80,000 opportunities, overlap 0.5), and the diameter bound in none. At 40,000 opportunities per stratum, empirical Bernstein certifies all ten lists at overlap 0.5 and none at 0.2. The nominal list has zero regret under the generating law in every draw, and a stability certificate extends that conclusion to every law in the calibrated set.

\FloatBarrier
\subsection{Allocation on public recorded-response tasks}
\label{sec:real-tasks}
We evaluate ImageNet-16H \citep{steyvers2022}, Davidson text moderation \citep{davidson2017} and CIFAR-10H \citep{peterson2019}. We model human review as a uniform draw from a case's recorded, unassisted responses, so the observed error fraction gives its expected review error. We fit the joint error laws on source records and evaluate loss after allocation on disjoint test records. Table~\ref{tab:public-design} summarizes the data roles. Full classifier, split and sampling details are in Appendix~\ref{app:publicprotocol}.

\begin{table}[tb]
\centering\footnotesize
\caption{Data splits and evaluation conditions for public recorded-response tasks.}
\label{tab:public-design}
\setlength{\tabcolsep}{4pt}
\begin{tabular}{lrrrl}
\toprule
Task & Source & Validation & Test & Evaluation conditions\\
\midrule
ImageNet-16H & 720 & 240 & 240 & 5 classifiers $\times$ 2 noise levels\\
Text moderation & 4,954 & 2,477 & 2,000 & 10 disjoint batches\\
CIFAR-10H & 3,000 & 1,000 & 6,000 & 30 disjoint batches\\
\bottomrule
\end{tabular}
\par\smallskip
\begin{minipage}{\linewidth}\footnotesize\raggedright
Note: ImageNet counts original images. The text classifier uses a separate training set of 13,624 tweets. Of 3,716 test tweets, 2,000 enter allocation. Text loss uses the released consensus from the same annotator pool. CIFAR-10H uses the original CIFAR-10 training set and independent reference labels.
\end{minipage}
\end{table}

Eight source-confidence bins estimate the four-state centers for each fixed classifier. The six policies are confidence ranking, nominal benefit, worst expected loss, compact regret, equal-radius interval regret and projection-interval regret. The nominal, worst-loss and compact-regret policies share the same Wasserstein set. The interval policies use their stated sets for allocation, and we also evaluate them with the original shared-set adversary. A common confidence-then-identifier rule selects among cases with identical optimization inputs, preserving each policy's objective. Error cost is one and review cost is $0.02$.

\begin{figure}[tbp]
\centering\includegraphics[width=\linewidth]{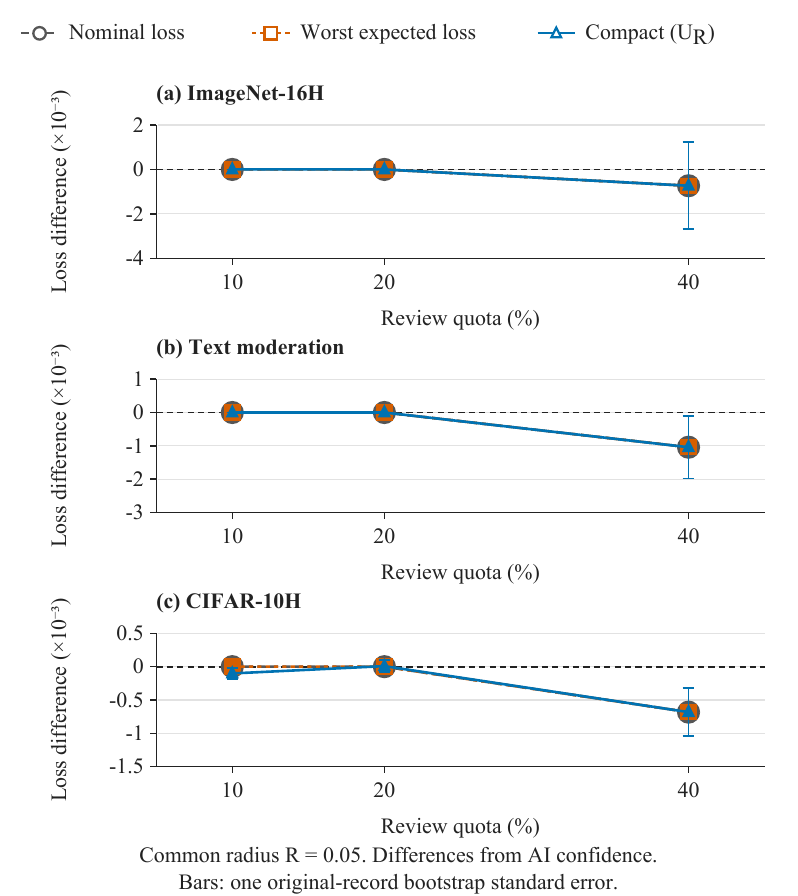}
\caption{Held-out loss differences from confidence allocation at $R=0.05$. Bars show one original-record bootstrap SE, and negative values indicate lower recorded-response loss. Overlapping curves represent equal outcomes. Each panel includes all fixed conditions for its task.}
\label{fig:real-task-tradeoffs}
\end{figure}

We cross the three radii $\{0.025,0.05,0.1\}$ with exact quotas of 10\%, 20\% and 40\%, yielding 2,700 policy records over 450 conditions. Allocation uses one thread and a 60-second operation budget. We allow 15 seconds for original binary evaluation and apply a common extension to 300 seconds for unresolved gaps, keeping all time-limit outcomes and bounds. Table~\ref{tab:real-task-main} and Figure~\ref{fig:real-task-tradeoffs} show the common radius $R=0.05$. Tables~\ref{tab:real-task-grid} and~\ref{tab:real-task-six-policies} give the complete comparisons.

Held-out loss includes human error and review cost. Empirical opportunity loss compares this loss with that of the best at-most-$K$ allocation, using the held-out response fractions solely for evaluation. We compute paired bootstrap standard errors conditional on the fixed classifiers, source estimates and returned policies. The sampling units are original images or tweets, and we average over architecture and noise within each ImageNet image.

\begin{table}[htbp]
\centering\footnotesize
\caption{Recorded-response results at the common radius $R=0.05$.}
\label{tab:real-task-main}
\setlength{\tabcolsep}{3pt}
\begin{tabular}{lrrrrr}
\toprule
Task & Quota & \shortstack{Held-out\\loss} & \shortstack{Loss difference\\vs.\ confidence} & \shortstack{Regret vs.\\nominal} & \shortstack{Regret vs.\\worst loss}\\
\midrule
ImageNet-16H & 10\% & 0.7436 & $0\pm0$ & 0/10/0/0 & 0/10/0/0 \\
ImageNet-16H & 20\% & 0.6893 & $0\pm0$ & 0/10/0/0 & 0/10/0/0 \\
ImageNet-16H & 40\% & 0.5892 & $-0.000734\pm0.001962$ & 0/10/0/0 & 0/10/0/0 \\
Text moderation & 10\% & 0.1069 & $0\pm0$ & 0/10/0/0 & 0/10/0/0 \\
Text moderation & 20\% & 0.08507 & $0\pm0$ & 0/10/0/0 & 0/10/0/0 \\
Text moderation & 40\% & 0.08431 & $-0.001042\pm0.000936$ & 0/10/0/0 & 0/10/0/0 \\
CIFAR-10H & 10\% & 0.03513 & $-0.0001016\pm0.0000824$ & 3/24/3/0 & 3/24/3/0 \\
CIFAR-10H & 20\% & 0.03109 & $0.00000843\pm0.00009268$ & 1/29/0/0 & 1/29/0/0 \\
CIFAR-10H & 40\% & 0.04227 & $-0.0006820\pm0.0003582$ & 0/30/0/0 & 0/30/0/0 \\
\bottomrule
\end{tabular}
\par\smallskip
\begin{minipage}{\linewidth}\footnotesize\raggedright
Note: Loss difference is compact minus AI-confidence loss per case, with one original-record bootstrap standard error. Regret counts list lower, tied, higher and unresolved comparisons for the compact policy, in that order, using Table~\ref{tab:criterion-r4-pairs}.
\end{minipage}
\end{table}

Table~\ref{tab:real-task-main} and Figure~\ref{fig:real-task-tradeoffs} relate original worst-regret protection to expected held-out loss. At 40\% review and $R=0.05$, compact allocation has loss differences from confidence of $-0.000734\pm0.001962$ on ImageNet-16H, $-0.001042\pm0.000936$ on text moderation and $-0.0006820\pm0.0003582$ on CIFAR-10H (paired mean $\pm$ bootstrap SE). At this quota, compact allocation has lower original worst regret than the AI-confidence policy in two of ten image conditions, five of ten text batches and 27 of thirty CIFAR-10H batches, with ties elsewhere. The same pattern holds across the radius grid at 40\% review.

The three shared-set criteria give equal held-out loss and tied original worst regret throughout the ImageNet-16H and text grids. CIFAR-10H distinguishes some allocations at smaller quotas. Across all 270 conditions, compact allocation has lower original worst regret than nominal allocation in ten, equal regret in 248 and higher regret in twelve. The comparison with worst expected loss yields the same counts. These public tasks emphasize benefit-informed allocation and the choice of review capacity. The synthetic matched-input study in Section~\ref{sec:criterion-r4} identifies additional conditions where the regret objective improves protection over the other decision criteria.

Table~\ref{tab:real-task-six-policies} reports all six policies at the common radius. Here the projection intervals span the physical benefit domain, so the interval objective gives the same value to every exact-quota allocation. The tie-breaking rule then selects the confidence policy. On CIFAR-10H at 40\% review, equal-radius allocation has expected loss 0.04092 and original shared-set worst regret 0.04961. Compact allocation yields 0.04227 and 0.04946, respectively, illustrating the tradeoff between loss under the recorded response process and protection over the specified uncertainty set.

All 2,700 fixed-policy evaluations have an absolute batch gap of at most $10^{-6}$ for original worst regret. All 450 compact allocations meet the gap tolerance for the perspective upper-bound objective $U_R$, and their original global allocation certificates include the additive relaxation allowance. All allocations finish within their prescribed operation budgets, and every worst-loss solve returns an incumbent. The complete files retain all six policies, empirical opportunity loss, original evaluation bounds and runtime records. At $R=0.05$, CIFAR-10H expected loss is 0.03109 at 20\% review and 0.04227 at 40\% review. Since an exact quota commits the specified workload, choosing review capacity remains an operational decision.

\FloatBarrier
\subsection{Effect of the shared budget on regret bounds}
An independent casewise envelope permits every case to use its full projected allowance simultaneously, while the shared budget limits their combined use. To isolate the effect of the uncertainty set, we evaluate the same policy under both sets on 24 inputs. Table~\ref{tab:protection} reports the resulting regret upper bounds.
\begin{table}[htbp]
\caption{Worst-regret upper bounds per case for the same policy under the shared budget and its rectangular envelope.}
\label{tab:protection}
\centering\footnotesize
\begin{tabular}{rlrrr}\toprule
$R$ & Quota & Shared bound & Envelope bound & Reduction (\%)\\\midrule
0.025 & Optional & $0.02814\pm0.00185$ & $0.2499\pm0.1521$ & $83.98\pm10.04$\\
0.025 & Exact & $0.02814\pm0.00185$ & $0.2499\pm0.1521$ & $83.98\pm10.04$\\
0.1 & Optional & $0.1077\pm0.0061$ & $0.4533\pm0.0958$ & $75.38\pm5.13$\\
0.1 & Exact & $0.1077\pm0.0061$ & $0.4533\pm0.0958$ & $75.38\pm5.13$\\
\bottomrule\end{tabular}
\par\smallskip
\begin{minipage}{\linewidth}\footnotesize\raggedright
Note: Each row averages six inputs across three batch sizes. Reductions are computed per instance before averaging. Entries are means $\pm$ sample standard deviations.
\end{minipage}
\end{table}

Across the 24 inputs, the mean regret upper bound per case is $0.06791\pm0.04084$ under the shared set and $0.3516\pm0.1577$ under the rectangular envelope. The average same-policy reduction of $79.68\pm8.63$ percent quantifies how much the larger rectangular envelope inflates the upper bound, consistent with the theoretical set containment. The admissible-law loss evaluations also retain nominal, equal-radius, lower-benefit and confidence controls. Their differences describe decisions under the supplied laws, while the certificates cover their respective uncertainty sets.

The increase in the upper bound measures the added conservatism of independent allowances. Appendix~\ref{app:additional} gives the input design, plots the regret bounds and compares policies under admissible changes to the conditional laws. Those comparisons distinguish the effects of the uncertainty set from those of the allocation objective.

\FloatBarrier
\section{Discussion and conclusions}
\label{sec:discussion}
\subsection{Computational and operational implications}
The stability radius measures how far the estimated review benefits can move while the nominal list remains optimal. If the calibrated radius lies within this threshold, the nominal list has zero original worst regret. Beyond the threshold, another list can outperform it under an admissible law, so the planner can compare alternatives using original worst regret and operational loss. Subject to the calibration assumptions, a radius well above the threshold can also indicate where additional selective-response data would be valuable.

The tighter relaxation improves fixed-policy evaluation, and the compact model solves the upper-bound problem more often within the time limit on the paired allocation grid. The exact models also establish original-regret optima on smaller inputs. When the original-regret gap exceeds tolerance, the additive error bound still provides a lower bound on original minimax regret. The paired comparisons show how switching policies changes original worst-case regret. Nominal ranking has a small average-loss advantage on the sampled feasible target laws, illustrating the tradeoff between nominal performance and worst-case opportunity loss.

More opportunities to observe source responses, better overlap and constraints on the probabilities all help reduce the calibrated transportation allowance. In the large-sample experiment, the three decision criteria attain equal generating-law loss, allowing us to isolate the effect of calibration. The public studies evaluate review decisions at several capacities using recorded responses.

\subsection{Choosing the uncertainty model and decision objective}
A shared budget is appropriate when an aggregate limit on changes in conditional error laws is meaningful, while independent casewise balls impose separate limits. The ground metric specifies the relative costs of changing error states. Its weights should reflect a sensitivity assessment or a procedure based on source or development data. As Figure~\ref{fig:geometry} illustrates, two joint error laws can imply different transportation costs even when their marginal accuracies coincide.

Nominal loss evaluates decisions at the estimated law, while worst expected loss considers total loss over the uncertainty region. Worst regret measures the opportunity loss relative to the best allocation of the same capacity under each law. In the matched comparison, nominal allocation gives the lowest center loss and worst-loss allocation gives the lowest worst expected loss. Regret-directed policies improve original worst-regret protection on some inputs. The public-task comparison holds the radius fixed and varies the review quota across three levels. The criteria agree in the image and text settings in Table~\ref{tab:real-task-main}, while CIFAR-10H yields different allocations at some smaller quotas. In the separate text study with validation-selected radii, regret-directed allocation incurs higher loss at 20\% capacity and slightly lower loss at 40\% capacity (Appendix~\ref{app:validation-public}). These results show how source estimates, decision objectives and review capacity jointly shape performance. The choice of objective depends on whether the planner prioritizes total loss or missed review opportunities.

\subsection{Scope and future work}
The model evaluates conditional expected benefits for a specified human response process, with individual responses varying around those expectations. The public evaluations use recorded image classifications and text votes from people working without AI assistance. In the text task, the response pool and reference class share annotators, so the evaluation measures agreement with the released consensus. Prospective studies could assess how AI assistance changes reviewer behavior.

The structural results use finite casewise supports, scalar affine benefits and one shared transportation constraint. The two-fractional-choice guarantee extends to matroid-base constraints, including fixed quotas for disjoint queues. The exact binary models accommodate unequal review durations, while the relaxation bound proved here uses cardinality or matroid structure. The calibrated guarantee requires known positive observation probabilities, independent and identically distributed opportunities within predetermined groups for variance-sensitive calibration, and explicit bounds on target conditional changes. In the end-to-end experiment, group composition changes and within-group laws remain stable. When observation probabilities are unknown or response mechanisms change, additional estimation or target allowances are required. Further work could improve the binary allocation step, estimate observation probabilities with suitable error control, and extend the analysis to multiple experts or sequential arrivals. See Appendix~\ref{app:duration} for the exact binary models with heterogeneous review durations.

\subsection{Conclusions}
For a nominal list under fixed queue quotas, the least costly feasible exchange determines how much distribution change the list can tolerate. Its cost depends on the mass available at each outcome. Two competitors can have the same initial cost per unit of benefit change and reach a tie in a different order from that predicted by a linear perturbation model. Once the shared budget exceeds the threshold, the exchange structure bounds the error in evaluating alternative lists. Enumeration over partition and graphic matroid bases confirms the threshold and the error bound on the finite-support test instances.

Beyond the stability threshold, the compact model and fixed-policy evaluator help compare alternatives by worst regret. Within 60 seconds, the compact model solves the upper-bound problem to tolerance on 120 of 200 instances, with the additive relaxation allowance carried into its lower bound on original minimax regret. In the public settings, lists with positive nominal regret can still coincide with the lists returned by compact allocation. The stability radius determines when to reconsider the nominal list, while the regret and loss comparisons help decide whether to replace it.

\FloatBarrier
\pdfbookmark[1]{Statements and declarations}{statements}
\section*{Statements and declarations}
\par\textbf{Funding.}
This work was supported by the Fundamental Research Funds for Central Universities (Grant No. D5000240054).
\par\textbf{Competing interests.}
The authors declare that they have no known financial or personal interests that could have influenced the research reported in this article.
\par\textbf{Data availability.}
The recorded-response experiments use ImageNet-16H responses \citep{steyvers2022}, Davidson text annotations \citep{davidson2017}, and CIFAR-10H judgments \citep{peterson2019}. The source releases are available through the \href{https://osf.io/2ntrf/}{ImageNet-16H repository}, the \href{https://github.com/t-davidson/hate-speech-and-offensive-language}{Davidson data repository}, and the \href{https://github.com/jcpeterson/cifar-10h}{CIFAR-10H repository} under their respective distribution terms. Appendices~\ref{app:calibration}--\ref{app:validation-public} and~\ref{app:real-task-grid} describe data preparation and experimental design and report additional results. Requests for prepared inputs and run-level records may be directed to the corresponding author.
\par\textbf{Code availability.}
Requests for the code used in the computational experiments may be directed to the corresponding author.

\clearpage
\appendix
\pdfbookmark[1]{Appendices}{applist}
\section*{Appendices}
{\small\noindent\begin{tabularx}{\linewidth}{@{}X@{}}
\hyperref[app:proofs]{\ref*{app:proofs}\enspace Proofs of the main guarantees}\dotfill\pageref{app:proofs}\\
\hyperref[app:baselines]{\ref*{app:baselines}\enspace Baseline models and extensions}\dotfill\pageref{app:baselines}\\
\hyperref[app:calibration]{\ref*{app:calibration}\enspace Calibration details and generating laws}\dotfill\pageref{app:calibration}\\
\hyperref[app:additional]{\ref*{app:additional}\enspace Additional experiments and detailed comparisons}\dotfill\pageref{app:additional}\\
\hyperref[app:publicprotocol]{\ref*{app:publicprotocol}\enspace Public recorded-response protocols}\dotfill\pageref{app:publicprotocol}\\
\hyperref[app:validation-public]{\ref*{app:validation-public}\enspace Validation-selected public-task evaluations}\dotfill\pageref{app:validation-public}\\
\hyperref[app:stability-proof]{\ref*{app:stability-proof}\enspace Proof of the review-list stability result}\dotfill\pageref{app:stability-proof}\\
\hyperref[app:matroid-proof]{\ref*{app:matroid-proof}\enspace Finite outcome spaces and matroid quotas}\dotfill\pageref{app:matroid-proof}\\
\hyperref[app:real-task-grid]{\ref*{app:real-task-grid}\enspace Complete fixed-radius public-task comparisons}\dotfill\pageref{app:real-task-grid}
\end{tabularx}\par}
\renewcommand{\theHequation}{appendix.\arabic{equation}}
\renewcommand{\theHfigure}{appendix.\arabic{figure}}
\renewcommand{\theHtable}{appendix.\arabic{table}}
\setcounter{equation}{0}\setcounter{figure}{0}\setcounter{table}{0}
\renewcommand{\theequation}{S\arabic{equation}}
\renewcommand{\thefigure}{S\arabic{figure}}
\renewcommand{\thetable}{S\arabic{table}}

\section{Proofs of the main guarantees}
\label{app:proofs}
\subsection{Benefit-space representation}
\begin{proof}[Proof of Theorem~\ref{thm:projection}]
Dualizing the mean constraint in~\eqref{eq:psi} gives
$\sup_{\lambda\in\mathbb R}\{\lambda(g+c_i)+\beta_i(\lambda)\}$.
Each source-state envelope changes slope only when two destination lines intersect, yielding~\eqref{eq:slopes}. The dual objective is affine between consecutive breakpoints and bounded on both tails by feasibility of the mean constraint. An optimum therefore occurs at a breakpoint or at zero. This proves~\eqref{eq:finitepsi}. For each $g_i$, choose an optimal transport that attains $\psi_i(g_i)$. The resulting destination distributions satisfy~\eqref{eq:shared} exactly when the weighted sum of these costs is at most $R$. Conversely, any admissible distribution vector spends at least this minimum cost. This proves equality of the image sets.
\end{proof}

\subsection{Two-branch evaluation and the cardinality guarantee}
\begin{proof}[Proofs of Theorems~\ref{thm:perspective_exact} and~\ref{thm:blocks}, and Corollary~\ref{thm:perspective}]
For binary $y_i$, one branch vanishes and the other reproduces the epigraph of $\psi_i$, so exactness follows from Theorem~\ref{thm:projection}. For fractional $y_i$, the local feasible set is the convex hull of the two bounded branch polytopes. Under the projection $g_i=h_{i0}+h_{i1}$, $z_i=h_{i1}$ and $r_i=t_{i0}+t_{i1}$, the branch bounds imply every inequality in~\eqref{eq:product}. Convexity gives $r_i\ge\psi_i(g_i)$, so the projection is feasible for the compressed relaxation at the same objective value. This proves domination.

Consider the product of the local branch polytopes before imposing~\eqref{eq:perspcoupling}. At an extreme point of its intersection with the two coupling inequalities, the sum of the dimensions of the local minimal faces is at most the rank of the active coupling rows, hence at most two. Otherwise a nonzero direction in those faces preserves the active rows, and sufficiently small perturbations in both directions preserve every inactive inequality. This contradicts extremality. Since each local vertex has integral $y_i$, at most two blocks can have fractional $y_i$.

For the projected $g$, convexity of the transportation costs gives shared-budget feasibility. The uniform-cardinality polytope has integral vertices, so $V_K(g)\ge y^Tg$. The difference between the relaxed objective and $y^Tg-x^Tg$ is $\sum_i(h_{i1}-y_i g_i)$. Integral branches contribute zero. For a fractional branch,
\[
 h_{i1}-y_i g_i=(1-y_i)h_{i1}-y_i h_{i0}
 \le y_i(1-y_i)(u_i-\ell_i).
\]
This proves~\eqref{eq:posteriorgap}. Since $y_i(1-y_i)\le1/4$ and at most two branches are fractional,~\eqref{eq:perspgap} follows. At zero radius, the only feasible distribution is the center, and $h_{ib}=p_{ib}\wh g_i$. Positive top-$K$ selection evaluates the relaxed objective exactly.
\end{proof}

\subsection{Compact support dual and exact-input symmetry}\label{app:compact_proof}
\begin{proof}[Proof of Theorem~\ref{thm:compact}]
Fix a binary policy $x$. A pure local branch has $b\in\{0,1\}$, $g\in[\ell_i,u_i]$ and $t\in[\psi_i(g),D]$. Its reward is $(b-x_i)g$. Dualize the shared transportation and optional benchmark-capacity rows with $\theta,\eta\ge0$. The local convex hull's support is the maximum of the two pure-branch supports. Since $\psi_i(g)\le D$ and $\theta\ge0$, choose $t=\psi_i(g)$, also when $\theta=0$. Strong LP duality gives
\[
 U_R(x)=\min_{\theta,\eta\ge0}
 \left\{\theta R+\eta K+
 \sum_i\max_{\substack{b\in\{0,1\}\\g\in[\ell_i,u_i]}}
 [(b-x_i)g-\eta b-\theta a_i\psi_i(g)]\right\}.
\]
The primal is feasible at the center and has a finite optimum, so the dual attains its optimum even at $R=0$, without an interior-point assumption. Each charged reward is affine between adjacent kinks of $\psi_i$, hence a segment endpoint maximizes it. Epigraphs of these finite maxima give~\eqref{eq:compact}. Minimizing jointly over $x$ combines two minimizations, after strong LP duality at each fixed policy.

The construction sorts the affine lines in~\eqref{eq:finitepsi} by slope and forms their upper hull, retaining both endpoint supports and every active transition in the common interval. Intersections of inactive lines can be discarded. The nominal zero-cost point can be included as a redundant support for numerical stability. Zero-width intervals are singletons. Numerical hull calculations and solver bounds use stated floating-point tolerances.

The pointwise error bound gives
$r_R^*\le s_R^*\le r_R^*+\varepsilon$.
Thus $L_U-\varepsilon\le r_R^*$, while any feasible dual objective at policy $x$ bounds $U_R(x)$ and $\R_R(x)$. The optimality gap for the upper-bound problem uses $L_U$, while the gap for original minimax regret uses $\max\{0,L_U-\varepsilon\}$ because regret is nonnegative.

For cases with identical $(\wh q_i,a_i,c_i,C_i,\ell_i,u_i)$, exchanging $x_i,\zeta_i$ with those of the matching case preserves the constraint rows, objective coefficients and cardinality. Ordering $x$ within each exact-input group therefore preserves an optimum. The implementation groups cases only when all these input values agree exactly.
\end{proof}

\subsection{Variance-sensitive coverage}
\begin{proof}[Proof of Proposition~\ref{prop:bernstein}]
Apply the empirical Bernstein inequality to $B_{hjs}/M_h\in[0,1]$ in both directions, using tail probability $\alpha/(8H)$. Rescaling and taking the union over $4H$ categories gives~\eqref{eq:bernsteinwidth}. On this event, $q_h\in P_h$, so~\eqref{eq:regionradius} covers its distance from the chosen center even if the center lies outside $P_h$. The triangle inequality and the target weights then give~\eqref{eq:calradius}.
\end{proof}
\section{Baseline models and extensions}
\label{app:baselines}
\subsection{Iterative allocation with two evaluation options}
\label{app:iterative}
The allocation algorithm alternates between proposing a review policy and evaluating its worst-case regret. Each previously evaluated benefit vector supplies a constraint on future policies. For scenarios $g^1,\ldots,g^J$, the current allocation problem is
\begin{equation}
 \min_{x\in\X,\,r\ge0}r\quad\text{subject to}\quad
 r\ge V_K(g^j)-(g^j)^Tx,\quad j=1,\ldots,J.\label{eq:master}
\end{equation}
Table~\ref{tab:algorithm} summarizes the iteration. In scenario generation, the master problem~\eqref{eq:master} gives a lower bound on optimal worst-case regret by using a subset of the possible benefit scenarios. The exact two-branch evaluator provides an upper bound for each proposed policy, and the difference between the bounds measures the remaining allocation gap.
\begin{table}[htbp]
\caption{Iterative review allocation and the returned guarantees.}
\label{tab:algorithm}
\begin{tabularx}{\linewidth}{rX}\toprule
Step & Operation\\\midrule
1 & Estimate the joint error laws, set or calibrate the shared radius, and specify review capacity. Construct the benefit-cost functions.\\
2 & Initialize a feasible review policy and the nominal benefit scenario.\\
3 & Solve the current allocation problem using the accumulated scenarios. Retain its lower bound and feasible review choices.\\
4 & Evaluate the proposed policy with the binary perspective model, or its LP relaxation, and retain the best regret upper bound.\\
5 & In exact mode, add a feasible benefit scenario with its positive top-$K$ benchmark value. In LP mode, add the fractional-branch constraint in~\eqref{eq:surrogatecut}.\\
6 & Stop at the specified accuracy or time budget. Return the review policy, its regret upper bound and an original-problem lower bound, using~\eqref{eq:surrogatecertificate} in LP mode.\\\bottomrule
\end{tabularx}
\end{table}
\begin{theorem}[Bounds for iterative allocation]
\label{thm:ccg}
With exact-mode separation, the allocation lower bound is at most $r_R^*$ and the best policy upper bound is at least $r_R^*$. Exact allocation and evaluation solves terminate after finitely many allocations, and the returned policy and bounds remain valid under time limits.
\end{theorem}
\begin{proof}
Every scenario inequality is necessary for full robust feasibility, so restricting the scenario family relaxes the allocation problem. A policy's adversarial upper bound bounds its full regret. If an exactly solved allocation recurs after its maximizing scenario has been added, that scenario already enforces its full regret in the master, which closes the gap. The finite binary planner set thus gives finite termination. Interrupted solves preserve this argument for bounds by using the master's minimization dual bound and the adversary's maximization bound.
\end{proof}
The handling of interrupted solves is detailed in \ref{app:dual}.

The LP option minimizes $U_R(x)$, the relaxation-based upper bound on each policy's worst-case regret. A relaxed solution $(h^j,t^j,y^j)$ gives
\begin{equation}
 r\ge\sum_i h^j_{i1}-(g^j)^Tx,\qquad g_i^j=h^j_{i0}+h^j_{i1}.\label{eq:surrogatecut}
\end{equation}
Scenario generation and the compact model minimize the same perspective upper bound $U_R$. The master lower bound $L_U$ and the best policy upper bound enter~\eqref{eq:surrogatecertificate}, where subtracting $\varepsilon$ gives a lower bound on original regret. Solving the upper-bound problem exactly by either method returns an $\varepsilon$-optimal original policy. Section~\ref{sec:scale} separates fixed-policy evaluation from allocation, and Section~\ref{sec:allocation_r3} compares the two allocation routes on paired inputs.

\subsection{Two exact adversarial formulations}
For fixed $x$, maximize $\sum_i(z_i-x_ig_i)$ over $y_i\in\{0,1\}$ with $\sum_i y_i\le K$, where $z_i=y_ig_i$. Valid benefit bounds $\ell_i\le g_i\le u_i$ give the exact binary product constraints
\begin{align}
 \ell_i y_i\le z_i\le u_i y_i,\qquad
 g_i-u_i(1-y_i)\le z_i\le g_i-\ell_i(1-y_i).
 \label{eq:product}
\end{align}
The valid benefit bounds are defined in~\eqref{eq:bounds}.

The transportation formulation adds $T_{ist}\ge0$, source-row conservation, $g_i=\sum_{s,t}v_{it}T_{ist}-c_i$ and $\sum_{i,s,t}a_id(s,t)T_{ist}\le R$. It has $19m$ variables, of which $m$ are binary. The compressed formulation instead adds $r_i\ge0$ and
\begin{equation}
 r_i\ge\lambda(g_i+c_i)+\beta_i(\lambda)\quad(\lambda\in\Lambda_i),\qquad
 \sum_i a_ir_i\le R.
 \label{eq:compressed}
\end{equation}
It has $4m$ variables, of which $m$ are binary. Both formulations have $O(m)$ rows for fixed state support.
\begin{theorem}[Exact adversarial MILPs]
\label{thm:adversary}
The transportation and compressed MILPs have optimal value $\R_R(x)$. A feasible adversarial incumbent bounds the regret of $x$ from below, and the solver's maximization bound gives a valid regret upper bound for $x$.
\end{theorem}
\begin{proof}
Binary $y_i$ makes~\eqref{eq:product} equivalent to $z_i=y_ig_i$, including when benefits are negative. The transportation constraints represent~\eqref{eq:shared}. Theorem~\ref{thm:projection} makes~\eqref{eq:compressed} equivalent to its benefit image. Optimizing $y$ implements the optional-capacity comparator. Solver bounds then retain their usual direction for this maximization problem.
\end{proof}

\subsection{Matched objective comparison and original worst regret}
\label{app:criterion-r4}
The comparison in Section~\ref{sec:criterion-r4} uses all 80 inputs and their four returned policies. Worst-loss allocation uses the same shared transportation set and planner quota as the regret-directed methods, with a 60-second budget for construction and optimization. Fixed-policy regret and worst-loss evaluations each receive 15 seconds, and all solvers use one thread. Worst-loss optimization and fixed-policy evaluation run on a Windows host with NumPy 2.2.6 and SciPy 1.15.3.

For each regret maximization, the feasible gain vector and its positive top-$K$ benchmark give a lower bound, while the solver's maximization bound gives an upper bound. A numerical interpolation toward the estimated center restores shared-budget feasibility when required and records the interpolation coefficient. All 320 evaluations return a normal solver termination status, and 305 have a total absolute bound gap of at most $10^{-6}$. The largest total gap is $2.143\times10^{-6}$. Every worst-loss LP returns an optimum, with maximum absolute primal--dual discrepancy below $6.4\times10^{-14}$. Three four-case instances, including zero radius, separately enumerate planner and benchmark choices using transportation LPs. Full-transport regret evaluations for all four policies on the eight seed-201 inputs give 32 overlapping intervals with the two-branch formulation.

Table~\ref{tab:criterion-r4-radius} reports fixed-policy bounds by radius, pooling the two center structures. The complete paired rankings appear in Table~\ref{tab:criterion-r4-pairs} in the main text.

\begin{table}[tb]
\centering
\footnotesize
\setlength{\tabcolsep}{3.5pt}
\caption{Fixed-policy bounds on original worst regret per case by shared radius.}
\label{tab:criterion-r4-radius}
\begin{tabular}{llrrr}
\toprule
$R$ & Policy & Lower bound & Upper bound & Solved \\
\midrule
0.025 & Nominal & $0.02774\pm0.00194$ & $0.02774\pm0.00194$ & 37/40 \\
0.025 & Worst loss & $0.02790\pm0.00212$ & $0.02790\pm0.00212$ & 37/40 \\
0.025 & Perspective SG & $0.02765\pm0.00191$ & $0.02765\pm0.00191$ & 37/40 \\
0.025 & Compact ($U_R$) & $0.02767\pm0.00191$ & $0.02767\pm0.00191$ & 38/40 \\
0.1 & Nominal & $0.1044\pm0.0066$ & $0.1044\pm0.0066$ & 39/40 \\
0.1 & Worst loss & $0.1061\pm0.0080$ & $0.1061\pm0.0080$ & 39/40 \\
0.1 & Perspective SG & $0.1039\pm0.0066$ & $0.1039\pm0.0066$ & 39/40 \\
0.1 & Compact ($U_R$) & $0.1038\pm0.0066$ & $0.1038\pm0.0066$ & 39/40 \\
\bottomrule
\end{tabular}
\par\smallskip
\begin{minipage}{\linewidth}\footnotesize\raggedright
Note: Perspective SG uses exact perspective scenario generation. Compact ($U_R$) minimizes the perspective upper bound. Bounds are means $\pm$ sample standard deviations over 40 instances. Solved counts evaluations with an absolute batch regret gap of at most $10^{-6}$.
\end{minipage}
\end{table}

\subsection{The rectangular special case}
For a casewise radius $\rho_i$, define
\begin{align*}
 L_i&=\min_{\W_d(\wh q_i,q_i)\le\rho_i}g_i(q_i),\\
 U_i&=\max_{\W_d(\wh q_i,q_i)\le\rho_i}g_i(q_i).
\end{align*}
Since the continuous image of each convex transport ball is the full interval $[L_i,U_i]$, rectangularity gives the exact product $\prod_i[L_i,U_i]$.
\begin{proposition}[Rectangular regret]
\label{prop:rect}
For binary $x$, let $\widetilde g_i(x)=L_i$ if $x_i=1$ and $U_i$ otherwise. Then
\begin{equation}
 \R_{\rm rect}(x)=\TopKp(\widetilde g(x))-\sum_i L_ix_i.
 \label{eq:rectregret}
\end{equation}
The optimal interval regret allocation can be found by minimizing, over nonnegative endpoint candidates $\eta$, the sum
\begin{equation}
 K\eta+\sum_i(U_i-\eta)_++\sum_{i\in S_\eta}
 \{-L_i+(L_i-\eta)_+-(U_i-\eta)_+\}.
 \label{eq:breakpoints}
\end{equation}
Here $S_\eta$ contains the $K$ smallest increments for exact quotas and up to $K$ negative increments for optional capacity. Endpoints in $\{0,L_i,U_i\}$ suffice after clipping to nonnegative values.
\end{proposition}
\begin{proof}
For any hindsight vector $y$, the coefficient of benefit $i$ is $y_i-x_i$. Maximization selects $L_i$ on reviewed cases and $U_i$ on unreviewed cases. Optimizing $y$ yields~\eqref{eq:rectregret}. Use $\TopKp(v)=\min_{\eta\ge0}\{K\eta+\sum_i(v_i-\eta)_+\}$ and then minimize the resulting increments over the planner's quota. Each fixed-allocation objective is affine between consecutive endpoints, so a minimum over these objectives on an endpoint interval is attained at its boundary.
\end{proof}

This is the established interval-selection structure \citep{conde2004}. A direct full-grid partial-selection implementation takes $O(m^2)$ work and $O(m)$ storage. More specialized classical implementations can improve this complexity. In the shared model, the exact projected set~\eqref{eq:gainimage} retains transportation coupling and supplies the relevant adversarial problem.

\begin{corollary}[Rectangular-envelope protection]
\label{cor:envelope}
With $\rho_i=R/a_i$, every feasible policy satisfies
$\R_R(x)\le\R_{\rm rect}(x)$, and $r_R^*\le r_{\rm rect}^*$ under the same planner and benchmark capacities.
\end{corollary}
\begin{proof}
Nonnegative transport costs imply $\W_d(\wh q_i,q_i)\le R/a_i$ for every member of $\Q_R$. Set containment proves both inequalities.
\end{proof}

The interval-selection structure is established in \citet{averbakh2001,conde2004}. Budgeted robust optimization models coupled cost changes \citep{bertsimas2004}. Related selection models allow recovery or two-stage decisions \citep{chassein2018}. Polyhedral regret models represent resource-dependent scenarios \citep{conde2019}. Robust knapsack and related heuristics provide algorithms for more general capacity constraints \citep{furini2015,assuncao2017}. These methods supply the baseline context for retaining or relaxing shared transportation structure.
\subsection{Heterogeneous review durations}
\label{app:duration}
If review takes $t_i>0$ units of time, replace the planner capacity by $\sum_i t_ix_i\le T$. The hindsight comparator uses the same time budget, so the adversarial formulations replace $\one^Ty\le K$ by $t^Ty\le T$. The master replaces $V_K(g^j)$ by the corresponding positive-gain knapsack optimum. Valid cuts require an exact hindsight value or a valid lower bound for it. Policy upper bounds continue to come from the full adversarial MILP. This extension retains the transport projection and integer-product formulation. Monetary cost $c_i$ and duration $t_i$ have separate roles.

The additive error bound in Corollary~\ref{thm:perspective} uses a cardinality quota, while the binary perspective and transportation models provide exact worst-case evaluation for heterogeneous durations.

\subsection{Fixed-benchmark evaluation and interrupted-solver bounds}
\label{app:dual}
For a fixed signed vector $b=y-x$, strong finite-dimensional LP duality gives
\begin{equation}
 \max_{q\in\Q_R}\sum_i b_i g_i(q_i)=
 \min_{\theta\ge0}\left\{\theta R+
 \sum_{i,s}\wh q_{is}\max_t[b_iv_{it}-\theta a_id(s,t)]-\sum_i b_ic_i\right\}.
 \label{eq:supportdual}
\end{equation}
The primal objective is linear in the transport plans and has a single aggregate budget row. Row mass dual variables reduce to the displayed destination envelopes. This identity also provides an independent fixed-hindsight LP evaluation used in the enumeration checks.

In the gain-cost projection, the equality fixing gross benefit has a sign-unrestricted dual multiplier, so the candidate set $\Lambda_i$ retains both signs. The shared-budget multiplier $\theta$ is nonnegative. Physically attainable endpoints $g+c_i=\pm C_i$ are included through the finite envelope-tail breakpoints. Removing negative slope candidates would lose the least-cost representation below the nominal benefit.

If an adversarial solve is interrupted, a feasible maximizing incumbent gives a lower bound on the policy's regret and the maximization dual bound gives an upper bound. If the minimizing master solve is interrupted, its dual bound gives a lower bound on optimal allocation regret. The returned policy upper bound is taken from an adversary, including its time-limit status. A valid regret upper bound requires a maximizing solver bound. If an adversary provides no finite solver bound, the implementation uses the finite physical bound $\sum_i(C_i+c_i)$.

\section{Calibration details and generating laws}
\label{app:calibration}

\subsection{Variance-sensitive radius construction}
We bound each of the four outcome probabilities and restrict their sum to one, so the resulting confidence region contains only valid probability vectors. The empirical Bernstein (EB) construction incorporates the observed variance of each weighted category. Assume that opportunities within each predetermined stratum are independent and identically distributed and $n_h\ge2$. Set $B_{hjs}=O_{hj}\one\{S_{hj}=s\}/e_h(Z_{hj})$, $M_h=1/\underline e_h$, and let $\wh\sigma_{hs}^2$ be the sample variance of these weighted category observations. The empirical Bernstein inequality of \citet{maurer2009} gives simultaneous coordinate widths
\begin{equation}
 b_{hs}=\sqrt{\frac{2\wh\sigma_{hs}^2\log(16H/\alpha)}{n_h}}
 +\frac{7M_h\log(16H/\alpha)}{3(n_h-1)}.
 \label{eq:bernsteinwidth}
\end{equation}
Define the probability region and its transportation radius by
\begin{align}
 P_h&=\{q\in\Delta_4:\max(0,A_{hs}-b_{hs})\le q_s
               \le\min(1,A_{hs}+b_{hs})\ \forall s\},\label{eq:confidencepolytope}\\
 \rho_h^{\rm EB}&=\max_{q\in P_h}\W_d(\wh q_h,q).\label{eq:regionradius}
\end{align}
Use $D$ if $P_h$ is empty or $n_h<2$, and a fixed probability center when $A_h=0$. The Hoeffding region uses the same construction with $b_{hs}=t_h$.

\begin{proposition}[Simultaneous source coverage]
\label{prop:bernstein}
Under the stated sampling and observation assumptions, the radii in~\eqref{eq:regionradius} satisfy simultaneous source coverage with probability at least $1-\alpha$. Replacing $\rho_h$ in~\eqref{eq:calradius} by $\rho_h^{\rm EB}$ preserves target membership and the allocation regret guarantee.
\end{proposition}
The proof is given in \ref{app:proofs}.

The radius is the largest transportation distance from the estimated center to any probability vector in the region. Appendix~\ref{app:calibration} gives the calculation for the four-state model.
\subsection{Diameter-Hoeffding reference radius}
\begin{theorem}[Selective-observation transportation coverage]
\label{thm:calibration}
Let $D=\max_{s,t}d(s,t)$, $0<\alpha<1$ and
\begin{equation}
 t_h=\frac1{\underline e_h}\sqrt{\frac{\log(8H/\alpha)}{2n_h}},\qquad
 \rho_h=D\min\{1,4t_h\}.
 \label{eq:radius}
\end{equation}
Under~\eqref{eq:missing}, with probability at least $1-\alpha$, all source laws satisfy $\W_d(\wh q_h,q_h)\le\rho_h$. Hence all target laws belong to $\Q_R$ for
$R$ defined by~\eqref{eq:calradius}.
On this event, $V_K(g(q^*))-g(q^*)^Tx\le\R_R(x)$ simultaneously for every feasible allocation, including data-selected allocations.
\end{theorem}
\begin{proof}
The summands in each $A_{hs}$ have expectation $q_{hs}$ and lie in $[0,1/\underline e_h]$. Hoeffding's inequality \citep{hoeffding1963} and a union bound over $4H$ categories give $|A_{hs}-q_{hs}|\le t_h$ simultaneously with probability $1-\alpha$. If $A_h>0$, normalization changes the nonnegative vector $A_{h\cdot}$ in $L_1$ distance by $|A_h-1|$. Thus
$\|\wh q_h-q_h\|_1\le|A_h-1|+\|A_{h\cdot}-q_h\|_1\le8t_h$.
The distance is also at most two. Moving unmatched probability mass over a ground metric of diameter $D$ gives $\W_d\le D\|\wh q_h-q_h\|_1/2$, proving~\eqref{eq:radius} when $A_h>0$. If $A_h=0$, nonnegativity gives $A_{hs}=0$ for every $s$. On the same simultaneous event, $1=\sum_s q_{hs}\le4t_h$, so~\eqref{eq:radius} gives $\rho_h=D$ and covers any fixed probability-vector fallback. Apply the triangle inequality to each target law and sum with $a_i$. Membership in the shared set implies the regret bound directly. 
\end{proof}

The radius decreases at rate $n_h^{-1/2}$ and increases as overlap deteriorates, so simultaneous calibration can give wide radii in sparse strata. Estimated propensities require additional error control or an independently justified estimation bound. The public image study uses validation-selected sensitivity radii and evaluates their decisions empirically. Its radii have a different role from the coverage radius in Theorem~\ref{thm:calibration}.

\subsection{Computing the probability-region radius}
Fix the potential of state $00$ to zero and enumerate the vertices of $\{\phi:|\phi_s-\phi_t|\le d(s,t)\}$. For each vertex, maximize $\phi^T(\wh q_h-q)$ over the interval-simplex region $P_h$. Sorting four potential coefficients and filling their available probability mass solves the inner linear optimization. Maximizing over the potential vertices yields~\eqref{eq:regionradius}. This computation accounts for both variance and transportation geometry before allocation.

\subsection{Three-group source estimation experiment}
\label{app:selective}
In every source stratum, $Z\sim\operatorname{Bernoulli}(0.35)$. The ordered four-state laws for $Z=0$ and $Z=1$ are
\begin{align*}
 h=1:&\quad(0.5,0.1,0.2,0.2),\quad(0.2,0.3,0.4,0.1),\\
 h=2:&\quad(0.55,0.05,0.1,0.3),\quad(0.25,0.2,0.3,0.25),\\
 h=3:&\quad(0.3,0.1,0.15,0.45),\quad(0.1,0.35,0.4,0.15).
\end{align*}
The target stratum law is the $0.65/0.35$ mixture. Observation probabilities equal $0.9$ and the designated lower propensity for $Z=0$ and $Z=1$, respectively, and observation is independent of the joint state conditional on $Z$. Each repetition draws fresh source covariates, states and observation indicators. The unweighted observed distribution therefore emphasizes $Z=0$ when overlap is low, while normalized IPW recovers the target mixture in the large-sample limit.

\subsection{Four-group end-to-end experiment}
\label{app:endtoend_laws}
The four stratum laws, in state order $(00,01,10,11)$, are the rows of
\[
 (q_h(s))_{h,s}=\begin{pmatrix}
 0.65&0.05&0.2&0.1\\
 0.35&0.2&0.25&0.2\\
 0.35&0.04&0.51&0.1\\
 0.4&0.35&0.1&0.15
 \end{pmatrix}.
\]
In each stratum a binary observed covariate has probability $0.35$. Its positive value increases the harmful-review state probability by $0.03$ and decreases the jointly correct state probability by the same amount. The law at the other covariate value is chosen to preserve the specified stratum marginal. Observation probabilities are $\underline e\in\{0.2,0.5\}$ and $0.9$ for the two covariate values. Thus response observation is selective, and the known propensity correction is necessary for the marginal center.

\subsection{Complete calibration-to-allocation protocol}
\label{app:endtoend-protocol}
The experiment applies the three radius constructions at simultaneous confidence $0.9$ to common source draws from Appendix~\ref{app:endtoend_laws}. The 100-case target batch comprises 10, 20, 30 and 40 cases from the four strata, with $\delta_i=0$. Within each repetition the three decision criteria share the same center, radius and exact 20-case quota. Allocation has a five-second budget. The regret allocation uses the perspective relaxation, worst expected loss uses~\eqref{eq:worstloss}, and the nominal policy ranks fitted benefits.

\begin{table}[htbp]
\caption{End-to-end selective-observation calibration and regret allocation.}
\label{tab:end_to_end}
\centering\footnotesize\setlength{\tabcolsep}{1.2pt}
\begin{tabular}{rrlrrr@{\hspace{8pt}}r}\toprule
$n_h$ & $\underline e$ & Calibration & Radius & \shortstack{Simultaneous\\coverage} & \shortstack{Regret upper\\bound} & Loss\\\midrule
1000 & 0.2 & D & $2.3\pm0.0$ & 10/10 & $0.4\pm0.0$ & $0.3334\pm0.0340$\\
1000 & 0.2 & EB & $0.4652\pm0.0050$ & 10/10 & $0.3468\pm0.0036$ & $0.313\pm0.000$\\
1000 & 0.2 & H & $0.7715\pm0.0095$ & 10/10 & $0.4\pm0.0$ & $0.3403\pm0.0311$\\
1000 & 0.5 & D & $0.9882\pm0.0000$ & 10/10 & $0.4\pm0.0$ & $0.3262\pm0.0217$\\
1000 & 0.5 & EB & $0.2613\pm0.0023$ & 10/10 & $0.2098\pm0.0020$ & $0.313\pm0.000$\\
1000 & 0.5 & H & $0.3303\pm0.0031$ & 10/10 & $0.2579\pm0.0022$ & $0.313\pm0.000$\\
5000 & 0.2 & D & $1.105\pm0.000$ & 10/10 & $0.4\pm0.0$ & $0.3305\pm0.0231$\\
5000 & 0.2 & EB & $0.1519\pm0.0021$ & 10/10 & $0.1303\pm0.0017$ & $0.313\pm0.000$\\
5000 & 0.2 & H & $0.368\pm0.003$ & 10/10 & $0.2841\pm0.0018$ & $0.313\pm0.000$\\
5000 & 0.5 & D & $0.4419\pm0.0000$ & 10/10 & $0.3333\pm0.0012$ & $0.313\pm0.000$\\
5000 & 0.5 & EB & $0.095\pm0.001$ & 10/10 & $0.08261\pm0.00119$ & $0.313\pm0.000$\\
5000 & 0.5 & H & $0.1478\pm0.0013$ & 10/10 & $0.127\pm0.001$ & $0.313\pm0.000$\\
20000 & 0.2 & D & $0.5524\pm0.0000$ & 10/10 & $0.4\pm0.0$ & $0.3347\pm0.0157$\\
20000 & 0.2 & EB & $0.0645\pm0.0010$ & 10/10 & $0.05608\pm0.00087$ & $0.313\pm0.000$\\
20000 & 0.2 & H & $0.1841\pm0.0012$ & 10/10 & $0.1559\pm0.0009$ & $0.313\pm0.000$\\
20000 & 0.5 & D & $0.221\pm0.000$ & 10/10 & $0.1816\pm0.0001$ & $0.313\pm0.000$\\
20000 & 0.5 & EB & $0.04254\pm0.00042$ & 10/10 & $0.03699\pm0.00036$ & $0.313\pm0.000$\\
20000 & 0.5 & H & $0.07431\pm0.00023$ & 10/10 & $0.06461\pm0.00020$ & $0.313\pm0.000$\\
\bottomrule\end{tabular}
\par\smallskip
\begin{minipage}{\linewidth}\footnotesize\raggedright
Note: $n_h$ is the opportunity count per stratum and $\underline e$ the minimum observation probability. D, H and EB denote the diameter, Hoeffding and empirical Bernstein constructions. Coverage counts draws covering all four generating laws, out of ten. Radius, per-case regret bound and per-case loss are means $\pm$ sample standard deviations. Each allocation reviews 20 of 100 cases.
\end{minipage}
\end{table}
Table~\ref{tab:criteria} reports computation times for the matched criterion comparison.

All three calibration methods simultaneously cover the four stratum laws in every repetition, and the empirical Bernstein region gives the smallest mean radius at every setting (Table~\ref{tab:end_to_end}). The original minimax-regret gaps exceed the specified tolerance for all 180 regret allocations. Worst expected loss meets its tolerance in 160 of 180 solves. The reported losses and perspective upper bounds use the returned feasible policies.

\section{Additional experiments and detailed comparisons}
\label{app:additional}
\subsection{Primary allocation by batch size}
Table~\ref{tab:allocation-r3-scale} gives elapsed times and solved counts. The original-regret gaps appear with the bounds in Tables~\ref{tab:allocation-r3-bounds-1}--\ref{tab:allocation-r3-bounds-2}.

\begin{table}[tb]
\centering
\caption{Allocation time and instances solved for $U_R$ by batch size.}
\label{tab:allocation-r3-scale}
\small
\setlength{\tabcolsep}{3.5pt}
\begin{tabular}{rlrr}
\toprule
Cases & Method & Time (s) & \shortstack{Instances solved\\for $U_R$} \\
\midrule
50 & SG ($U_R$) & $8.22\pm 13.60$ & 37/40 \\
50 & Compact ($U_R$) & $0.4041\pm 0.2662$ & 36/40 \\
100 & SG ($U_R$) & $32.72\pm 27.38$ & 20/40 \\
100 & Compact ($U_R$) & $1.731\pm 1.161$ & 32/40 \\
200 & SG ($U_R$) & $58.83\pm 4.50$ & 3/40 \\
200 & Compact ($U_R$) & $10.01\pm 13.21$ & 26/40 \\
500 & SG ($U_R$) & $60.03\pm 0.06$ & 0/40 \\
500 & Compact ($U_R$) & $38.40\pm 23.01$ & 17/40 \\
1000 & SG ($U_R$) & $60.03\pm 0.08$ & 0/40 \\
1000 & Compact ($U_R$) & $55.43\pm 9.58$ & 9/40 \\
\bottomrule
\end{tabular}
\par\smallskip
\begin{minipage}{\linewidth}\footnotesize\raggedright
Note: SG denotes scenario generation. Solved requires an absolute batch $U_R$ gap of at most $10^{-6}$ within 60.1 s. Times are means $\pm$ sample standard deviations across all 40 instances per row.
\end{minipage}
\end{table}
\subsection{Full matched-criterion means}
Table~\ref{tab:criterion-r4} pools the fixed-policy comparisons over all 80 inputs.

\begin{table}[tb]
\centering
\footnotesize
\setlength{\tabcolsep}{3.5pt}
\caption{Loss and original worst-regret bounds for returned policies on the same shared ambiguity set.}
\label{tab:criterion-r4}
(a) Expected loss per case\par\smallskip
\begin{tabular}{lrr}
\toprule
Policy & Nominal loss & Worst expected loss \\
\midrule
Nominal & $0.4152\pm0.0421$ & $0.4851\pm0.0585$ \\
Worst loss & $0.4156\pm0.0423$ & $0.4846\pm0.0581$ \\
Perspective SG & $0.4155\pm0.0420$ & $0.4855\pm0.0587$ \\
Compact ($U_R$) & $0.4156\pm0.0420$ & $0.4857\pm0.0588$ \\
\bottomrule
\end{tabular}
\par\medskip
(b) Original worst regret per case\par\smallskip
\begin{tabular}{lrrr}
\toprule
Policy & Lower bound & Upper bound & Solved \\
\midrule
Nominal & $0.06606\pm0.03886$ & $0.06606\pm0.03886$ & 76/80 \\
Worst loss & $0.06699\pm0.03977$ & $0.06699\pm0.03977$ & 76/80 \\
Perspective SG & $0.06578\pm0.03867$ & $0.06578\pm0.03867$ & 76/80 \\
Compact ($U_R$) & $0.06572\pm0.03859$ & $0.06572\pm0.03859$ & 77/80 \\
\bottomrule
\end{tabular}
\par\smallskip
\begin{minipage}{\linewidth}\footnotesize\raggedright
Note: Policies use the same 80 instances. Losses and bounds are means $\pm$ sample standard deviations. Perspective SG and Compact ($U_R$) have a 60-second allocation budget. Worst-loss LP bounds coincide at displayed precision. Solved counts evaluations with an absolute batch gap at most $10^{-6}$ (305 of 320 overall). The largest gap is $2.143\times10^{-6}$.
\end{minipage}
\end{table}

\subsection{Policy performance under feasible target laws}
\label{app:returned-targets}
We evaluate seven policies on the 200 common inputs: ten seeds, five batch sizes ($m=50,100,200,500,1000$), dense and sparse centers, and radii $R=0.025,0.1$, with $K=\lfloor0.2m\rfloor$. For the four allocation methods, we use the policies returned under the 60-second limit, including time-limit outcomes. The three fixed rules select exactly $K$ cases by nominal benefit, marginal AI error or seeded random permutation. All methods share centers, error and review costs, the ground metric and target laws.

For each input, ten directions $r_i\sim\operatorname{Dirichlet}(1,1,1,1)$ generate target laws $p_i=(1-t)\widehat q_i+tr_i$. Let $\Delta_r=\sum_i a_i\W_d(\widehat q_i,r_i)$ and set $t=\min\{1,sR/\Delta_r\}$ for strengths $s\in\{0.25,0.5,1\}$, with $t=0$ when $\Delta_r=0$. The same directions are shared across methods and strengths. All 6,000 shifted laws and 200 separately assessed centers satisfy their shared transport budgets. To measure performance under these synthetic laws, we compute known-law expected loss and regret against an optional-hindsight policy that selects at most $K$ beneficial reviews. The policy upper bounds separately provide worst-case guarantees. Correlated directions and strengths are averaged within each input before calculating the across-input mean and sample SD.

\begin{table}[tb]
\centering
\footnotesize
\caption{Known-law regret per case of the returned policies.}
\label{tab:returned-target-regret}
\setlength{\tabcolsep}{2.5pt}
\begin{tabular}{lrrr}
\toprule
Policy & $R=0.025$ & $R=0.1$ & Pooled \\
\midrule
Gain-cost SG & $0.0001277\pm 0.0002530$ & $0.0009901\pm 0.0008927$ & $0.0005589\pm 0.0007843$ \\
Perspective SG & $0.0001281\pm 0.0002520$ & $0.001017\pm 0.000876$ & $0.0005724\pm 0.0007819$ \\
SG ($U_R$) & $0.0001311\pm 0.0002668$ & $0.0009213\pm 0.0008296$ & $0.0005262\pm 0.0007313$ \\
Compact ($U_R$) & $0.0001626\pm 0.0001743$ & $0.001507\pm 0.000806$ & $0.0008348\pm 0.0008904$ \\
Nominal & $0.00004655\pm 0.00004877$ & $0.0007740\pm 0.0006842$ & $0.0004103\pm 0.0006058$ \\
Marginal & $0.04181\pm 0.02656$ & $0.04038\pm 0.02493$ & $0.04109\pm 0.02570$ \\
Random & $0.08571\pm 0.04763$ & $0.08190\pm 0.04529$ & $0.08380\pm 0.04640$ \\
\bottomrule
\end{tabular}
\par\smallskip
\begin{minipage}{\linewidth}\footnotesize\raggedright
Note: Entries are means $\pm$ sample standard deviations across inputs after averaging 30 shifted laws per input. Each radius uses 100 inputs. Policies select exactly $K=\lfloor0.2m\rfloor$ cases. SG denotes scenario generation. Solver-based allocations use a 60-second limit. Marginal ranks AI error at the center. Hindsight selects up to $K$ beneficial reviews.
\end{minipage}
\end{table}

\begin{table}[tb]
\centering
\footnotesize
\caption{Known-law loss per case of the returned policies.}
\label{tab:returned-target-loss}
\setlength{\tabcolsep}{2.5pt}
\begin{tabular}{lrrr}
\toprule
Policy & $R=0.025$ & $R=0.1$ & Pooled \\
\midrule
Gain-cost SG & $0.4181\pm 0.0358$ & $0.4232\pm 0.0348$ & $0.4206\pm 0.0353$ \\
Perspective SG & $0.4181\pm 0.0358$ & $0.4232\pm 0.0347$ & $0.4206\pm 0.0352$ \\
SG ($U_R$) & $0.4181\pm 0.0358$ & $0.4231\pm 0.0348$ & $0.4206\pm 0.0353$ \\
Compact ($U_R$) & $0.4181\pm 0.0357$ & $0.4237\pm 0.0347$ & $0.4209\pm 0.0352$ \\
Nominal & $0.4180\pm 0.0358$ & $0.4229\pm 0.0348$ & $0.4205\pm 0.0353$ \\
Marginal & $0.4598\pm 0.0279$ & $0.4625\pm 0.0269$ & $0.4612\pm 0.0274$ \\
Random & $0.5037\pm 0.0303$ & $0.5041\pm 0.0290$ & $0.5039\pm 0.0296$ \\
\bottomrule
\end{tabular}
\par\smallskip
\begin{minipage}{\linewidth}\footnotesize\raggedright
Note: Entries are means $\pm$ sample standard deviations across inputs after averaging 30 shifted laws per input. Quotas and comparator definitions follow Table~\ref{tab:returned-target-regret}.
\end{minipage}
\end{table}

Among the seven policies evaluated on the 6,000 common shifted laws, nominal benefit ranking has the lowest pooled mean known-law regret per case (Table~\ref{tab:returned-target-regret}). The regret is $0.0004103\pm 0.0006058$ for nominal ranking, compared with $0.0008348\pm 0.0008904$ for the compact returned policy and $0.08380\pm 0.04640$ for random review. Mean loss per case is $0.4205\pm 0.0353$ for nominal ranking and $0.4209\pm 0.0352$ for the compact policy (Table~\ref{tab:returned-target-loss}). All 24,800 evaluated law--policy regrets for the four allocation methods, including centers, lie below their returned original-regret upper bounds.
\subsection{Complete primary allocation bounds and memory}
\label{app:allocation_r3_details}
Tables~\ref{tab:allocation-r3-bounds-1}--\ref{tab:allocation-r3-bounds-2} give the original-regret lower and upper bounds for all four methods by batch size. Table~\ref{tab:allocation-r3-memory} reports peak worker memory. Every row retains all 40 assigned inputs, including time-limit outcomes and elapsed-time overruns.

\begin{table}[tb]
\centering
\small
\caption{Bounds per case on minimum original worst-case regret for the two exact scenario-generation methods.}
\label{tab:allocation-r3-bounds-1}
\setlength{\tabcolsep}{3.5pt}
\begin{tabular}{lrrrr}
\toprule
Cases & Method & Lower bound & Upper bound & Gap \\
\midrule
50 & Gain-cost SG & $0.06377\pm 0.03789$ & $0.06564\pm 0.03905$ & $0.001865\pm 0.008281$ \\
50 & Perspective SG & $0.06426\pm 0.03796$ & $0.06562\pm 0.03903$ & $0.001363\pm 0.005574$ \\
100 & Gain-cost SG & $0.05380\pm 0.02776$ & $0.06599\pm 0.03885$ & $0.01219\pm 0.01581$ \\
100 & Perspective SG & $0.05537\pm 0.02911$ & $0.06594\pm 0.03882$ & $0.01057\pm 0.01464$ \\
200 & Gain-cost SG & $0.04215\pm 0.01937$ & $0.06613\pm 0.03859$ & $0.02398\pm 0.02007$ \\
200 & Perspective SG & $0.04407\pm 0.01922$ & $0.06611\pm 0.03861$ & $0.02204\pm 0.02047$ \\
500 & Gain-cost SG & $0.03335\pm 0.02021$ & $0.06690\pm 0.03885$ & $0.03355\pm 0.02249$ \\
500 & Perspective SG & $0.03620\pm 0.01951$ & $0.06690\pm 0.03885$ & $0.03070\pm 0.01947$ \\
1000 & Gain-cost SG & $0.02879\pm 0.01747$ & $0.06640\pm 0.03852$ & $0.03761\pm 0.02166$ \\
1000 & Perspective SG & $0.03414\pm 0.01975$ & $0.06640\pm 0.03852$ & $0.03226\pm 0.01883$ \\
\bottomrule
\end{tabular}
\par\smallskip
\begin{minipage}{\linewidth}\footnotesize\raggedright
Note: Entries are means $\pm$ sample standard deviations over 40 instances per row. SG denotes scenario generation. Gaps subtract the lower bound from the upper bound and retain signed numerical residuals.
\end{minipage}
\end{table}

\begin{table}[tb]
\centering
\small
\caption{Bounds per case on minimum original worst-case regret for the two methods that minimize $U_R$.}
\label{tab:allocation-r3-bounds-2}
\setlength{\tabcolsep}{3.5pt}
\begin{tabular}{lrrrr}
\toprule
Cases & Method & Lower bound & Upper bound & Gap \\
\midrule
50 & SG ($U_R$) & $0.03554\pm 0.03635$ & $0.06598\pm 0.03903$ & $0.03044\pm 0.00772$ \\
50 & Compact ($U_R$) & $0.03752\pm 0.03798$ & $0.06595\pm 0.03900$ & $0.02843\pm 0.00163$ \\
100 & SG ($U_R$) & $0.04215\pm 0.02945$ & $0.06613\pm 0.03883$ & $0.02398\pm 0.01142$ \\
100 & Compact ($U_R$) & $0.05102\pm 0.03861$ & $0.06591\pm 0.03861$ & $0.01489\pm 0.00008$ \\
200 & SG ($U_R$) & $0.03666\pm 0.01922$ & $0.06614\pm 0.03860$ & $0.02948\pm 0.02049$ \\
200 & Compact ($U_R$) & $0.05811\pm 0.03810$ & $0.06558\pm 0.03810$ & $0.007467\pm 0.000022$ \\
500 & SG ($U_R$) & $0.03328\pm 0.01944$ & $0.06691\pm 0.03885$ & $0.03363\pm 0.01951$ \\
500 & Compact ($U_R$) & $0.05576\pm 0.03072$ & $0.06638\pm 0.03862$ & $0.01062\pm 0.00869$ \\
1000 & SG ($U_R$) & $0.03263\pm 0.01970$ & $0.06640\pm 0.03852$ & $0.03377\pm 0.01889$ \\
1000 & Compact ($U_R$) & $0.05356\pm 0.02860$ & $0.06631\pm 0.03868$ & $0.01275\pm 0.01059$ \\
\bottomrule
\end{tabular}
\par\smallskip
\begin{minipage}{\linewidth}\footnotesize\raggedright
Note: Entries are means $\pm$ sample standard deviations over 40 instances per row. Original-regret bounds use $L=\max\{0,L_U-\varepsilon\}$ and $B=B_U$. Gaps retain signed numerical residuals.
\end{minipage}
\end{table}

\begin{table}[tb]
\centering
\caption{Peak resident set size (RSS) of each allocation method by batch size.}
\label{tab:allocation-r3-memory}
\setlength{\tabcolsep}{1.5pt}
\begin{tabular}{lrr}
\toprule
Cases & Method & Peak RSS (MiB) \\
\midrule
50 & Gain-cost SG & $88.64\pm 1.60$ \\
50 & Perspective SG & $87.77\pm 2.27$ \\
50 & SG ($U_R$) & $87.40\pm 2.67$ \\
50 & Compact ($U_R$) & $87.87\pm 2.47$ \\
100 & Gain-cost SG & $99.58\pm 3.28$ \\
100 & Perspective SG & $98.95\pm 4.22$ \\
100 & SG ($U_R$) & $99.06\pm 4.21$ \\
100 & Compact ($U_R$) & $101.1\pm 6.9$ \\
200 & Gain-cost SG & $117.3\pm 4.1$ \\
200 & Perspective SG & $113.6\pm 6.2$ \\
200 & SG ($U_R$) & $113.1\pm 5.7$ \\
200 & Compact ($U_R$) & $124.3\pm 18.5$ \\
500 & Gain-cost SG & $164.4\pm 9.1$ \\
500 & Perspective SG & $143.2\pm 5.7$ \\
500 & SG ($U_R$) & $141.2\pm 7.0$ \\
500 & Compact ($U_R$) & $190.8\pm 22.3$ \\
1000 & Gain-cost SG & $257.2\pm 22.7$ \\
1000 & Perspective SG & $185.5\pm 12.6$ \\
1000 & SG ($U_R$) & $172.2\pm 13.2$ \\
1000 & Compact ($U_R$) & $276.0\pm 31.9$ \\
\bottomrule
\end{tabular}
\par\smallskip
\begin{minipage}{\linewidth}\footnotesize\raggedright
Note: SG denotes scenario generation. Peak worker RSS is summarized as mean $\pm$ sample standard deviation across 40 instances per row.
\end{minipage}
\end{table}

\subsection{Allocation comparison with a 20-second budget}
\label{app:allocation_legacy}
Full allocation is separately evaluated at $m\in\{50,100,200,500\}$, $R=0.1$, dense centers and the five seeds used in the fixed-policy study. Gain-cost and perspective MILPs provide exact separation, while the algorithm based on the perspective relaxation uses LP evaluation and the shifted lower bound in~\eqref{eq:surrogatecertificate}. Table~\ref{tab:allocation_scale} reports the lower and upper bounds on original regret under the common 20-second wall-time limit. Complete allocation also requires choosing a policy, so it can remain difficult even when worst-case evaluation of a fixed policy is fast.

\begin{table}[htbp]
\caption{Lower and upper bounds per case on minimum original worst-case regret under a 20-second time limit.}
\label{tab:allocation_scale}
\centering\footnotesize\setlength{\tabcolsep}{3pt}
\begin{tabular}{rlrrrr}\toprule
Cases & Method & Time (s) & Lower bound & Upper bound & Solved\\\midrule
50 & Gain-cost SG & $19.72\pm0.63$ & $0.1012\pm0.0033$ & $0.1069\pm0.0044$ & 1/5\\
50 & Perspective SG & $15.5\pm8.2$ & $0.09783\pm0.01678$ & $0.1072\pm0.0042$ & 1/5\\
50 & SG ($U_R$) & $16.6\pm6.7$ & $0.07353\pm0.00501$ & $0.1071\pm0.0045$ & 0/5\\
100 & Gain-cost SG & $20\pm0$ & $0.07234\pm0.00227$ & $0.1103\pm0.0016$ & 0/5\\
100 & Perspective SG & $20\pm0$ & $0.07741\pm0.00166$ & $0.1103\pm0.0016$ & 0/5\\
100 & SG ($U_R$) & $20\pm0$ & $0.06301\pm0.00193$ & $0.1104\pm0.0016$ & 0/5\\
200 & Gain-cost SG & $20.01\pm0.02$ & $0.05707\pm0.00125$ & $0.1098\pm0.0020$ & 0/5\\
200 & Perspective SG & $20\pm0$ & $0.05828\pm0.00150$ & $0.1098\pm0.0020$ & 0/5\\
200 & SG ($U_R$) & $20\pm0$ & $0.05098\pm0.00095$ & $0.1099\pm0.0020$ & 0/5\\
500 & Gain-cost SG & $20.01\pm0.00$ & $0.04442\pm0.00302$ & $0.1097\pm0.0010$ & 0/5\\
500 & Perspective SG & $20\pm0$ & $0.05549\pm0.00046$ & $0.1097\pm0.0010$ & 0/5\\
500 & SG ($U_R$) & $20\pm0$ & $0.05268\pm0.00039$ & $0.1097\pm0.0010$ & 0/5\\
\bottomrule\end{tabular}
\par\smallskip
\begin{minipage}{\linewidth}\footnotesize\raggedright
Note: SG denotes scenario generation. Solved counts runs with a batch original-regret gap at most $10^{-6}$, out of five. Means and sample standard deviations include all five runs.
\end{minipage}
\end{table}
Two of the 60 runs meet the original-regret gap tolerance. At 500 cases, the upper bounds are nearly equal and perspective SG gives the smallest mean gap. The runs use the Intel Xeon Gold 6459C host.

\subsection{Small-instance designs and environments}
The computational family has $m\in\{12,24,48\}$, average transportation radius $R\in\{0.025,0.1\}$, exact and optional 20\% review, and two independent seeds. Centers are independent Dirichlet draws with parameters $(7,2,4,5)$. We use equal case weights, with error costs uniform on $[0.5,1.5]$ and review costs uniform on $[0.01,0.08]$. The 24 inputs compare gain-space and full-transport scenario generation under equal 12-second budgets, with runs performed serially and formulation order alternated across seeds. Source-level setup and rectangular endpoint construction are timed separately. Both representations use the same LP/MILP backend and numerical gap tolerance $10^{-6}$ in total units.

The shared-budget and selective-observation computations use Python 3.12 and SciPy 1.18.1's HiGHS interface on Windows 11 with an Intel Core i9-14900K processor. OpenMP and OpenBLAS thread environment variables are set to one. The rectangular benchmarks use a Linux environment with an Intel Xeon Platinum 8470Q processor. Their timings are interpreted within that benchmark.

The gain-space implementation strengthens benefit bounds through~\eqref{eq:bounds}, while the full-transport implementation uses the physical benefit range. Both formulations represent the same adversarial feasible set exactly, so their run times reflect the implemented bounds and constraint structure as well as dimensional compression.

The rectangular-envelope allocation uses exact interval regret with case radius $R/a_i$. Its uncertainty set contains the shared set, so it provides a comparison of computation and regret protection on the same inputs. An equal-radius rectangular control instead uses case radius $R$, making a stronger per-case assumption. Additional controls rank nominal review benefit, lower benefit and AI error probability. The last ranking uses the center's AI error probability in simulation and the released AI confidence in the public study.

For the admissible conditional-change evaluations, we choose a harmful or beneficial destination state with equal probability for each case, then mix the center with the corresponding destination law. At the largest mixture fraction, the supplied transport plan exhausts the shared radius. Fractions $0,0.5,1$ of this amount define the three evaluation settings. These distributions test allocation within the specified transportation model. They complement the independent source-to-target composition experiment described below.

\subsection{Formulation correctness and computational precision}
Ten six-case instances compare both adversarial MILPs with explicit enumeration of every hindsight allocation and a separate transport LP for each choice. Two five-case allocation instances enumerate the full planner and hindsight sets under exact and optional quotas. Six zero-radius instances verify the nominal-regret endpoint when enough beneficial cases are available. An additional all-negative instance verifies positive regret under a mandatory quota against an optional hindsight comparator. All nineteen comparisons use independent LP or enumeration routes. Table~\ref{tab:verification} records their objective discrepancies.

\begin{table}[htbp]
\caption{Absolute differences between computed objective values and values obtained by enumeration or direct transportation LPs.}
\label{tab:verification}
\centering\footnotesize
\begin{tabular}{lrr}\toprule
Comparison & Instances & Maximum absolute difference\\\midrule
Hindsight enumeration & 10 & 1.11e-16\\
Complete allocation enumeration & 2 & 2.776e-17\\
Zero radius, positive gains & 6 & 0\\
Zero radius, negative exact quota & 1 & 0\\
\bottomrule\end{tabular}
\end{table}

\begin{table}[htbp]
\caption{Allocation time and number of instances solved by gain-space and full-transport scenario generation.}
\label{tab:solver}
\centering\footnotesize
\begin{tabular}{rrrrr}\toprule
 & \multicolumn{2}{c}{Time (s)} & \multicolumn{2}{c}{Instances solved}\\
\cmidrule(lr){2-3}\cmidrule(lr){4-5}
Cases & Gain-space & Full transport & Gain-space & Full transport\\\midrule
12 & $0.1727\pm0.1183$ & $0.07395\pm0.02835$ & 8/8 & 8/8\\
24 & $1.54\pm1.87$ & $0.948\pm1.348$ & 8/8 & 8/8\\
48 & $7.001\pm5.367$ & $6.392\pm6.008$ & 4/8 & 4/8\\
\bottomrule\end{tabular}
\par\smallskip
\begin{minipage}{\linewidth}\footnotesize\raggedright
Note: The time limit is 12 seconds. Counts out of eight require a batch original-regret gap of at most $10^{-6}$. Times are means $\pm$ sample standard deviations and exclude endpoint construction. The largest gaps per case are 0.01897 for gain-space and 0.01316 for full transport.
\end{minipage}
\end{table}

Both formulations solve 20 of 24 instances to tolerance. Full-transport scenario generation has shorter mean elapsed time at each batch size (Table~\ref{tab:solver}).

\subsection{Shared-budget protection under conditional changes}
\begin{figure}[!htbp]
\centering\includegraphics[width=\linewidth]{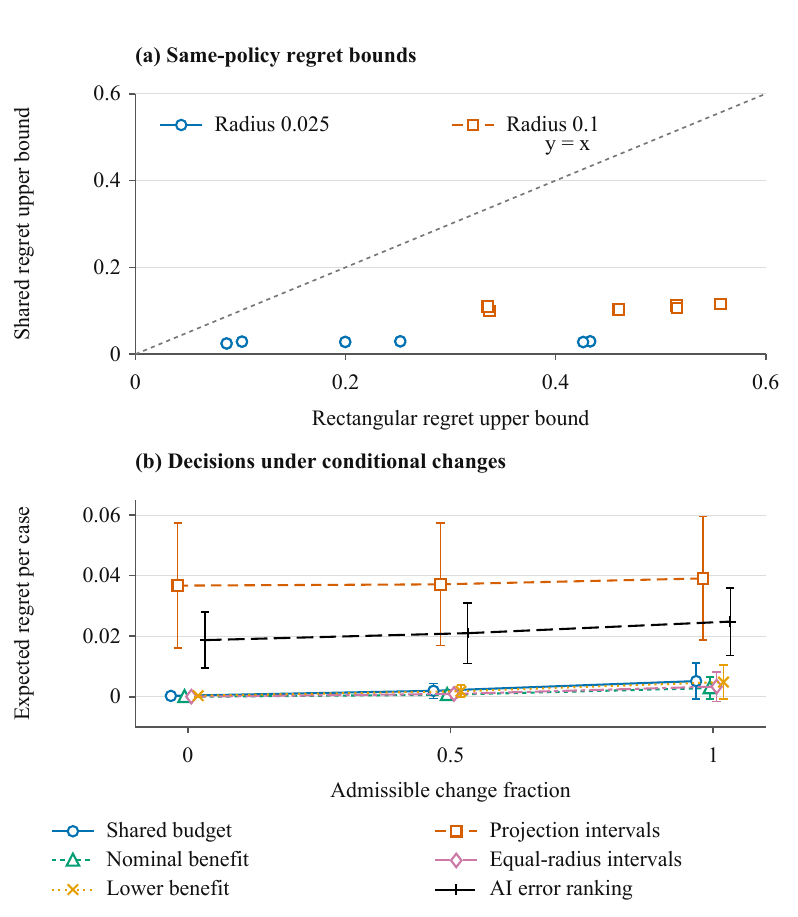}
\caption{Shared transportation and external allocation controls on the complete computational family. (a) Worst-case regret upper bounds for the same policy under the shared budget and the rectangular envelope, with symbols distinguishing the two shared radii and a dashed equality reference. (b) Expected regret under each admissible conditional-change fraction. Error bars are sample standard deviations across the 24 inputs.}
\label{fig:protection}
\end{figure}

Figure~\ref{fig:protection}(a) compares the same policy's regret bounds under shared and independent uncertainty allowances. Panel (b) compares expected regret across allocation rules as the conditional laws move within the transportation budget.

\subsection{Selective-observation calibration}
We use the three-stratum design in Appendix~\ref{app:selective} with $n_h\in\{1000,5000,20000\}$, minimum propensities $\underline e_h\in\{0.2,0.5,0.8\}$ and 50 independent repetitions per cell. We compare normalized IPW and unweighted estimates using exact four-state transportation distances. Simultaneous coverage requires all three generating laws to lie in their calibrated balls.

\begin{table}[htbp]
\caption{Selective-observation calibration with nominal simultaneous coverage of 90\%. Distances use the fixed four-state metric.}
\label{tab:calibration}
\centering\footnotesize
\begin{tabular}{rrrrrr}\toprule
$n_h$ & $\underline e_h$ & \shortstack{Simultaneous\\coverage} & Radius & IPW distance & Unweighted distance\\\midrule
1000 & 0.2 & 50/50 & 2.3 & $0.05634\pm0.01197$ & $0.1354\pm0.0139$\\
1000 & 0.5 & 50/50 & 0.9632 & $0.03911\pm0.00938$ & $0.07327\pm0.01136$\\
1000 & 0.8 & 50/50 & 0.602 & $0.03531\pm0.00850$ & $0.03781\pm0.00905$\\
5000 & 0.2 & 50/50 & 1.077 & $0.02457\pm0.00631$ & $0.1327\pm0.0053$\\
5000 & 0.5 & 50/50 & 0.4308 & $0.0195\pm0.0045$ & $0.06588\pm0.00643$\\
5000 & 0.8 & 50/50 & 0.2692 & $0.01703\pm0.00464$ & $0.02078\pm0.00515$\\
20000 & 0.2 & 50/50 & 0.5384 & $0.01217\pm0.00304$ & $0.132\pm0.003$\\
20000 & 0.5 & 50/50 & 0.2154 & $0.009027\pm0.002797$ & $0.06487\pm0.00291$\\
20000 & 0.8 & 50/50 & 0.1346 & $0.008278\pm0.002052$ & $0.01503\pm0.00257$\\
\bottomrule\end{tabular}
\par\smallskip
\begin{minipage}{\linewidth}\footnotesize\raggedright
Note: Coverage counts repetitions covering all three generating laws, out of 50. Distances are averaged over strata, then reported as means $\pm$ sample standard deviations across repetitions.
\end{minipage}
\end{table}

Table~\ref{tab:calibration} shows simultaneous coverage in all 50 repetitions at each setting. The radii contract with larger samples and higher overlap, with the full-diameter allowance at the smallest low-overlap setting.

\subsection{Same-set allocation times}
Table~\ref{tab:criteria} isolates the computational differences across criteria after Bernstein calibration.

\begin{table}[htbp]
\caption{Allocation time under a common Bernstein-calibrated shared set with 20,000 opportunities per stratum.}
\label{tab:criteria}
\centering\footnotesize\setlength{\tabcolsep}{3pt}
\begin{tabular}{rrr}\toprule
$\underline e$ & Worst expected loss (s) & Worst regret (s)\\\midrule
0.2 & $0.01204\pm0.00054$ & $5.001\pm0.004$ \\
0.5 & $0.01267\pm0.00016$ & $5.004\pm0.007$ \\
\bottomrule\end{tabular}
\par\smallskip
\begin{minipage}{\linewidth}\footnotesize\raggedright
Note: $\underline e$ is the minimum observation probability. Times are means $\pm$ sample standard deviations across ten repetitions. Nominal ranking time is zero at displayed precision. For each overlap level, all three criteria give loss $0.313$, zero generating-law regret and the same regret upper bound (Table~\ref{tab:end_to_end}).
\end{minipage}
\end{table}
\subsection{Composition shift under rectangular protection}
The rectangular experiment supplies a complementary source-estimation setting. Twelve predetermined difficulty strata have source mass proportional to $\exp(-1.1d_h)$ and target mass proportional to $\exp(\gamma d_h)$, for equally spaced $d_h\in[-2,2]$ and $\gamma\in\{0,0.75,1.5\}$. Conditional error laws remain stable within strata. Source sizes are 1500, 3000 and 6000, and target batches contain 240 cases. We calibrate the radii using a simultaneous finite-stratum bound. The family contains 1,800 independent batches across homogeneous and heterogeneous review costs and uses the metric $(1,1,0.25)$.

\begin{table}[htbp]
\caption{Rectangular composition-shift experiment. Generating-law regret per case at source size 3000, heterogeneous costs and exact 20\% review.}
\label{tab:earlier}
\centering\footnotesize
\begin{tabular}{rrrr}\toprule
Shift & Nominal & Interval minimax & Paired difference\\\midrule
0 & $0.005895\pm0.007326$ & $0.01994\pm0.00287$ & $0.01404\pm0.00786$\\
0.75 & $0.007755\pm0.009439$ & $0.008398\pm0.001723$ & $0.000643\pm0.009348$\\
1.5 & $0.00942\pm0.01032$ & $0.002624\pm0.003498$ & $-0.00680\pm0.01063$\\
\bottomrule\end{tabular}
\par\smallskip
\begin{minipage}{\linewidth}\footnotesize\raggedright
Note: Entries are means $\pm$ sample standard deviations across 100 independent batches per shift. Positive differences favor nominal allocation.
\end{minipage}
\end{table}
Table~\ref{tab:earlier} shows that interval minimax gives lower generating-law regret at the strongest composition shift, while nominal ranking gives lower regret at the baseline composition.

\FloatBarrier

\section{Public recorded-response protocols}
\label{app:publicprotocol}
This appendix gives the split, allocation and evaluation details for the fixed-radius comparisons in Section~\ref{sec:real-tasks}.

ImageNet-16H uses the five released artificial intelligence (AI) classifiers and the image-disjoint split described in \ref{app:validation-public}. The 720 source images at noise levels 80 and 95 estimate the centers. The 240 test images at noise levels 110 and 125 provide ten architecture/noise conditions. The Davidson study uses the classifier, splits and test batches described in the same appendix.

CIFAR-10H supplies human judgments on all $10^4$ original CIFAR-10 test images \citep{peterson2019}. The recorded judgments are evaluated against the original CIFAR-10 reference categories. We use a fixed Wide Residual Network (WRN) with depth 28 and width multiplier four \citep{zagoruyko2016}. We train it on 45,000 original CIFAR-10 training images and select the checkpoint by negative log likelihood on a separate 5,000-image development sample. The selected model's raw test logits define predictions and softmax confidence at temperature one. A class-stratified split assigns 3,000 CIFAR-10H images to source estimation, reserves 1,000 for validation and assigns 6,000 to testing. Each class contributes the same number of images to a given role, and the fixed-radius comparison uses the source and test roles. The test images form thirty disjoint 200-case batches. Both the images and their human judgments are held out from classifier training and checkpoint selection.

Eight source-confidence quantile bins define the estimated joint error laws for each classifier. All allocation criteria use these centers, the metric in Section~\ref{sec:model}, error cost one and review cost $0.02$. We evaluate exact quotas of 10\%, 20\% and 40\% at each radius in $\{0.025,0.05,0.1\}$. The common radius $R=0.05$ supplies the main display, and \ref{tab:real-task-grid} reports the full grid. The separate validation-selected evaluations in \ref{app:validation-public} describe a deployment selection rule.

Six policies select reviews: AI-confidence ranking, nominal benefit ranking, worst expected loss, compact regret, equal-radius interval regret and projection-interval regret. Nominal, worst-loss and compact-regret allocation share the same Wasserstein set, while the interval policies use their respective uncertainty sets for allocation. The interval policies are subsequently evaluated against the shared-set adversary. Shared-set policies preserve their selected counts within groups with identical centers, transport weights and costs. Interval policies preserve their selected counts within groups with identical benefit endpoints, transport weights and costs. Both sets of policies select within each group by lower AI confidence and then by original case identifier, a rule that uses information available at allocation time and preserves each policy's optimization objective.

Allocation has a 60-second operation budget, including model construction, with one solver thread. The public-task campaign uses SciPy 1.18.1 on Linux, with eight independent workers and an 18-CPU resource quota. Each returned policy is evaluated by the original binary perspective adversary with a 15-second operation budget. Evaluations with a remaining total gap above $10^{-6}$ receive a common 300-second extension. Paired comparisons use bounds on total batch regret with tolerance $10^{-6}$. The policy with the lower upper bound wins if that bound is more than the tolerance below the other policy's lower bound. A tie requires both evaluation gaps to meet the tolerance and the full interval for the regret difference to lie within $\pm10^{-6}$. All other comparisons are unresolved. The evaluation includes time-limit outcomes, budget overruns and fallback policies.

We report expected held-out loss, original shared-set worst regret and empirical opportunity loss. The empirical benchmark reviews at most $K$ cases with positive realized expected benefit, using held-out labels and recorded response fractions solely for evaluation. Empirical opportunity loss equals policy loss minus the common benchmark loss. Because that benchmark is shared, paired differences in opportunity loss equal paired differences in policy loss. We first average ImageNet contributions over architecture and noise within each original image. We then use 2000 paired bootstrap resamples of original images or tweets to compute standard errors conditional on the fixed classifiers, fitted source centers and returned allocations.

\section{Validation-selected public-task evaluations}
\label{app:validation-public}
The following two evaluations select the uncertainty radius on separate validation records, then assess allocation on held-out records. They complement the fixed-radius comparison in Appendix~\ref{app:publicprotocol}.
\subsection{Image classification}
\label{sec:public}
ImageNet-16H provides released predictions from five convolutional neural network (CNN) architectures and recorded human image classifications \citep{steyvers2022}. We use AlexNet, DenseNet-161, GoogLeNet, ResNet-152 and VGG-19. The source, validation and test splits are disjoint at the original-image level, with each of sixteen categories contributing 45, 15 and 15 original images to the respective splits. All variants of an original image retain the same role. Source observations use noise levels 80 and 95, while validation and test observations use 110 and 125.

Within each image/noise pair, we remove duplicate participant records and model human review as a uniform draw from the recorded unassisted participant pool. The recorded error fraction gives the reviewer's error probability and allows direct evaluation of expected response loss. We use AI-confidence quantiles to assign source images to eight bins. Each bin's center is the mean four-state probability vector obtained from AI errors and recorded human error fractions. Test labels and responses enter only the evaluation stage.

For each architecture and target noise level, the shared transportation radius is selected from $\{0.025,0.05,0.1\}$ by validation loss. The selected setting is then evaluated on all 240 test images, with exact 20\% review and cost $0.02$. Every validation and test optimization has a six-second allocation budget and retains its bounds. External controls share the source centers, costs and review quota and use nominal benefit, equal-radius interval minimax, rectangular-projection interval minimax, lower benefit or AI confidence. The two interval controls implement their respective per-case uncertainty assumptions and break ties in the allocation objective using stable original-image order. Their operational losses describe allocations under this selection rule. The fixed-grid comparison in Section~\ref{sec:real-tasks} uses the common confidence-based tie rule within identical interval inputs.

We average architecture and noise contributions within each original test image and report the resulting expected operational loss. To compute standard errors, we resample the 240 original images 2000 times in a paired bootstrap conditional on the released AI predictions, source fit, validation choice and recorded response pools.

\begin{table}[htbp]
\caption{ImageNet-16H expected operational loss.}
\label{tab:public}
\centering\footnotesize
\begin{tabular}{lrr}\toprule
Policy & Held-out loss & Loss difference $\pm$ bootstrap SE\\\midrule
Confidence & 0.6893 & $0\pm0$\\
Shared transportation & 0.6856 & $-0.00377\pm0.00544$\\
Nominal benefit & 0.6919 & $0.00254\pm0.00661$\\
Equal-radius interval minimax & 0.6919 & $0.00254\pm0.00661$\\
Projection interval minimax & 0.7314 & $0.04209\pm0.01277$\\
Lower benefit & 0.6919 & $0.00254\pm0.00661$\\
\bottomrule\end{tabular}
\par\smallskip
\begin{minipage}{\linewidth}\footnotesize\raggedright
Note: Loss is per case on 240 original images, averaging conditions within each image. Differences subtract AI-confidence loss. Standard errors use 2,000 original-image bootstrap resamples. Each policy reviews 20\% of cases at cost 0.02 per review.
\end{minipage}
\end{table}

Table~\ref{tab:public} reports held-out losses. Across the ten architecture/noise conditions, the remaining bound gap for the selected test allocations is $0.04016\pm0.02300$ per case.

\subsection{Text moderation}
\label{sec:text}
The text scenario uses the publicly released moderation data of \citet{davidson2017}. Each record supplies a consensus reference class and counts of human judgments for hate speech, offensive language and neither. Following the random-annotator setting used in deferral benchmarks \citep{mozannar2023}, we model the human response as a uniform draw from the recorded votes. Its error probability is the fraction of those votes that disagree with the released reference. The reference and response pool share annotators, so this scenario evaluates agreement with the dataset's consensus convention.

Normalize case and whitespace before identifying duplicate texts, and retain their first representatives independently of labels. After removing 12 duplicates, a fixed seed assigns approximately $1.362\times10^4$ records to training, 4,954 to source estimation, 2,477 to validation and 3,716 to testing, using proportions $(0.55,0.2,0.1,0.15)$. We train a logistic regression classifier with penalty parameter one using only the model-training labels. The classifier uses at most 30,000 unigram and bigram term frequency--inverse document frequency (TF--IDF) features. We estimate the four-state centers in eight source-confidence quantile bins, using source labels and recorded votes solely for this purpose.

For each quota, we use the first 200 records in the fixed random validation ordering to select a radius from $(0.025,0.05,0.1)$ by the validation loss of the regret allocation. Nominal loss, worst expected loss and worst regret then share that radius in test evaluation. The first 2,000 test records form ten disjoint 200-case batches, fixed before examining outcomes. We test review fractions of 10\%, 20\% and 40\%, with review cost $0.02$ and a ten-second allocation limit. AI-confidence ranking provides a selection baseline at the same capacity. Expected loss averages the released human-response pool directly. We measure test-sample variation with paired bootstrap standard errors, resampling original tweets while conditioning on the fitted source centers, validation choices and returned allocations.

\begin{table}[htbp]
\caption{Text moderation with recorded annotation votes.}
\label{tab:text}
\centering\footnotesize\setlength{\tabcolsep}{3pt}
\begin{tabular}{rlrrr}\toprule
Quota & Policy & \shortstack{Held-out\\loss} & \shortstack{Loss difference\\vs.\ confidence} & \shortstack{Regret upper\\bound}\\\midrule
10\% & AI confidence & 0.1069 & $0\pm0$ & $0.02154\pm0.00049$\\
10\% & Nominal loss & 0.1047 & $-0.002167\pm0.002891$ & $0.02154\pm0.00049$\\
10\% & Worst loss & 0.1066 & $-0.000278\pm0.002865$ & $0.02154\pm0.00049$\\
10\% & Worst regret & 0.1078 & $0.000917\pm0.002943$ & $0.02154\pm0.00049$\\
20\% & AI confidence & 0.08507 & $0\pm0$ & $0.08169\pm0.00179$\\
20\% & Nominal loss & 0.08912 & $0.004056\pm0.002432$ & $0.08169\pm0.00179$\\
20\% & Worst loss & 0.08861 & $0.003542\pm0.002457$ & $0.08169\pm0.00179$\\
20\% & Worst regret & 0.09424 & $0.009167\pm0.002824$ & $0.08169\pm0.00179$\\
40\% & AI confidence & 0.08535 & $0\pm0$ & $0.02519\pm0.00127$\\
40\% & Nominal loss & 0.08477 & $-0.000583\pm0.001195$ & $0.02509\pm0.00119$\\
40\% & Worst loss & 0.08406 & $-0.001292\pm0.001202$ & $0.02509\pm0.00119$\\
40\% & Worst regret & 0.08402 & $-0.001333\pm0.001268$ & $0.02509\pm0.00119$\\
\bottomrule\end{tabular}
\par\smallskip
\begin{minipage}{\linewidth}\footnotesize\raggedright
Note: Loss is averaged over 2,000 held-out tweets. Differences from AI confidence are means $\pm$ conditional bootstrap standard errors. The bootstrap resamples tweets with fitted inputs and allocations fixed. Regret bounds per case are means $\pm$ sample standard deviations across ten batches. Responses and reference labels use the same annotation pool.
\end{minipage}
\end{table}

The fixed classifier achieves 86.65\% accuracy on the full test split. Validation selects radii $0.025$, $0.1$ and $0.025$ at the 10\%, 20\% and 40\% quotas, respectively. Table~\ref{tab:text} reports the resulting loss differences and regret bounds. The bounds are similar across criteria within each capacity, while held-out loss distinguishes some returned policies.

\section{Proof of the review-list stability result}
\label{app:stability-proof}
\begin{proof}[Proof of Theorem~\ref{thm:stability}]
For each benefit vector, a list $S$ is optimal for the optional benchmark exactly when every move in $M(S)$ is nonimproving. Necessity follows from feasibility of each move. For sufficiency, let $T$ be any competing list and pair as many cases in $S\setminus T$ and $T\setminus S$ as possible. Each pair gives an exchange, and remaining deletions are feasible drops. Remaining additions imply $|T|>|S|$ and hence $|S|<K$, so that each addition occurs in the move list. This decomposition expresses the total change as a sum of nonpositive gains. With an exact benchmark the two differences have equal cardinality, and exchanges suffice.

Put $F(g)=\sum_i a_i\psi_i(g_i)$, so $\mathcal G_R$ is the physical box intersected with $F(g)\le R$. The function $F$ is continuous and convex on that box, and $F(\wh g)=0$. Because the ground cost is a metric and all $a_i>0$, $F(g)=0$ only at $\wh g$. For a relevant move $L\in M(S)$, the center satisfies $L(\wh g)\le0$ and some physical vector has $L(g)>0$, so the zero-gain boundary is nonempty. Holding inactive coordinates at their centers costs zero, so the minimum of $F$ over $L(g)=0$ is the one- or two-case boundary cost in the statement. Compactness ensures that the minimum is attained.

For any physical vector $g$ with $L(g)>0$, the segment from $\wh g$ to $g$ crosses $L=0$ at some fraction $\lambda\in[0,1)$. The cost at the crossing is at most $\lambda F(g)<F(g)$, so every strict improvement costs strictly more than the boundary cost. Conversely, take a cost-minimizing boundary vector and any physical vector with strictly positive gain for that move. A sufficiently small positive interpolation toward the latter gives strict improvement with cost less than any radius strictly above the boundary cost, by continuity. Taking the minimum over all relevant moves gives the claimed closed interval, including ties at the critical radius. If no move is relevant, the list is optimal everywhere on the physical box. If the list is suboptimal at the center, the center belongs to every $\mathcal G_R$ and supplies a positive-regret witness.
\end{proof}

\section{Finite outcome spaces and matroid quotas}
\label{app:matroid-proof}

\subsection{Projection and stability}
\begin{proof}[Proof of Theorem~\ref{thm:matroid-stability}]
For any $g_i\in I_i$, a destination law with mean benefit $g_i$ exists by taking a mixture of extreme-benefit states. As in the proof of Theorem~\ref{thm:projection}, dualization of the mean constraint produces the maximum of finitely many affine functions. The destination envelopes now change slope at the intersections for $\mathcal S_i$ and $d_i$. The minimum transportation cost $\psi_i$ is continuous and convex on $I_i$, with $\psi_i(\wh g_i)=0$. Every feasible set of transports spends at least $\sum_i a_i\psi_i(g_i)$ to attain $g$. Conversely, minimum-cost transports for each $g_i$ attain exactly that expenditure. This gives the stated exact image $\mathcal G_R$.

By the edge characterization for matroid base polytopes \citep{gelfand1987}, the edges incident to $\one_S$ are feasible exchanges. The cone of feasible directions from $\one_S$ is generated by those edges. A linear objective therefore attains its maximum at $\one_S$ precisely when all feasible exchanges are nonimproving. In particular, $\wh g_j-\wh g_i\le0$ for every feasible exchange if $S$ is optimal at the center.

For a relevant exchange there is a vector in the physical benefit box with $g_j-g_i>0$. The segment from the center to this vector contains a point with $g_i=g_j$, which establishes the required overlap. Define $F(g)=\sum_i a_i\psi_i(g_i)$. Minimizing $F(g)$ on the equality boundary keeps all other cases at their centers and gives the inner minimum in~\eqref{eq:matroid-radius}. This minimum is attained by continuity and compactness.

For any $g$ with $g_j-g_i>0$, the segment from the center to $g$ meets the equality boundary at $\wh g+\lambda(g-\wh g)$ for some $\lambda\in[0,1)$. Its cost is at most $\lambda F(g)$ by convexity. Also $F(g)>0$, since a metric has zero transportation cost only for the nominal law and $g$ differs from the nominal benefit vector. Thus strict improvement requires strictly more than the boundary cost. Conversely, mix a cost-minimizing boundary vector with a strictly improving vector in the physical box. By continuity the mixture can strictly improve the exchange at cost below any $R$ greater than the boundary cost. These two statements give the threshold, including equality and the case of an empty relevant exchange set. If $S$ is suboptimal at the center, the center is feasible at every $R$ and gives positive regret.
\end{proof}

\subsection{The effect of one budget on the relaxation}
\begin{proof}[Proof of Theorem~\ref{thm:matroid-gap}]
For each $i$, let $H_i=\{(g,t):\ell_i\le g\le u_i,\ \psi_i(g)\le t\le D_i\}$. The local branch constraints describe $(h_{ib},t_{ib})\in p_{ib}H_i$, where $p_{i1}=y_i$ and $p_{i0}=1-y_i$. In particular, a zero branch has both coordinates zero. Binary $y$ leaves one branch per case, so the transportation constraint implements exactly $\mathcal G_R$ and the objective equals $(y-x)^Tg$. This proves exactness of binary evaluation.

Let $P$ be the polytope given by these branch constraints and $y\in P_{\mathcal B}$ before imposing the shared budget. Consider a linear functional on $P$, with component $d^Ty$ in the benchmark coordinates. Write $M_{ib}$ for the maximum of its branch functional over $H_i$. At fixed $y$, the branch contributions are separable, and the maximal value of the functional is
\[
 d^Ty+\sum_i\big[(1-y_i)M_{i0}+y_i M_{i1}\big].
\]
This function of $y$ is affine, and its maximum at each fixed $y$ is attained. Hence the projection of the maximizing face of $P$ is the maximizing face of this affine function over $P_{\mathcal B}$. A vertex of $P$ consequently projects to a vertex of $P_{\mathcal B}$. An edge of $P$ projects either to one such vertex or to an edge of $P_{\mathcal B}$, which changes just two coordinates by a basis exchange \citep{gelfand1987}.

A vertex after adding the transportation budget is either a vertex of $P$ or lies on an edge of $P$. Indeed, at a point in the relative interior of a face of dimension at least two, one budget row leaves a nonzero direction for perturbation within the face. Such a point is therefore never a new vertex. Along any edge, at most the two exchanged benchmark coordinates can be fractional. This argument also applies if some benchmark coordinates are constant throughout $P_{\mathcal B}$ or $H_i$ is lower dimensional.

At an optimal vertex, set $g_i=h_{i0}+h_{i1}$. The branch scales sum to one, so convexity of $\psi_i$ implies $\psi_i(g_i)\le t_{i0}+t_{i1}$ and hence $g\in\mathcal G_R$. Since $y\in P_{\mathcal B}$, $V_{\mathcal B}(g)\ge y^Tg$. The relaxed objective minus $y^Tg-x^Tg$ equals $\sum_i[(1-y_i)h_{i1}-y_i h_{i0}]$. The branch bounds give a contribution of at most $y_i(1-y_i)(u_i-\ell_i)$ per case, which vanishes for integral $y_i$. At most two terms remain and each satisfies $y_i(1-y_i)\le1/4$. This proves~\eqref{eq:matroid-error}. When $y$ is fractional, its fractional coordinates are the two exchanged indices of the projected edge, which proves~\eqref{eq:exchange-error}. At $R=0$, both branch transportation costs are zero. Each active branch must therefore have its unscaled benefit equal to the nominal benefit, so the relaxed objective is $\wh g^T(y-x)$ and attains the exact value.
\end{proof}

\subsection{The transportation price and a compact model for partition quotas}
Fix a planner basis $x$. The LP over $P$ with the budget row is feasible at the nominal benefit vector and is bounded. Strong duality for this LP allows us to dualize the budget with a nonnegative price $\theta$. At fixed $y$ and $\theta$, the best contribution of branch $b$ in case $i$ is $p_{ib}F_{ib}(\theta;x)$. This follows by setting its unscaled transportation cost to $\psi_i(g)$ and maximizing the resulting piecewise linear expression over $[\ell_i,u_i]$. The maximum is attained at an endpoint or an active kink, including when the interval is a singleton. Maximizing over $P_{\mathcal B}$ then gives a maximum-weight basis, proving~\eqref{eq:matroid-price}. The function of $\theta$ is convex and piecewise linear because it is the maximum of finitely many affine functions corresponding to vertices of $P$. For a fixed competing basis $S$, the full transportation LP is feasible at the nominal vector. Its budget dual gives the same priced objective with that basis held fixed, so exact regret equals the maximum over bases of the minimum over $\theta$. In~\eqref{eq:matroid-price}, the price is common across all bases.

Suppose cases form disjoint queues $\mathcal I_1,\ldots,\mathcal I_H$ with fixed quotas $K_h$, and write $h(i)$ for the queue of case $i$. The base polytope is given by $0\le y_i\le1$ and $\sum_{i\in\mathcal I_h}y_i=K_h$ for each $h$. We can also dualize the quota equalities using unrestricted prices $\eta_h$. The two branch support inequalities then give the following model for $\min_{x\in\{\one_S:S\in\mathcal B\}}U_R^{\mathcal B}(x)$:
\begin{align}
 \min_{x,\theta,\eta,\zeta}\quad
   &\theta R+\sum_{h=1}^HK_h\eta_h+\sum_{i=1}^m\zeta_i,
       \label{eq:partition-compact}\\
 \zeta_i&\ge (b-x_i)g-\theta a_i\psi_i(g)-b\eta_{h(i)}
       &&(i\in[m],\ b\in\{0,1\},\ g\in G_i),\nonumber\\
 \sum_{i\in\mathcal I_h}x_i&=K_h
       &&(h=1,\ldots,H),\nonumber\\
 x&\in\{0,1\}^m,\quad\theta\ge0,\quad
      \eta\in\mathbb R^H,\quad\zeta\in\mathbb R^m.\nonumber
\end{align}
The derivation applies LP duality with $x$ fixed and then minimizes jointly over $x$ and the dual variables. The model has $m$ binary variables, $m+H+1$ continuous variables, and $2\sum_i|G_i|$ support inequalities.

If $L$ is a solver lower bound on this model and $B$ is the objective at a feasible dual point for the returned policy $x$, then
\[
 \max\{0,L-\varepsilon_{\rm ex}\}
 \le \min_{S\in\mathcal B}\R_R^{\mathcal B}(\one_S)
 \le \R_R^{\mathcal B}(x)\le U_R^{\mathcal B}(x)\le B .
\]
The first inequality applies the exchange-aware pointwise error bound~\eqref{eq:exchange-error} to all possible planner bases. Solving~\eqref{eq:partition-compact} exactly therefore gives an $\varepsilon_{\rm ex}$-optimal policy for original minimax regret.

\subsection{Numerical design for the matroid comparisons}
\label{app:structural-validation-design}
We place the six or ten outcome states at equally spaced points on $[0,1]$ and use absolute distance as the ground metric. Each case center is an independent symmetric Dirichlet draw with concentration two per state. Statewise net review benefits are independent draws from the uniform distribution on $[-1,1]$. Transport weights are obtained by normalizing independent uniforms on $[0.8,1.2]$. For support size $k$, the random generator uses seeds 4101 through 4110 plus $1000k$. The graphic instance uses the complete graph on vertices $0,\ldots,4$ with edge $(3,4)$ removed. The same outcome distributions and weights enter both feasible families at each support size and seed.

The reference threshold minimizes total transportation cost to tie each competing basis with a physically attainable strict improvement, and takes the smallest value across those competitors. The competing basis feasibility and regret calculations enumerate all bases. Exact regret then maximizes the competing basis gain under the specified transportation budget. The exchange method uses the finite affine envelope for each $I_i$, and the perspective LP uses the full physical benefit intervals. For the compact comparisons, we enumerate every feasible planner basis and solve its perspective LP independently of the compact model.

The linear programs use the HiGHS dual simplex interface in SciPy 1.15.3 with one thread and primal and dual feasibility tolerances of $10^{-9}$. The compact model uses one thread and a relative mixed-integer tolerance of $10^{-10}$. The checks use an absolute tolerance of $10^{-8}$ for threshold agreement, regret signs, fractional choices and errors between reported bounds. All instances and budgets enter the reported results.
\clearpage
\section{Complete fixed-radius public-task comparisons}
\label{app:real-task-grid}
Table~\ref{tab:real-task-grid} gives results across the radius grid. Table~\ref{tab:real-task-six-policies} compares the held-out losses of all six policies at the common radius.

\begin{table}[!htbp]
\centering\footnotesize\setlength{\tabcolsep}{2pt}
\caption{Complete fixed-radius public-task comparison.}\label{tab:real-task-grid}
\begin{tabular}{lrrrrrr}
\toprule Task & $R$ & Quota & \shortstack{Loss difference\\vs.\ confidence} & $U/m$ & \shortstack{Regret vs.\\nominal} & \shortstack{Regret vs.\\worst loss}\\\midrule
ImageNet-16H & 0.025 & 10\% & $0\pm0$ & 0.02174 & 0/10/0/0 & 0/10/0/0 \\
ImageNet-16H & 0.025 & 20\% & $0\pm0$ & 0.02174 & 0/10/0/0 & 0/10/0/0 \\
ImageNet-16H & 0.025 & 40\% & $-0.000734\pm0.001962$ & 0.02159 & 0/10/0/0 & 0/10/0/0 \\
ImageNet-16H & 0.05 & 10\% & $0\pm0$ & 0.04348 & 0/10/0/0 & 0/10/0/0 \\
ImageNet-16H & 0.05 & 20\% & $0\pm0$ & 0.04345 & 0/10/0/0 & 0/10/0/0 \\
ImageNet-16H & 0.05 & 40\% & $-0.000734\pm0.001962$ & 0.04288 & 0/10/0/0 & 0/10/0/0 \\
ImageNet-16H & 0.1 & 10\% & $0\pm0$ & 0.08696 & 0/10/0/0 & 0/10/0/0 \\
ImageNet-16H & 0.1 & 20\% & $0\pm0$ & 0.08686 & 0/10/0/0 & 0/10/0/0 \\
ImageNet-16H & 0.1 & 40\% & $-0.000734\pm0.001962$ & 0.08495 & 0/10/0/0 & 0/10/0/0 \\
Text moderation & 0.025 & 10\% & $0\pm0$ & 0.02152 & 0/10/0/0 & 0/10/0/0 \\
Text moderation & 0.025 & 20\% & $0\pm0$ & 0.02174 & 0/10/0/0 & 0/10/0/0 \\
Text moderation & 0.025 & 40\% & $-0.001042\pm0.000936$ & 0.02504 & 0/10/0/0 & 0/10/0/0 \\
Text moderation & 0.05 & 10\% & $0\pm0$ & 0.04173 & 0/10/0/0 & 0/10/0/0 \\
Text moderation & 0.05 & 20\% & $0\pm0$ & 0.04259 & 0/10/0/0 & 0/10/0/0 \\
Text moderation & 0.05 & 40\% & $-0.001042\pm0.000936$ & 0.04429 & 0/10/0/0 & 0/10/0/0 \\
Text moderation & 0.1 & 10\% & $0\pm0$ & 0.0793 & 0/10/0/0 & 0/10/0/0 \\
Text moderation & 0.1 & 20\% & $0\pm0$ & 0.08164 & 0/10/0/0 & 0/10/0/0 \\
Text moderation & 0.1 & 40\% & $-0.001042\pm0.000936$ & 0.08235 & 0/10/0/0 & 0/10/0/0 \\
CIFAR-10H & 0.025 & 10\% & $-0.00009416\pm0.00007211$ & 0.02047 & 3/25/2/0 & 3/25/2/0 \\
CIFAR-10H & 0.025 & 20\% & $0\pm0$ & 0.02219 & 0/30/0/0 & 0/30/0/0 \\
CIFAR-10H & 0.025 & 40\% & $-0.0006820\pm0.0003582$ & 0.03013 & 0/30/0/0 & 0/30/0/0 \\
CIFAR-10H & 0.05 & 10\% & $-0.0001016\pm0.0000824$ & 0.0394 & 3/24/3/0 & 3/24/3/0 \\
CIFAR-10H & 0.05 & 20\% & $0.00000843\pm0.00009268$ & 0.0419 & 1/29/0/0 & 1/29/0/0 \\
CIFAR-10H & 0.05 & 40\% & $-0.0006820\pm0.0003582$ & 0.04946 & 0/30/0/0 & 0/30/0/0 \\
CIFAR-10H & 0.1 & 10\% & $-0.0001016\pm0.0000824$ & 0.07545 & 3/24/3/0 & 3/24/3/0 \\
CIFAR-10H & 0.1 & 20\% & $-0.0002049\pm0.0003441$ & 0.08028 & 0/26/4/0 & 0/26/4/0 \\
CIFAR-10H & 0.1 & 40\% & $-0.0006820\pm0.0003582$ & 0.08796 & 0/30/0/0 & 0/30/0/0 \\
\bottomrule
\end{tabular}
\par\smallskip
\begin{minipage}{\linewidth}\footnotesize\raggedright
Note: Loss differences are compact minus AI-confidence loss per case (mean $\pm$ original-record bootstrap standard error). $U/m$ is the compact policy's mean original worst-regret upper bound per case. Counts follow Table~\ref{tab:real-task-main}.
\end{minipage}
\end{table}

\begin{table}[!htbp]
\centering\footnotesize\setlength{\tabcolsep}{2pt}
\caption{Six-policy comparison on the public tasks at $R=0.05$.}
\label{tab:real-task-six-policies}
\begin{tabular}{llrrr}
\toprule Task & Policy & 10\% review & 20\% review & 40\% review\\\midrule
ImageNet-16H & Confidence & $0.7436\pm0.0167$ & $0.6893\pm0.0168$ & $0.5900\pm0.0173$ \\
ImageNet-16H & Nominal & $0.7436\pm0.0167$ & $0.6893\pm0.0168$ & $0.5892\pm0.0174$ \\
ImageNet-16H & Worst loss & $0.7436\pm0.0167$ & $0.6893\pm0.0168$ & $0.5892\pm0.0174$ \\
ImageNet-16H & Compact regret & $0.7436\pm0.0167$ & $0.6893\pm0.0168$ & $0.5892\pm0.0174$ \\
ImageNet-16H & Equal radius & $0.7436\pm0.0167$ & $0.6893\pm0.0168$ & $0.5892\pm0.0174$ \\
ImageNet-16H & Projection & $0.7436\pm0.0167$ & $0.6893\pm0.0168$ & $0.5900\pm0.0173$ \\
Text & Confidence & $0.1069\pm0.0063$ & $0.08507\pm0.00506$ & $0.08535\pm0.00407$ \\
Text & Nominal & $0.1069\pm0.0063$ & $0.08507\pm0.00506$ & $0.08431\pm0.00402$ \\
Text & Worst loss & $0.1069\pm0.0063$ & $0.08507\pm0.00506$ & $0.08431\pm0.00402$ \\
Text & Compact regret & $0.1069\pm0.0063$ & $0.08507\pm0.00506$ & $0.08431\pm0.00402$ \\
Text & Equal radius & $0.1069\pm0.0063$ & $0.08507\pm0.00506$ & $0.08431\pm0.00402$ \\
Text & Projection & $0.1069\pm0.0063$ & $0.08507\pm0.00506$ & $0.08535\pm0.00407$ \\
CIFAR-10H & Confidence & $0.03523\pm0.00194$ & $0.03108\pm0.00144$ & $0.04295\pm0.00136$ \\
CIFAR-10H & Nominal & $0.03523\pm0.00194$ & $0.03108\pm0.00144$ & $0.04227\pm0.00135$ \\
CIFAR-10H & Worst loss & $0.03523\pm0.00194$ & $0.03108\pm0.00144$ & $0.04227\pm0.00135$ \\
CIFAR-10H & Compact regret & $0.03513\pm0.00194$ & $0.03109\pm0.00144$ & $0.04227\pm0.00135$ \\
CIFAR-10H & Equal radius & $0.03523\pm0.00194$ & $0.03108\pm0.00144$ & $0.04092\pm0.00140$ \\
CIFAR-10H & Projection & $0.03523\pm0.00194$ & $0.03108\pm0.00144$ & $0.04295\pm0.00136$ \\
\bottomrule
\end{tabular}
\par\smallskip
\begin{minipage}{\linewidth}\footnotesize\raggedright
Note: Losses per case are means $\pm$ original-record bootstrap standard errors. Policies share source centers, costs and quotas. The two interval policies optimize their own uncertainty sets.
\end{minipage}
\end{table}
\FloatBarrier

\clearpage
\pdfbookmark[1]{References}{refs}
\begingroup
\small
\setlength{\bibsep}{0.55em}

\endgroup
\end{document}